\documentclass[10pt,twocolumn,letterpaper]{article}

\usepackage[pagenumbers]{cvpr} 

\usepackage{float}
\usepackage{booktabs}
\usepackage{tabularx}
\usepackage{multirow}
\usepackage{adjustbox}
\usepackage[breakable]{tcolorbox} \usepackage{fvextra}
\usepackage{needspace}
\usepackage{subcaption}
\usepackage{graphicx}

\newcommand{\fourx}{4$\times$}

\definecolor{cvprblue}{rgb}{0.21,0.49,0.74}
\usepackage[pagebackref,breaklinks,colorlinks,allcolors=cvprblue]{hyperref}

\def\confName{CVPR}
\def\confYear{2027}

\title{Looking Outside the Box: Leveraging Context for Generative Super-Resolution}

\author{
Asvin Kumar Venkataramanan\footnotemark[1] \\
University of Texas at Austin \\
{\tt\small asvin@utexas.edu}
\and
Abhiram Gnanasambandam, Abhinau K. Venkataramanan, \\
Seok-Jun Lee, Hamid Rahim Sheikh \\
Samsung Research America \\
{\tt\small \{abhiram.g, abhinau.v, seokjun, hr.sheikh\}@samsung.com}
}

\begin{document}

\newcommand{\tableone}{
\begin{table*}[t!]
    \centering
    \caption{\textbf{Quantitative Evaluation.} Table shows no-reference metrics on the \fourx super-resolution task on the DIV2K-Train \cite{agustsson2017ntire} and DIV8K-Train \cite{gu2019div8k} datasets. Best performing methods are highlighted in \textbf{bold} and the second best performing method is \underline{underlined}. Our method, LOB-SR, achieves state-of-the-art results on MUSIQ \cite{ke2021musiq} and MANIQA \cite{yang2022maniqa} metrics with significant gains over Chain-of-Zoom \cite{kim2026chain}.}
    \label{tab:baseline}
    \resizebox{\textwidth}{!}{%
    \begin{tabular}{l|cccc|cccc}
        \toprule
        & \multicolumn{4}{c}{DIV2K-Train} & \multicolumn{4}{c}{DIV8K-Train} \\
        \cmidrule(lr){2-5} \cmidrule(lr){6-9}
        Method & NIQE$\downarrow$ & MUSIQ$\uparrow$ & MANIQA$\uparrow$ & CLIPIQA$\uparrow$ & NIQE$\downarrow$ & MUSIQ$\uparrow$ & MANIQA$\uparrow$ & CLIPIQA$\uparrow$ \\
        \midrule
        NN Interpolation & 12.125 & 39.96 & 0.340 & 0.263 & 13.198 & 40.26 & 0.347 & 0.267 \\
        SeeSR \cite{wu2024seesr} & 5.521 & 57.56 & 0.539 & 0.554 & 5.594 & 55.50 & 0.535 & 0.538 \\
        S3Diff \cite{zhang2024degradation} & 4.980 & 65.82 & \underline{0.636} & 0.660 & 5.030 & 64.08 & 0.633 & 0.648 \\
        \midrule
        OSEDiff \cite{wu2024one} w. SD3 & \underline{4.732} & 67.00 & 0.634 & 0.700 & 4.863 & 66.29 & 0.636 & \textbf{0.695} \\
        CoZ w. VLM \cite{kim2026chain} & \textbf{4.675} & \underline{67.10} & \underline{0.636} & \underline{0.702} & \underline{4.810} & \underline{66.37} & \underline{0.637} & \textbf{0.695} \\
        \textbf{LOB-SR (Ours)} & 4.845 & \textbf{71.13} & \textbf{0.706} & \textbf{0.712} & \textbf{4.758} & \textbf{69.32} & \textbf{0.687} & \underline{0.688} \\
        \bottomrule
    \end{tabular}%
    }
\end{table*}
}

\newcommand{\tablenfe}{
\begin{table*}
    \centering
    \caption{Effect of NFE}
    \label{tab:nfe}
    \resizebox{\textwidth}{!}{%
    \begin{tabular}{llr|rrrr|rrrrr}
        \toprule
        Dataset & Method & NFE & NIQE$\downarrow$ & MUSIQ$\uparrow$ & MANIQA$\uparrow$ & CLIPIQA$\uparrow$ & PSNR$\uparrow$ & SSIM$\uparrow$ & LPIPS$\downarrow$ & DISTS$\downarrow$ & FID$\downarrow$ \\
        \midrule
        \multirow{3}{*}{DIV2K-Train}
        & CoZ w. VLM & 1 & \textbf{4.675} & 67.024 & 0.634 & \underline{0.700} & \textbf{25.546} & \textbf{0.687} & \textbf{0.243} & \textbf{0.169} & \textbf{41.618} \\
        & \textcolor{red}{LOB-SR Few-step} & 5 & 4.978 & \textbf{69.849} & \underline{0.666} & \textbf{0.718} & 23.889 & 0.626 & \underline{0.309} & 0.199 & 44.355 \\
        & LOB-SR & 25 & \underline{4.845} & \underline{71.134} & \textbf{0.706} & 0.712 & \underline{23.889} & \underline{0.627} & 0.305 & \underline{0.207} & \underline{??} \\
        \midrule
        \multirow{3}{*}{DIV8K-Train}
        & CoZ w. VLM & 1 & \underline{4.810} & 66.370 & 0.637 & \textbf{0.695} & \textbf{25.155} & \textbf{0.636} & \textbf{0.235} & \textbf{0.167} & \underline{24.851} \\
        & \textcolor{red}{LOB-SR Few-step} & 5 & 5.067 & \textbf{68.070} & \underline{0.655} & \textbf{0.695} & 24.530 & 0.624 & \underline{0.263} & \underline{0.179} & \textbf{24.629} \\
        & LOB-SR & 25 & \textbf{4.758} & \underline{69.320} & \textbf{0.687} & \underline{0.688} & \underline{24.735} & 0.626 & 0.261 & 0.181 & ?? \\
        \bottomrule
    \end{tabular}%
    }
\end{table*}
}

\newcommand{\tablenewmetrics}{
\begin{table}[t]
    \centering
    \caption{Quantitative comparison on the contextual consistency of a super-resolved crop on DIV2K-Train}
    \label{tab:newmetrics}
    \small
    \setlength{\tabcolsep}{4pt}
    \begin{tabular}{l | p{0.2\linewidth} p{0.2\linewidth} p{0.20\linewidth}}
        \toprule
        Method & Relation MAE $\downarrow$ & Top-8 Relation MAE $\downarrow$ & Local DINO error $\downarrow$ \\
        \midrule
        CoZ & ? & ? & ? \\
        LOB-SR (Ours) & 0.042 & 0.076 & 0.154 \\
        \bottomrule
    \end{tabular}%

\end{table}
}

\newcommand{\tabletextvsimage}{
\begin{table}[H]
    \centering
    \caption{\textbf{Context modality ablation.} Evaluation of the contribution of context modality using NR metrics on DIV2K-Train. 
    }
    \label{tab:textvsimage}
    \small
    \setlength{\tabcolsep}{4pt}
    \begin{tabular}{l|cccc}
        \toprule
        Context & NIQE$\downarrow$ & MUSIQ$\uparrow$ & MANIQA$\uparrow$ & CLIPIQA$\uparrow$ \\
        \midrule
        Text &\textbf{4.591} & 68.815  &  0.672  &0.656\\
        Image& 4.845 & \textbf{71.134}  &  \textbf{0.706} & \textbf{0.712} \\
        \bottomrule
    \end{tabular}
\end{table}
}

\newcommand{\tableconcatvsmultistream}{
\begin{table}
    \centering
    \caption{\textbf{Multi-Stream ablation.} Evaluation of the contribution of multi-stream processing using NR metrics on DIV2K-Train.}
    \label{tab:concatvsmultistream}
    \small
    \setlength{\tabcolsep}{4pt}
    \begin{tabular}{l|cccc}
        \toprule
        Context & NIQE$\downarrow$ & MUSIQ$\uparrow$ & MANIQA$\uparrow$ & CLIPIQA$\uparrow$ \\
        \midrule
        Concatenation & \textbf{4.834} & 70.545 & 0.698 & 0.697 \\
        Multi-Stream & 4.845 & \textbf{71.134} & \textbf{0.706} & \textbf{0.712} \\
        \bottomrule
    \end{tabular}
\end{table}
}

\newcommand{\tablesmartropeablation}{
\begin{table}
    \centering
    \caption{\textbf{SmartRoPE ablation.} Evaluation of the contribution of SmartRoPE using NR metrics on DIV2K-Train.}
    \label{tab:smartropeablation}
    \small
    \setlength{\tabcolsep}{4pt}
    \begin{tabular}{l|cccc}
        \toprule
        Context & NIQE$\downarrow$ & MUSIQ$\uparrow$ & MANIQA$\uparrow$ & CLIPIQA$\uparrow$ \\
        \midrule
        w/o SmartRoPE & \textbf{4.611} & 70.604 & 0.697 & 0.696 \\
        w SmartRoPE & 4.845 & \textbf{71.134} & \textbf{0.706} & \textbf{0.712} \\
        \bottomrule
    \end{tabular}
\end{table}
}

\newcommand{\tableattnshare}{
\begin{table}[H]
    \centering
    \caption{\textbf{Attention ablation.} Comparison of context's contribution to attention output between multi-stream and concatenation strategies.}
    \label{tab:attnshare}
    \small
    \setlength{\tabcolsep}{4pt}
    \begin{tabular}{l|ccccc}
        \toprule
        Block ID & 1 & 2 & 3 & 4 & 5 \\
        \midrule
        FLUX.2 Concat &  0.026 & 0.095 & 0.126 & 0.110 & \textbf{0.227} \\
        LOB-DiT & \textbf{0.035} & \textbf{0.123} & \textbf{0.159} & \textbf{0.177} & 0.217 \\
        \bottomrule
    \end{tabular}
\end{table}
}


\newcommand{\tablesupptextvsimage}{
\begin{table}
    \centering
    \caption{\textbf{Context modality ablation.} Evaluation of the contribution of context modality on DIV2K-Train and DIV8K-Train.}
    \label{tab:supptextvsimage}
    \small
    \setlength{\tabcolsep}{4pt}
    \resizebox{\columnwidth}{!}{%
    \begin{tabular}{l|cccc|cccc}
        \toprule
        & \multicolumn{4}{c|}{DIV2K-Train} & \multicolumn{4}{c}{DIV8K-Train} \\
        Context & NIQE$\downarrow$ & MUSIQ$\uparrow$ & MANIQA$\uparrow$ & CLIPIQA$\uparrow$ & NIQE$\downarrow$ & MUSIQ$\uparrow$ & MANIQA$\uparrow$ & CLIPIQA$\uparrow$ \\
        \midrule
        Text  & \textbf{4.591} & 68.815 & 0.672 & 0.656 & \textbf{4.604} & 67.253 & 0.663 & 0.639 \\
        Image & 4.845 & \textbf{71.134} & \textbf{0.706} & \textbf{0.712} & 4.758 & \textbf{69.320} & \textbf{0.687} & \textbf{0.689} \\
        \bottomrule
    \end{tabular}
    }
\end{table}
}

\newcommand{\tablesuppconcatvsmultistream}{
\begin{table}
    \centering
    \caption{\textbf{Multi-Stream ablation.} Evaluation of the contribution of multi-stream processing on DIV2K-Train and DIV8K-Train.}
    \label{tab:suppconcatvsmultistream}
    \small
    \setlength{\tabcolsep}{4pt}
    \resizebox{\columnwidth}{!}{%
    \begin{tabular}{l|cccc|cccc}
        \toprule
        & \multicolumn{4}{c|}{DIV2K-Train} & \multicolumn{4}{c}{DIV8K-Train} \\
        Context & NIQE$\downarrow$ & MUSIQ$\uparrow$ & MANIQA$\uparrow$ & CLIPIQA$\uparrow$ & NIQE$\downarrow$ & MUSIQ$\uparrow$ & MANIQA$\uparrow$ & CLIPIQA$\uparrow$ \\
        \midrule
        Concatenation & \textbf{4.834} & 70.545 & 0.698 & 0.697 & \textbf{4.749} & 68.698 & 0.681 & 0.672 \\
        Multi-Stream  & 4.845 & \textbf{71.134} & \textbf{0.706} & \textbf{0.712} & 4.758 & \textbf{69.320} & \textbf{0.687} & \textbf{0.689} \\
        \bottomrule
    \end{tabular}
    }
\end{table}
}

\newcommand{\tablesuppsmartropeablation}{
\begin{table}
    \centering
    \caption{\textbf{SmartRoPE ablation.} Evaluation of the contribution of SmartRoPE on DIV2K-Train and DIV8K-Train.}
    \label{tab:suppsmartropeablation}
    \small
    \setlength{\tabcolsep}{4pt}
    \resizebox{\columnwidth}{!}{%
    \begin{tabular}{l|cccc|cccc}
        \toprule
        & \multicolumn{4}{c|}{DIV2K-Train} & \multicolumn{4}{c}{DIV8K-Train} \\
        Context & NIQE$\downarrow$ & MUSIQ$\uparrow$ & MANIQA$\uparrow$ & CLIPIQA$\uparrow$ & NIQE$\downarrow$ & MUSIQ$\uparrow$ & MANIQA$\uparrow$ & CLIPIQA$\uparrow$ \\
        \midrule
        w/o SmartRoPE & \textbf{4.611} & 70.604 & 0.697 & 0.696 & \textbf{4.608} & 68.916 & 0.682 & 0.678 \\
        w SmartRoPE   & 4.845 & \textbf{71.134} & \textbf{0.706} & \textbf{0.712} & 4.758 & \textbf{69.320} & \textbf{0.687} & \textbf{0.689} \\
        \bottomrule
    \end{tabular}
    }
\end{table}
}

\newcommand{\tablerecursive}{
\begin{table*}[h]
    \centering
    \caption{\textbf{Recursive Super-Resolution.} Best performing method for each scale factor is highlighted in \textbf{bold} and the next best is \underline{underlined}.}
    \label{tab:recursive}
    \resizebox{\textwidth}{!}{%
    \begin{tabular}{ll|rrrr|rrrr}
        \toprule
        & & \multicolumn{4}{c}{DIV2K-Train} & \multicolumn{4}{c}{DIV8K-Train} \\
        \cmidrule(lr){3-6} \cmidrule(lr){7-10}
        Scale & Method & NIQE$\downarrow$ & MUSIQ$\uparrow$ & MANIQA$\uparrow$ & CLIPIQA$\uparrow$ & NIQE$\downarrow$ & MUSIQ$\uparrow$ & MANIQA$\uparrow$ & CLIPIQA$\uparrow$ \\
        \midrule
        \multirow{3}{*}{4$\times$}
        & NN Interpolation & 12.125 & 39.96 & 0.340 & 0.263 & 13.198 & 40.26 & 0.347 & 0.267 \\
        & CoZ w. VLM & \textbf{4.657} & \underline{67.10} & \underline{0.636} & \underline{0.702} & \underline{4.810} & \underline{66.37} & \underline{0.637} & \textbf{0.695} \\
        & LOB-SR (Ours) & \underline{4.845} & \textbf{71.13} & \textbf{0.706} & \textbf{0.712} & \textbf{4.758} & \textbf{69.32} & \textbf{0.687} & \underline{0.689} \\
        \midrule
        \multirow{3}{*}{16$\times$}
        & NN Interpolation & 22.122 & 24.01 & 0.338 & 0.235 & 22.274 & 24.94 & 0.346 & 0.258 \\
        & CoZ w. VLM & \textbf{6.396} & \underline{58.81} & \underline{0.597} & \underline{0.657} & \textbf{6.650} & \underline{57.99} & \underline{0.601} & \underline{0.662} \\
        & LOB-SR (Ours) & \underline{8.306} & \textbf{65.83} & \textbf{0.676} & \textbf{0.679} & \underline{7.902} & \textbf{64.54} & \textbf{0.667} & \textbf{0.670} \\
        \midrule
        \multirow{3}{*}{64$\times$}
        & NN Interpolation & 27.405 & 37.69 & 0.380 & 0.369 & 27.753 & 37.13 & 0.386 & 0.384 \\
        & CoZ w. VLM & \textbf{8.234} & \underline{52.13} & \underline{0.579} & \underline{0.632} & \textbf{8.299} & \underline{51.20} & \underline{0.579} & \underline{0.628} \\
        & LOB-SR (Ours) & \underline{11.341} & \textbf{60.93} & \textbf{0.638} & \textbf{0.635} & \underline{10.722} & \textbf{59.55} & \textbf{0.631} & \textbf{0.634} \\
        \midrule
        \multirow{3}{*}{256$\times$}
        & NN Interpolation & 34.846 & 27.01 & 0.418 & 0.526 & 37.261 & 26.98 & 0.418 & 0.530 \\
        & CoZ w. VLM & \textbf{9.826} & \underline{47.83} & \underline{0.569} & \underline{0.599} & \textbf{9.640} & \underline{47.25} & \underline{0.565} & \underline{0.604} \\
        & LOB-SR (Ours) & \underline{13.831} & \textbf{56.56} & \textbf{0.608} & \textbf{0.611} & \underline{12.992} & \textbf{56.20} & \textbf{0.607} & \textbf{0.622} \\
        \bottomrule
    \end{tabular}
    }
\end{table*}
}

\newcommand{\figureoverview}{
      \includegraphics[width=0.85\linewidth]{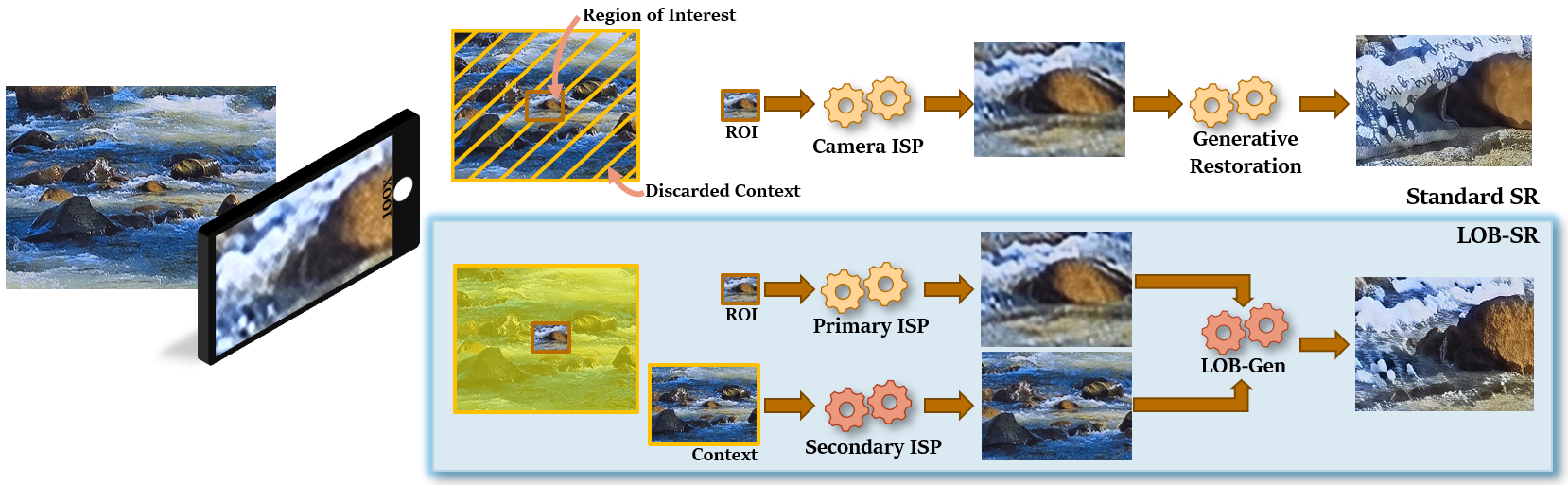}
      \vspace{-0.5em}
      \captionof{figure}{
          \textbf{Looking Outside the Box.} (\textbf{Top}) Traditional image super resolution pipelines discard the context surrounding the region of interest. Without the spatial and semantic context from the surrounding pixels, standard super-resolution methods can struggle with structural ambiguities, leading to poor reconstruction. (\textbf{Bottom}) By contrast, our proposed pipeline (\textbf{LOB-SR}) preserves and utilizes this surrounding context to guide the generative reconstruction (\textbf{LOB-Gen}), yielding a more accurate super-resolution result. \label{fig:Motivation}
      }
}

\newcommand{\figuretwo}{
\begin{figure*}[t] 
\centering
\begin{subfigure}[b]{0.91\textwidth}
    \includegraphics[width=\linewidth]{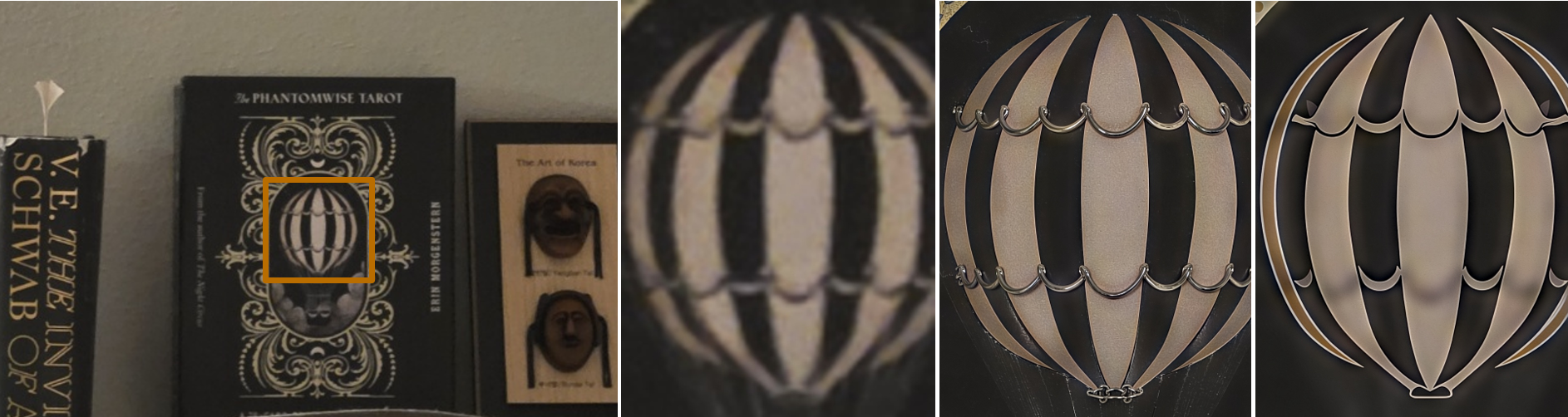}
\end{subfigure}\\
\begin{subfigure}[b]{0.91\textwidth}
    \includegraphics[width=\linewidth]{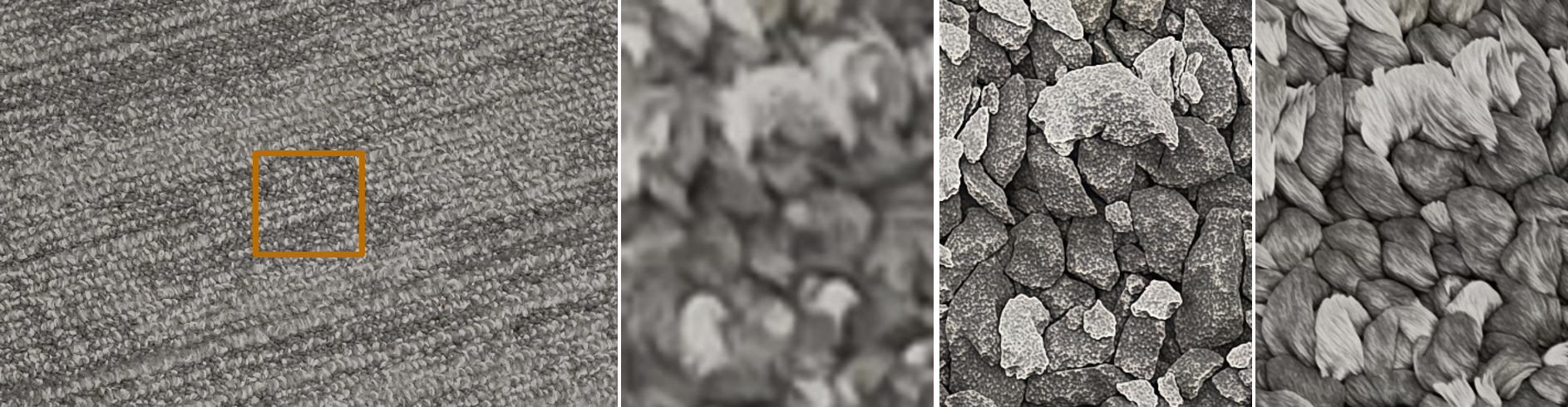}
\end{subfigure}\\
\begin{subfigure}[b]{0.34\textwidth}
    \caption{Context}
\end{subfigure}
\begin{subfigure}[b]{0.22\textwidth}
    \caption{LQ}
\end{subfigure}
\begin{subfigure}[b]{0.17\textwidth}
    \caption{Standard SR}
\end{subfigure}
\begin{subfigure}[b]{0.17\textwidth}
    \caption{\textbf{LOB-SR}}
\end{subfigure}
\caption{\textbf{Super-resolution on real smartphone captures.} Compared to standard super-resolution (SR) methods, our proposed LOB-SR leverages surrounding context to preserve global scene structure. Without this context, standard SR methods are prone to hallucinating incorrect details that do not exist in the actual scene. \textbf{(Top)} The standard SR method hallucinates metal rails, whereas LOB-SR utilizes context to recognize that the target object is a printed picture of a balloon rather than a physical hot air balloon. \textbf{(Bottom)} The standard SR method misinterprets the fine texture as gravel, while LOB-SR leverages global context to correctly super-resolve the structure as a carpet.}
\label{fig:wowS26}
\end{figure*}
}

\newcommand{\figuretraining}{
\begin{figure*}[t]
\centering
    \includegraphics[width=0.9\linewidth]{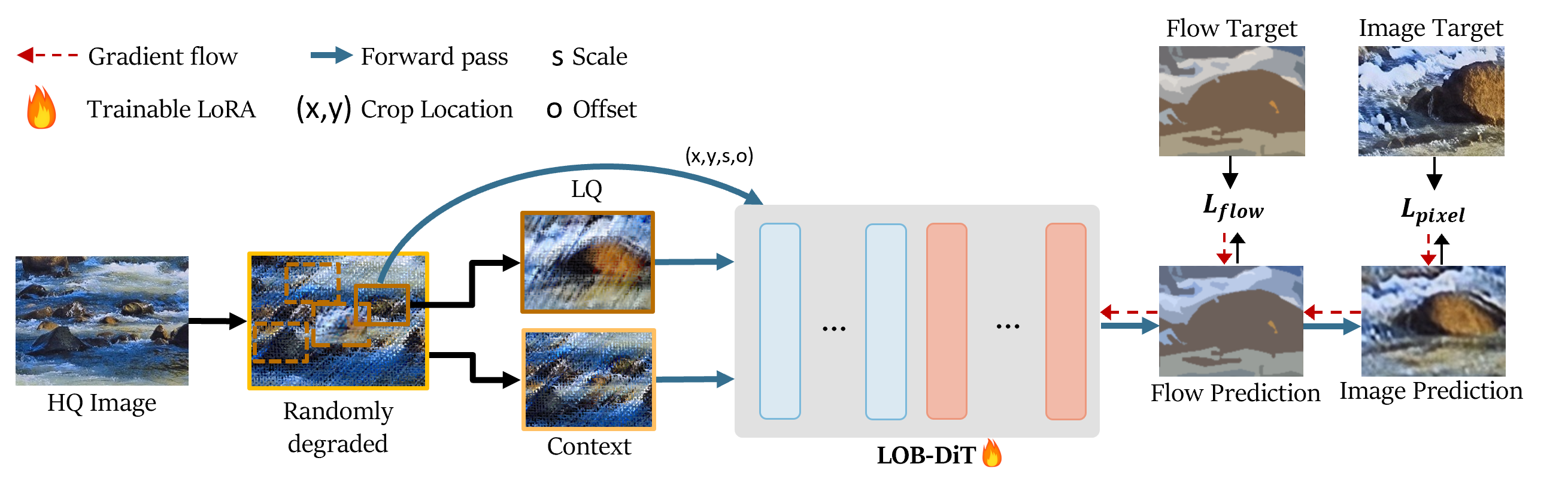}
\caption{\textbf{Training overview.} High-quality images from the LSDIR \cite{li2023lsdir} and FFHQ-10K \cite{karras2019style} datasets are randomly degraded with the RealESRGAN \cite{wang2021real} degradation pipeline to create low-quality images and corresponding context images. A pretrained VAE (not shown here) moves images to a latent space where LOB-DiT is trained to predict the "flow" towards a high-quality restored latent conditioned on the LQ and the context latents. The DiT is supplemented with details about the crop location, scale, and offset with respect to the context for SmartRoPE computation. To balance fidelity with realism, we minimize a reconstruction loss in addition to flow matching.
}
\label{fig:Training}
\end{figure*}
}

\newcommand{\figuredit}{
\begin{figure*}[h!]
\centering
    \includegraphics[width=0.9\linewidth]{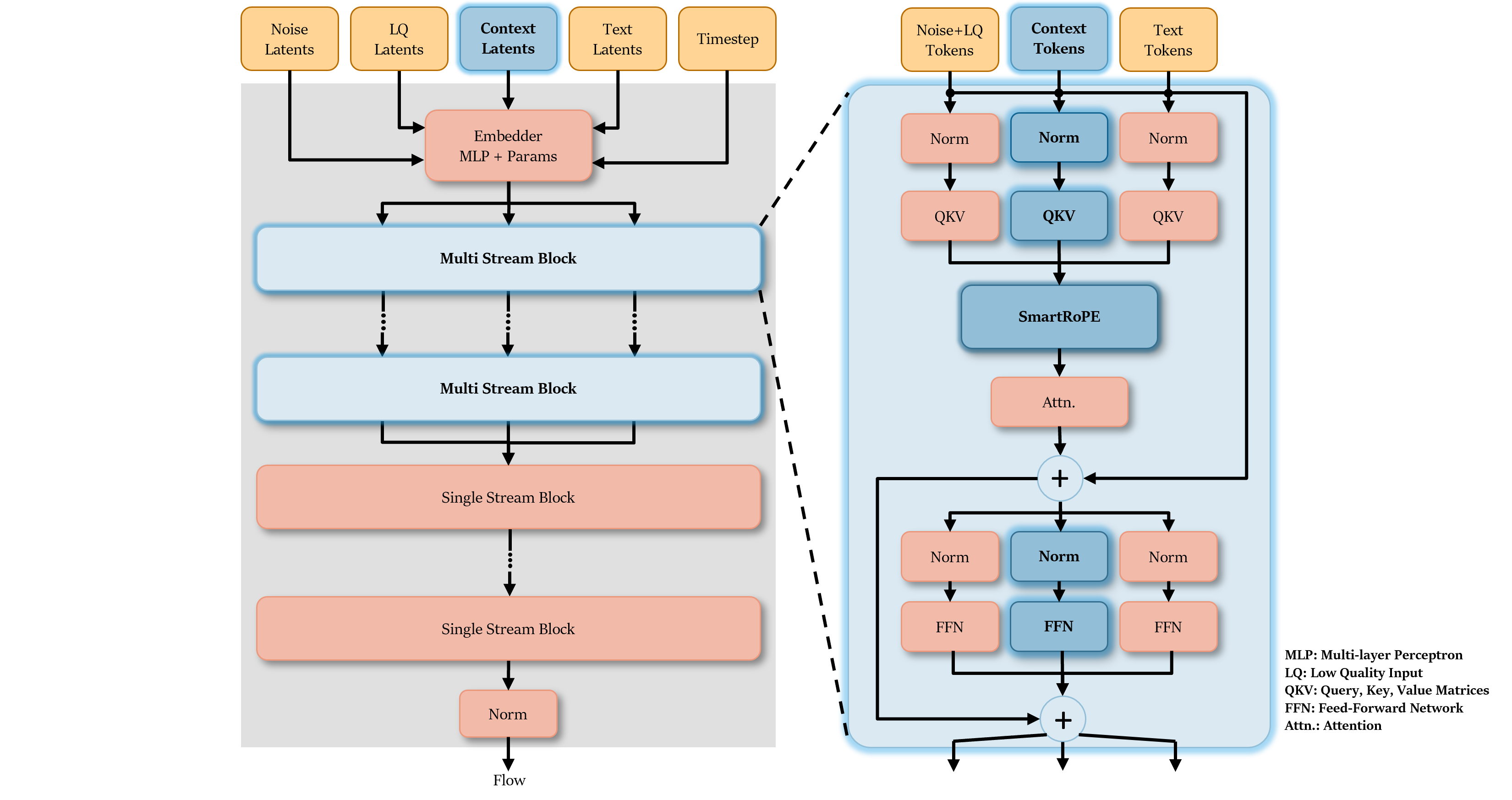}
\caption{\textbf{LoB-DiT architecture.} We use a diffusion transformer (DiT) to restore the LQ crop along with additional context. This DiT contains novel \textbf{multi-stream blocks} that accept noise, LQ, context and text tokens. To extract repeating patterns from visually similar patches, we introduce \textbf{SmartRoPE} that introduces fractional positional IDs to position the crop accurately within the larger context. 
}
\label{fig:DiT}
\end{figure*}
}

\newcommand{\figuresamples}{
\begin{figure*}[t]
  \centering
  \setlength{\tabcolsep}{1pt}      
  \newcommand{\imgw}{0.185\linewidth}  

  \begin{tabular}{ccccc}
    \includegraphics[width=\imgw]{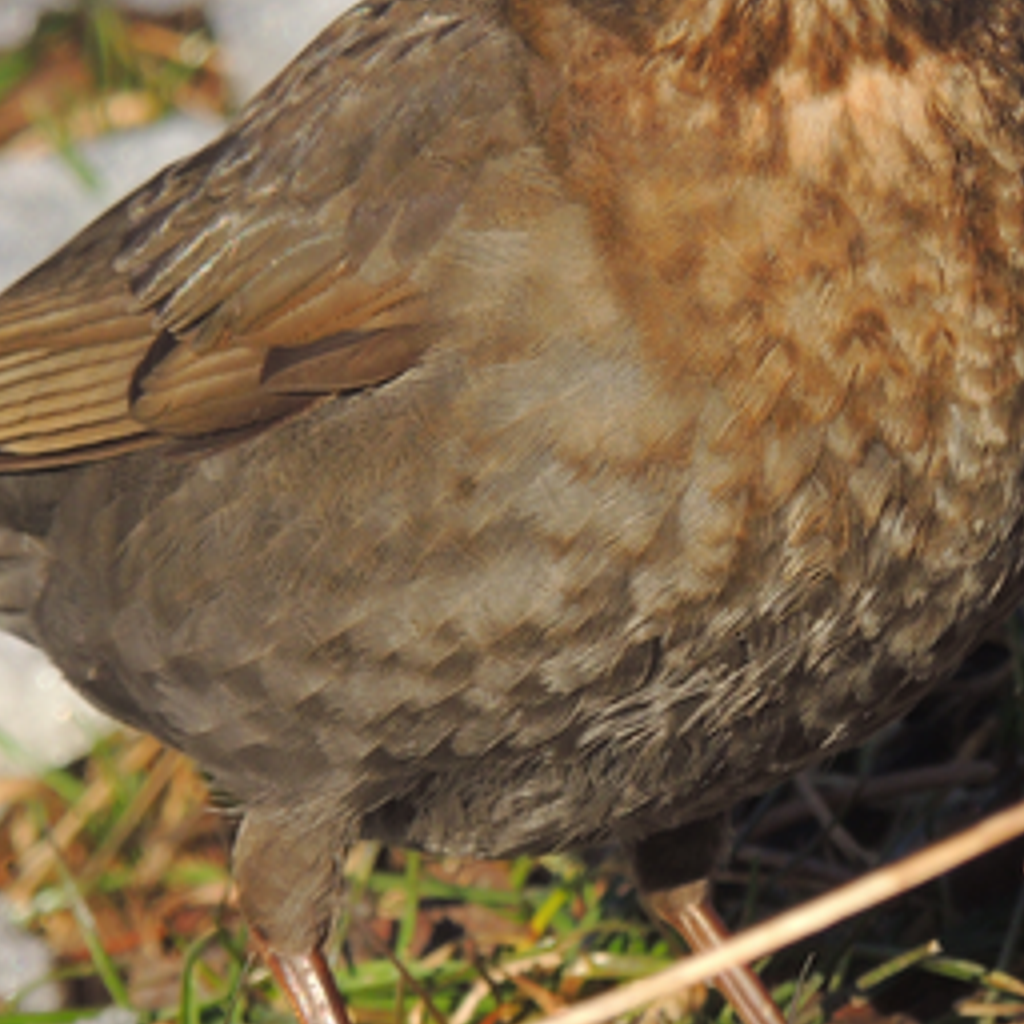} &
    \includegraphics[width=\imgw]{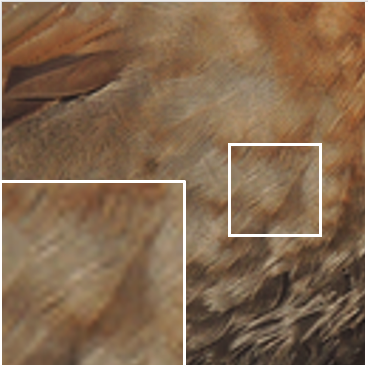} &
    \includegraphics[width=\imgw]{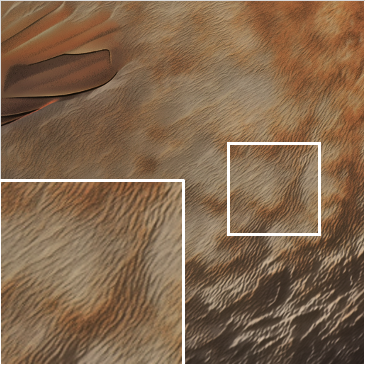} &
    \includegraphics[width=\imgw]{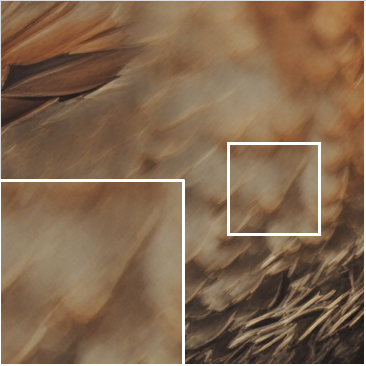} &
    \includegraphics[width=\imgw]{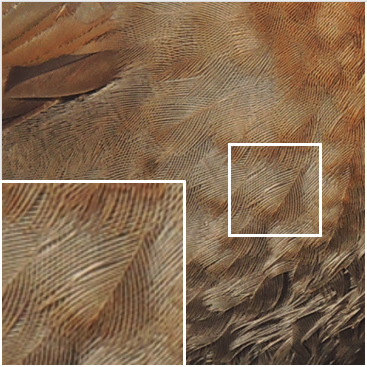} \vspace{-0.4ex}\\
    \includegraphics[width=\imgw]{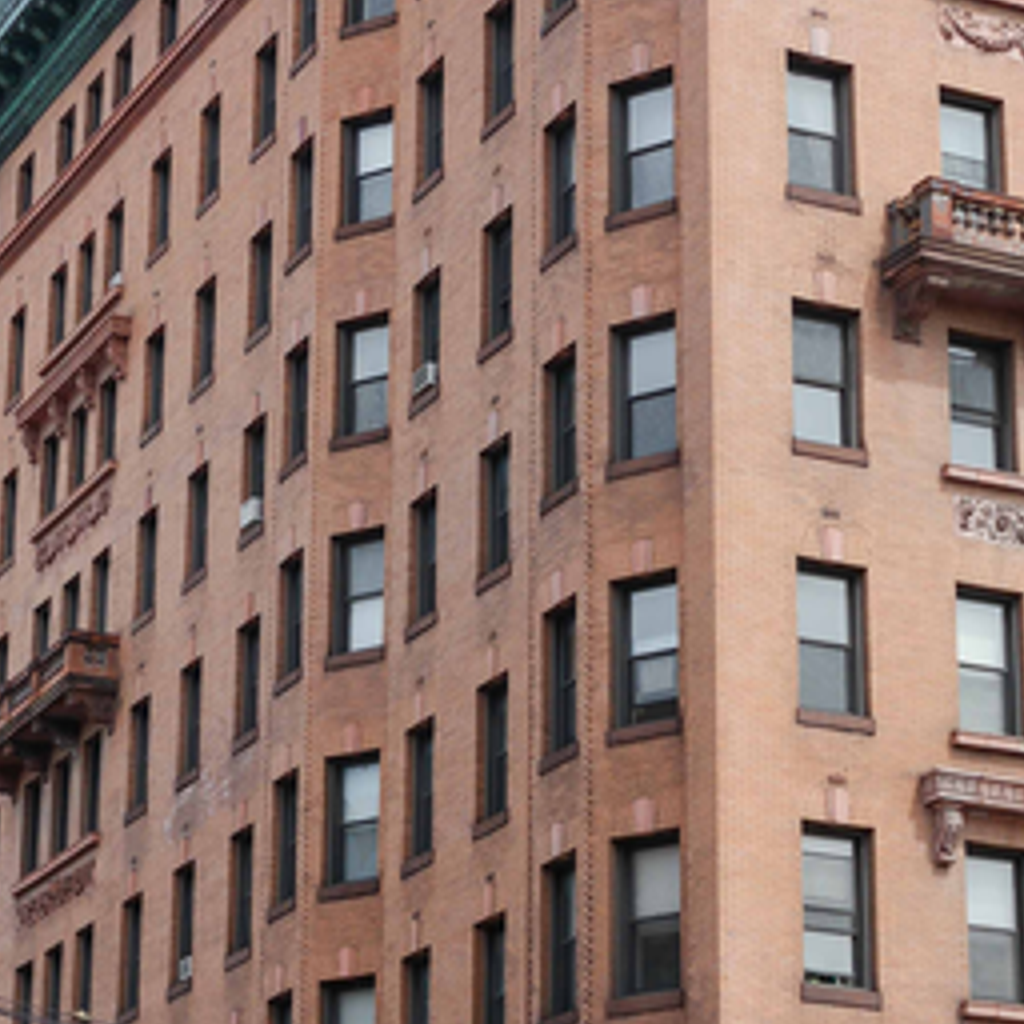} &
    \includegraphics[width=\imgw]{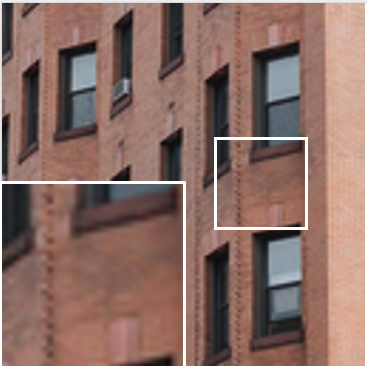} &
    \includegraphics[width=\imgw]{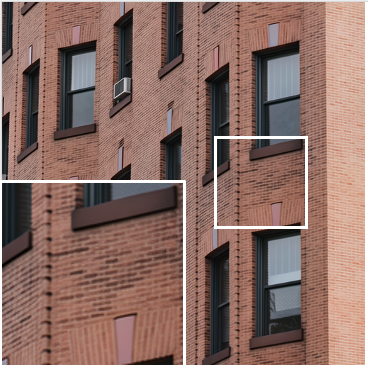} &
    \includegraphics[width=\imgw]{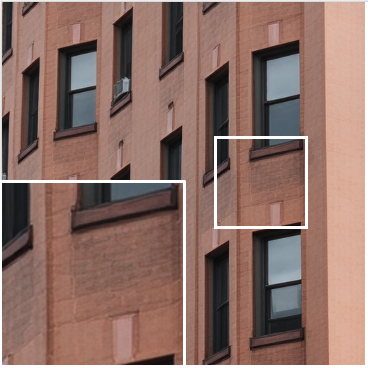} &
    \includegraphics[width=\imgw]{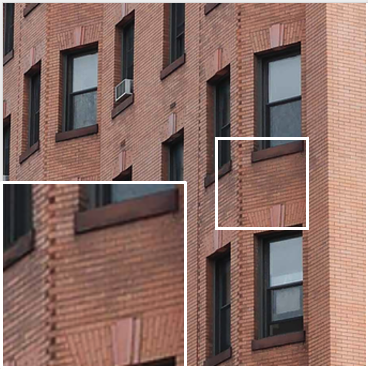} \vspace{-0.4ex}\\
    \includegraphics[width=\imgw]{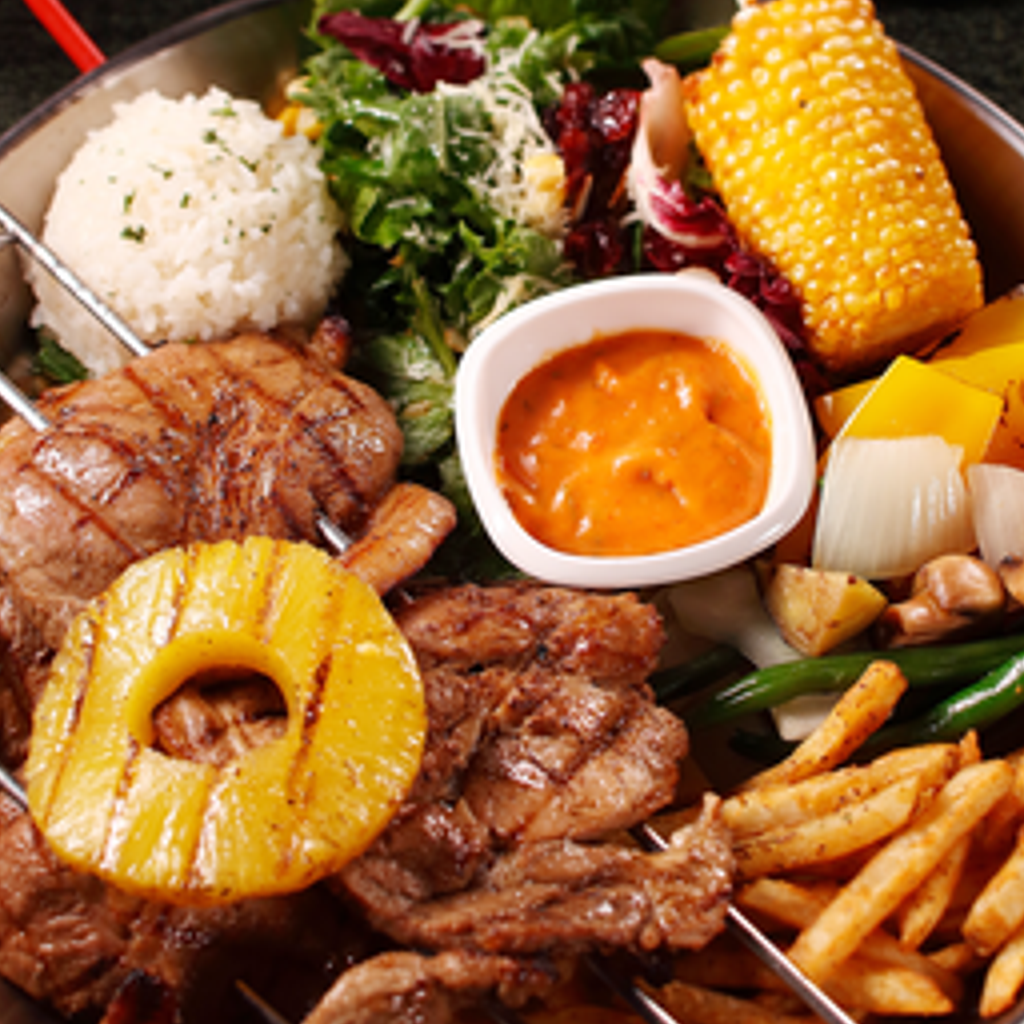} &
    \includegraphics[width=\imgw]{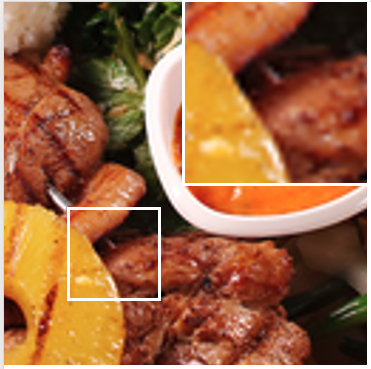} &
    \includegraphics[width=\imgw]{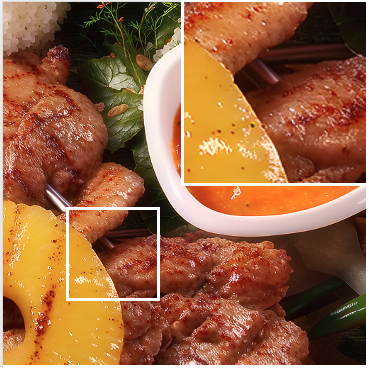} &
    \includegraphics[width=\imgw]{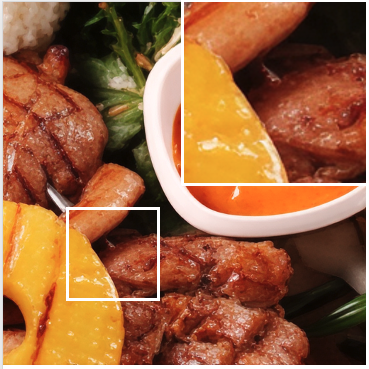} &
    \includegraphics[width=\imgw]{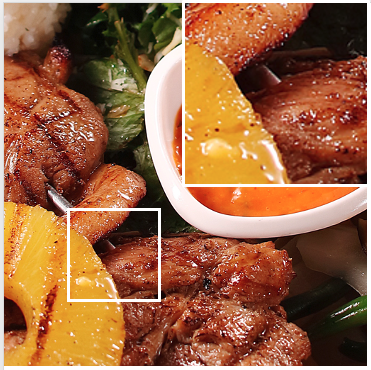} \vspace{-0.4ex}\\
    \includegraphics[width=\imgw]{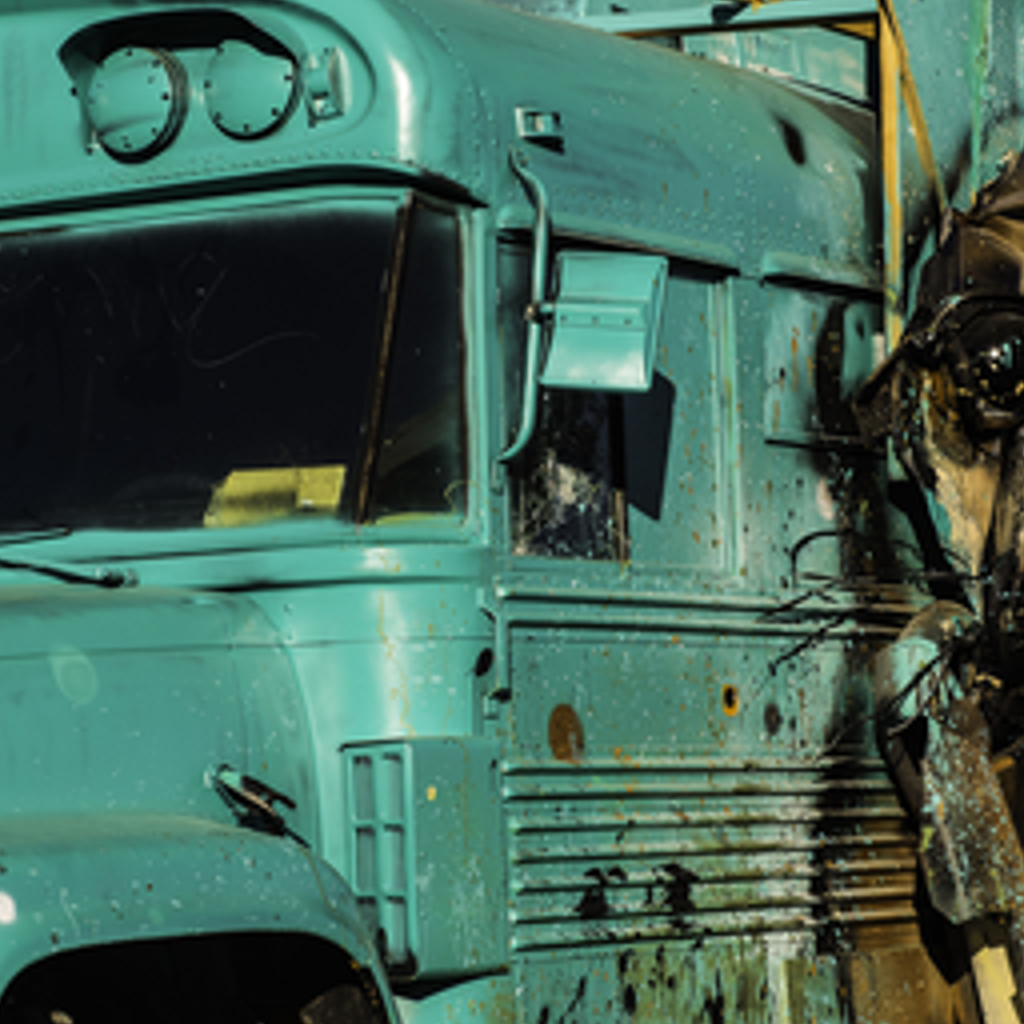} &
    \includegraphics[width=\imgw]{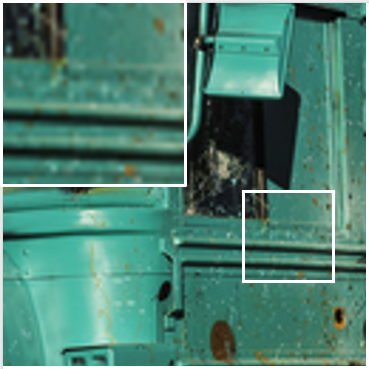} &
    \includegraphics[width=\imgw]{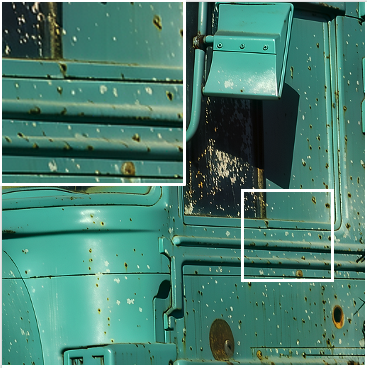} &
    \includegraphics[width=\imgw]{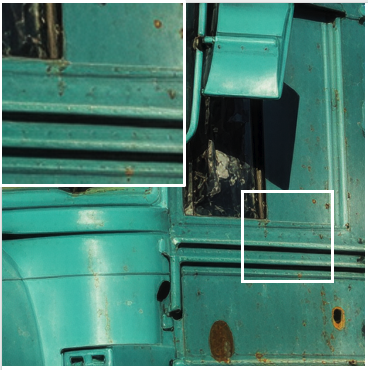} &
    \includegraphics[width=\imgw]{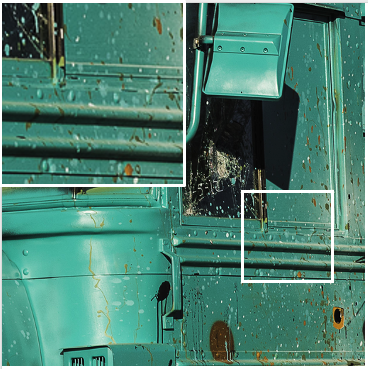} 
    \vspace{-0.4ex}\\
    \small Context & \small LQ & \small LOB-SR & \small CoZ~\cite{kim2026chain} & \small GT
  \end{tabular}
  \caption{\textbf{Qualitative evaluation.} First two rows show samples from DIV2K-Train \cite{agustsson2017ntire} and the next two rows are from DIV8K-Train \cite{gu2019div8k}. 
  LQ is the center crop from the context and each inset features a zoomed-in patch to highlight details. 
  From top to bottom, observe texture in feathers, bricks, searing, and paint.
  \textbf{LOB-SR} restores rich details effectively owing to the broader context available as visual tokens.}
  \label{fig:grid}
\end{figure*}
}

\newlength{\attnimgw}
\newcommand{\rowlabel}[1]{
  \raisebox{0.5\attnimgw}{
    \rotatebox[origin=cB]{90}{
      \adjustbox{max width=0.9\attnimgw}{\scriptsize #1}
    }
  }
}
\newcommand{\figureattention}{
\begin{figure}[t]
  \centering
  \setlength{\tabcolsep}{1pt}
  \setlength{\attnimgw}{0.225\linewidth}

  \begin{tabular}{@{}c cccc@{}}
    \vspace{-0.4ex}\rowlabel{LQ} &
    \includegraphics[width=\attnimgw]{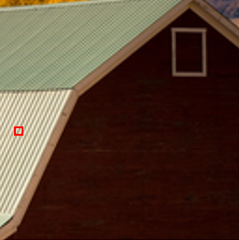} &
    \includegraphics[width=\attnimgw]{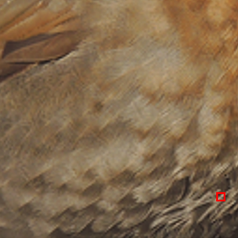} &
    \includegraphics[width=\attnimgw]{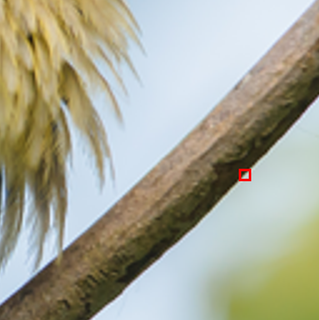} &
    \includegraphics[width=\attnimgw]{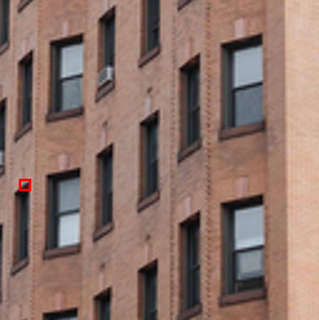}
    \\
    \vspace{-0.4ex}\rowlabel{Concat} &
    \includegraphics[width=\attnimgw]{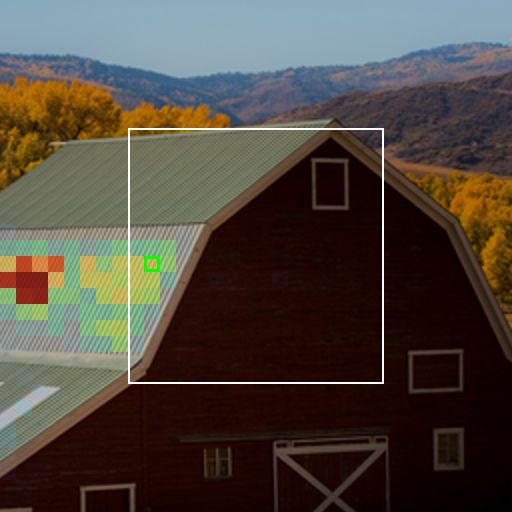} &
    \includegraphics[width=\attnimgw]{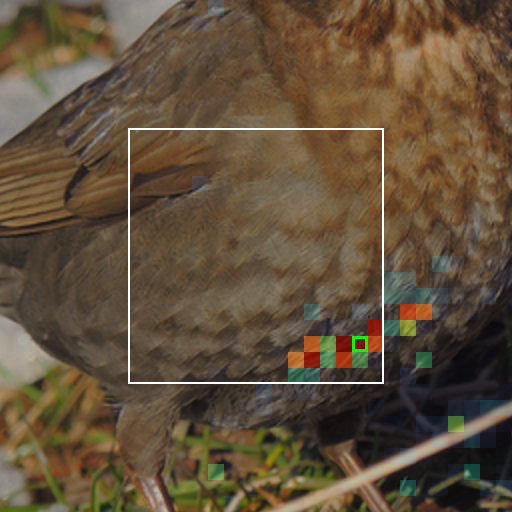} &
    \includegraphics[width=\attnimgw]{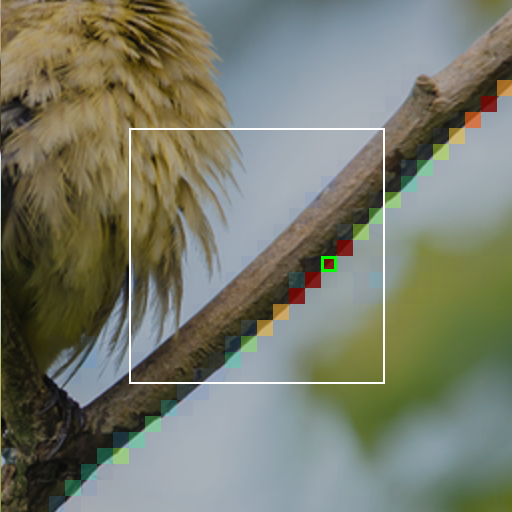} &
    \includegraphics[width=\attnimgw]{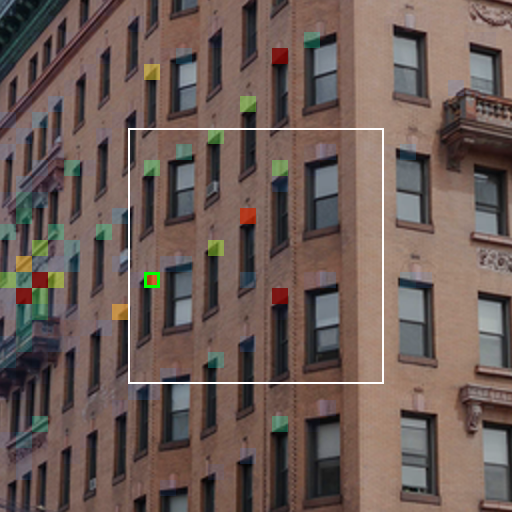}
    \\
    \vspace{-0.4ex}\rowlabel{Concat + SmartRoPE} &
    \includegraphics[width=\attnimgw]{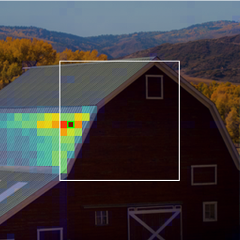} &
    \includegraphics[width=\attnimgw]{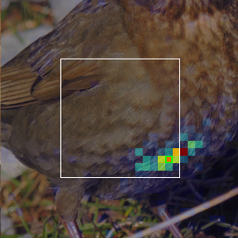} &
    \includegraphics[width=\attnimgw]{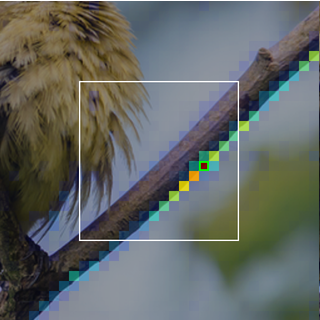} &
    \includegraphics[width=\attnimgw]{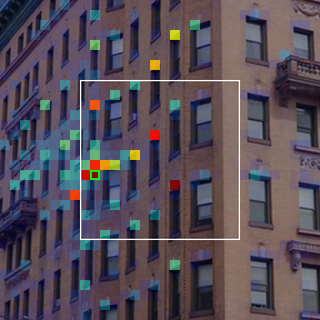}
    \\
    \rowlabel{LOB-DiT} &
    \includegraphics[width=\attnimgw]{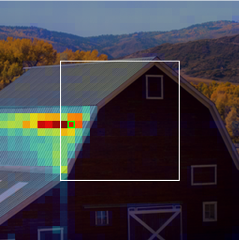} &
    \includegraphics[width=\attnimgw]{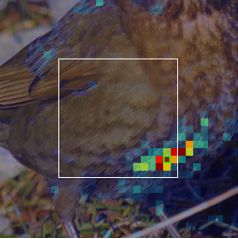} &
    \includegraphics[width=\attnimgw]{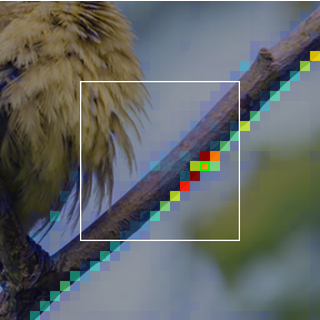} &
    \includegraphics[width=\attnimgw]{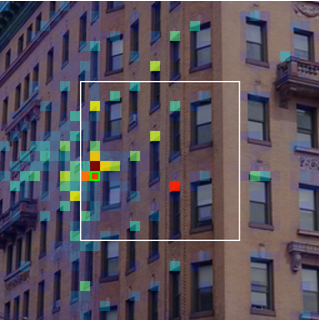}
  \end{tabular}
  \caption{\textbf{Attention maps.} \textbf{(Top row)} LQ samples with a red box highlighting the token being analyzed. \textbf{(Second row)} Baseline attention maps on the broader context from the final dual-stream block of a FLUX.2 concat model \textit{without} SmartRoPE. Notice how attention is unusually high (seen as red squares) in unexpected locations. \textbf{(Third row)} Attention in a FLUX.2 concat model \textit{with} SmartRoPE corresponds more accurately with the LQ token. \textbf{(Bottom row)} Attention in the final multi-stream block of LOB-DiT shows a balance between localization and attention to context.}
  \label{fig:attnmaps}
\end{figure}
}

\newcommand{\figuresmart}{
\begin{figure}[t]
  \centering
  \setlength{\tabcolsep}{1pt}      
  \newcommand{\imgw}{0.4\linewidth} 
  \begin{tabular}{cc}
    \includegraphics[width=0.395\linewidth]{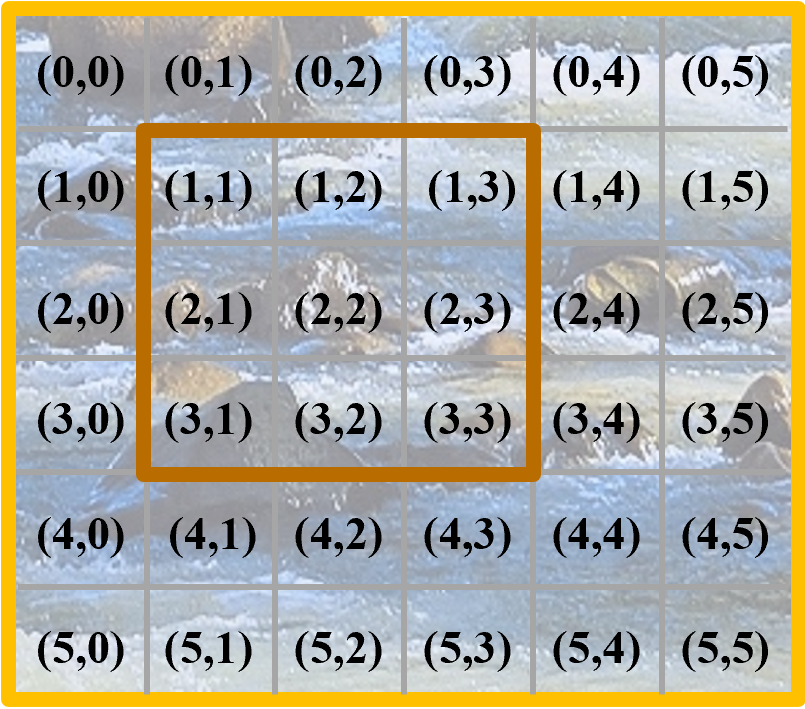} & \hspace{0.7ex}
    \includegraphics[width=\imgw]{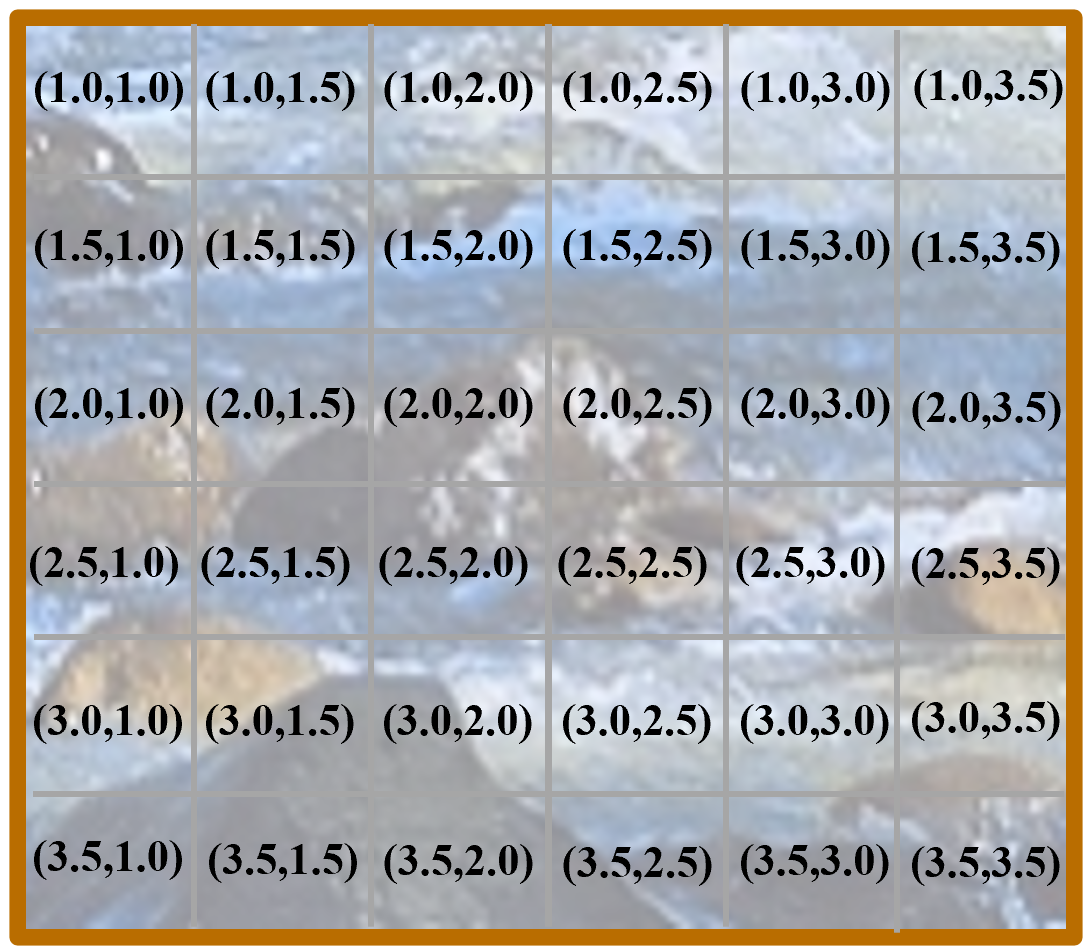} \\
    (a) Context & \hspace{0.7ex} (b) LQ
  \end{tabular}
  \caption{\textbf{SmartRoPE.} Grid shoes positional IDs for context and LQ images used in the computation of rotary positional embedding. While context position IDs are integral, LQ position IDs can be fractional to accurately locate the LQ within the context.}
  \label{fig:SmartRoPE}
\end{figure}
}


\newcommand{\figuresuppattnmaps}{%
\begin{figure}[t]
  \centering
  \newcommand{\saimgw}{0.75\linewidth} 
  \includegraphics[width=\saimgw]{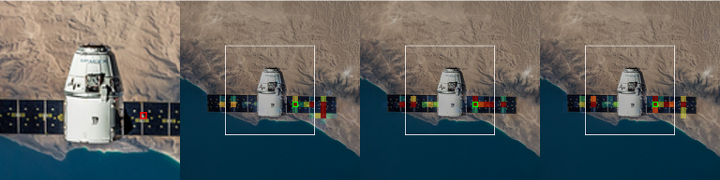}\par\vspace{2pt}
  \includegraphics[width=\saimgw]{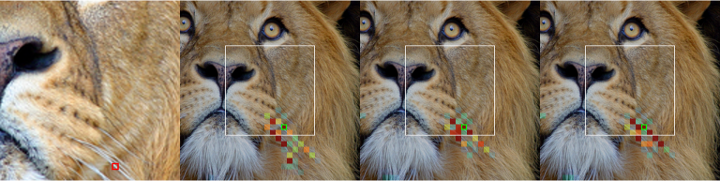}\par\vspace{2pt}
  \includegraphics[width=\saimgw]{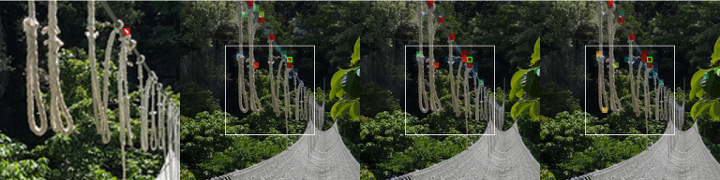}\par\vspace{2pt}
  \includegraphics[width=\saimgw]{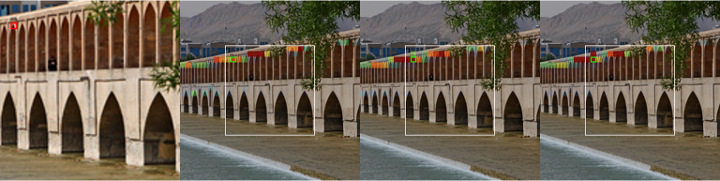}\par\vspace{2pt}
  \includegraphics[width=\saimgw]{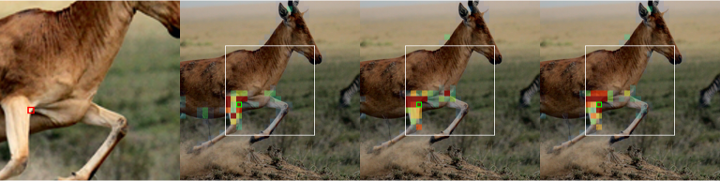}\par\vspace{2pt}
  \includegraphics[width=\saimgw]{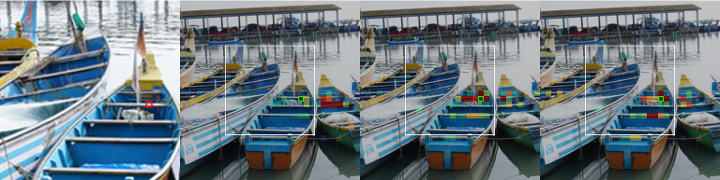}\par\vspace{3pt}
  {\scriptsize\setlength{\tabcolsep}{0pt}%
  \begin{tabularx}{\saimgw}{*{4}{>{\centering\arraybackslash}X}}
    LQ & Concat & Concat + SmartRoPE & LOB-DiT
  \end{tabularx}}
  \caption{\textbf{Additional attention maps.}
  Each row shows an LQ image with a red square marking the inspected token, followed by its attention heatmaps. Compared to the concatenated-context baseline (column 2), SmartRoPE (column 3) focuses attention on the relevant region, and the multi-stream architecture from LOB-DiT (column 4) lets LOB-SR balance localized attention with context exploration.
  }
  \label{fig:suppattnmaps}
\end{figure}
}

\newcommand{\figuremoresamplesdivtwok}{
\begin{figure*}[h]
  \centering
  \setlength{\tabcolsep}{1pt}      
  \newcommand{\imgw}{0.185\linewidth}  

  \begin{tabular}{ccccc}
    \includegraphics[width=\imgw]{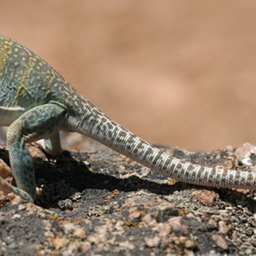} &
    \includegraphics[width=\imgw]{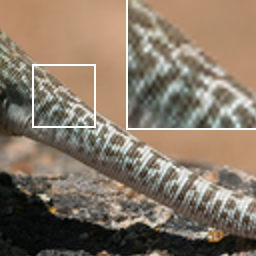} &
    \includegraphics[width=\imgw]{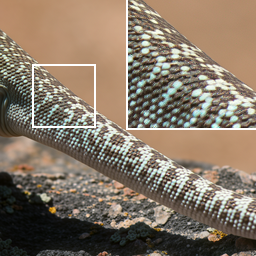} &
    \includegraphics[width=\imgw]{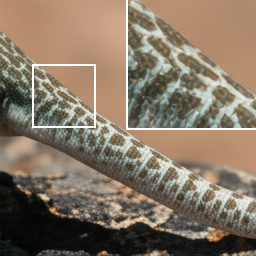} &
    \includegraphics[width=\imgw]{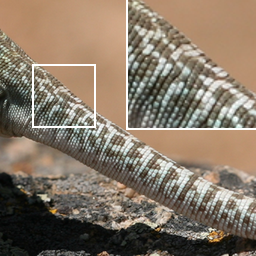} \vspace{-0.4ex}\\
    \includegraphics[width=\imgw]{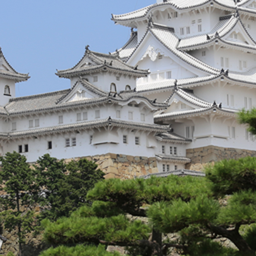} &
    \includegraphics[width=\imgw]{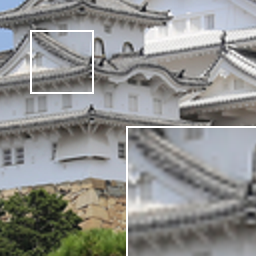} &
    \includegraphics[width=\imgw]{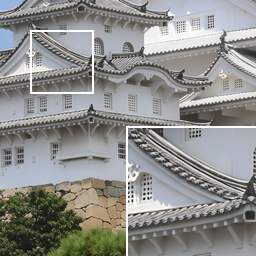} &
    \includegraphics[width=\imgw]{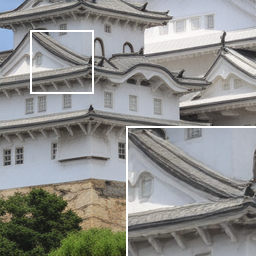} &
    \includegraphics[width=\imgw]{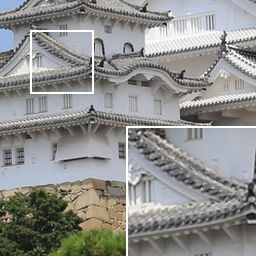} \vspace{-0.4ex}\\
    \includegraphics[width=\imgw]{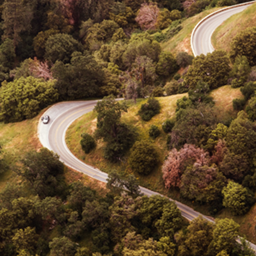} &
    \includegraphics[width=\imgw]{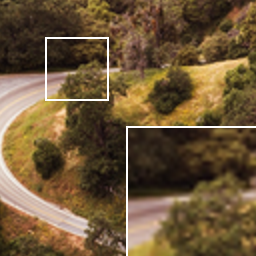} &
    \includegraphics[width=\imgw]{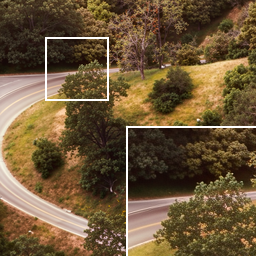} &
    \includegraphics[width=\imgw]{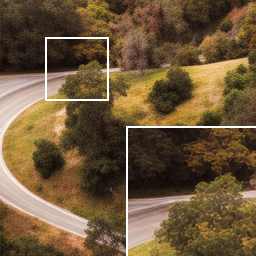} &
    \includegraphics[width=\imgw]{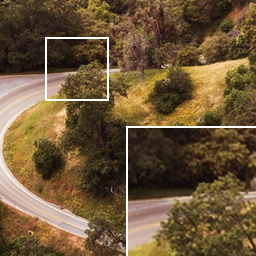} \vspace{-0.4ex}\\
    \includegraphics[width=\imgw]{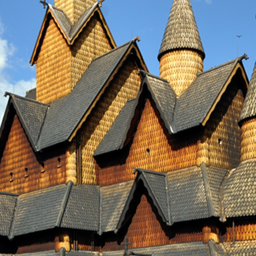} &
    \includegraphics[width=\imgw]{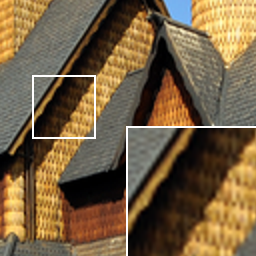} &
    \includegraphics[width=\imgw]{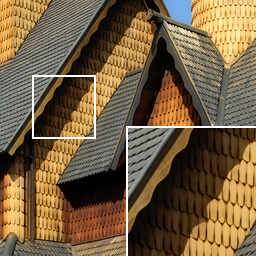} &
    \includegraphics[width=\imgw]{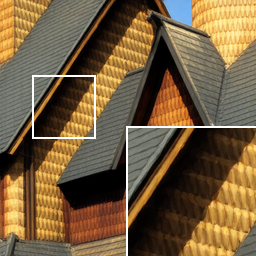} &
    \includegraphics[width=\imgw]{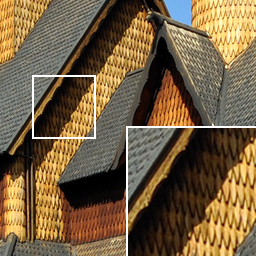} \vspace{-0.4ex}\\
    \includegraphics[width=\imgw]{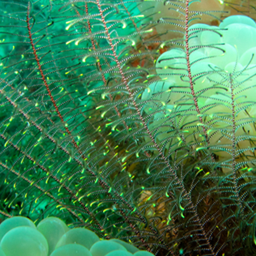} &
    \includegraphics[width=\imgw]{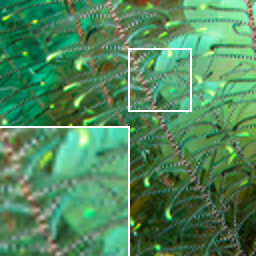} &
    \includegraphics[width=\imgw]{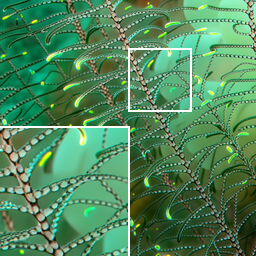} &
    \includegraphics[width=\imgw]{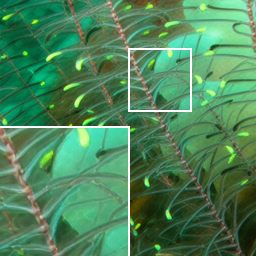} &
    \includegraphics[width=\imgw]{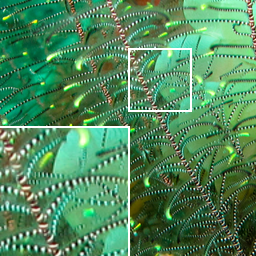} \vspace{-0.4ex}\\
    \includegraphics[width=\imgw]{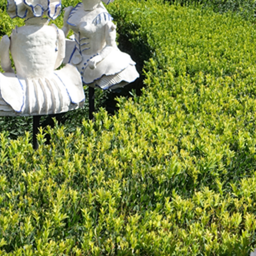} &
    \includegraphics[width=\imgw]{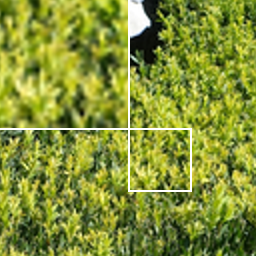} &
    \includegraphics[width=\imgw]{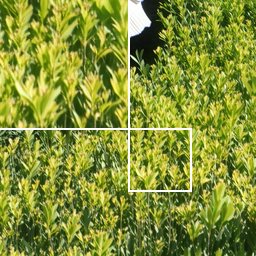} &
    \includegraphics[width=\imgw]{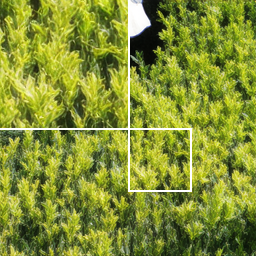} &
    \includegraphics[width=\imgw]{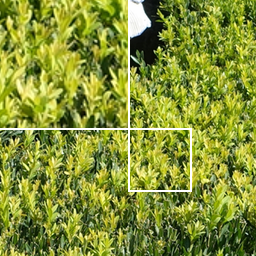} \vspace{-0.4ex}\\
    \small Context & \small LQ & \small LOB-SR & \small CoZ~\cite{kim2026chain} & \small GT
  \end{tabular}
  \caption{\textbf{Additional samples from DIV2K-Train.} 
  LQ is the center crop from the context and each inset features a zoomed-in patch to highlight details. 
  From top to bottom, observe texture in scales, roof, tree, facade, feathery arms and leaves.}
  \label{fig:moresamplesdivtwok}
\end{figure*}
}

\newcommand{\figuremoresamplesdiveightk}{
\begin{figure*}[h]
  \centering
  \setlength{\tabcolsep}{1pt}      
  \newcommand{\imgw}{0.19\linewidth}  

  \begin{tabular}{ccccc}
    \includegraphics[width=\imgw]{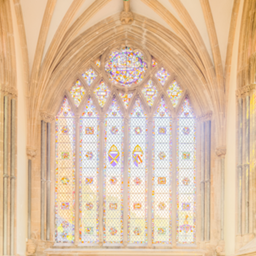} &
    \includegraphics[width=\imgw]{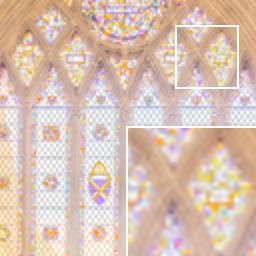} &
    \includegraphics[width=\imgw]{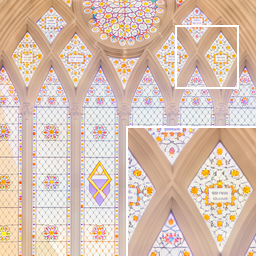} &
    \includegraphics[width=\imgw]{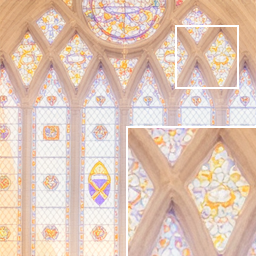} &
    \includegraphics[width=\imgw]{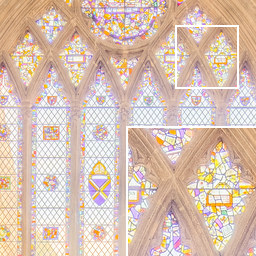} \vspace{-0.4ex}\\
    \includegraphics[width=\imgw]{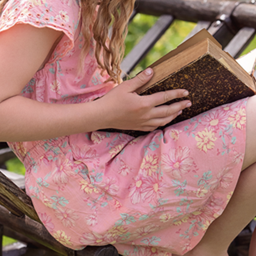} &
    \includegraphics[width=\imgw]{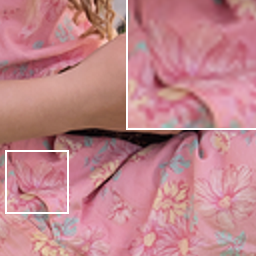} &
    \includegraphics[width=\imgw]{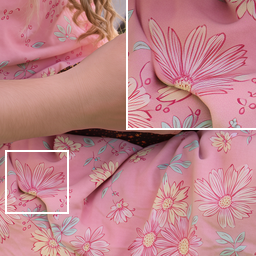} &
    \includegraphics[width=\imgw]{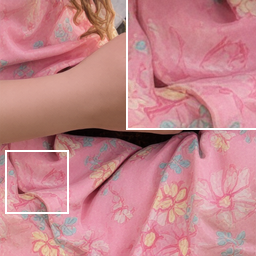} &
    \includegraphics[width=\imgw]{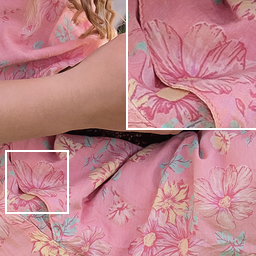} \vspace{-0.4ex}\\
    \includegraphics[width=\imgw]{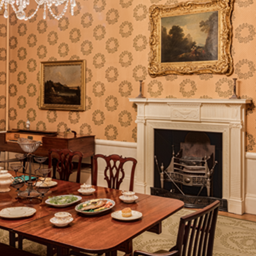} &
    \includegraphics[width=\imgw]{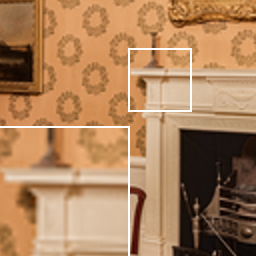} &
    \includegraphics[width=\imgw]{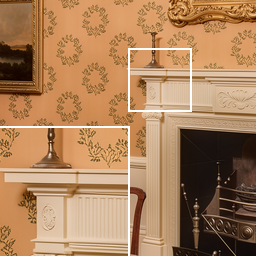} &
    \includegraphics[width=\imgw]{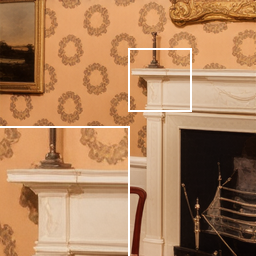} &
    \includegraphics[width=\imgw]{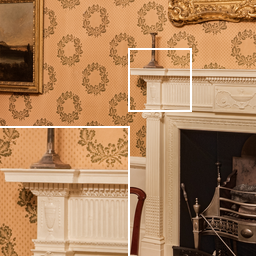} \vspace{-0.4ex}\\
    \includegraphics[width=\imgw]{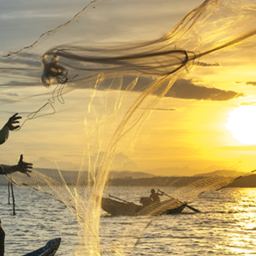} &
    \includegraphics[width=\imgw]{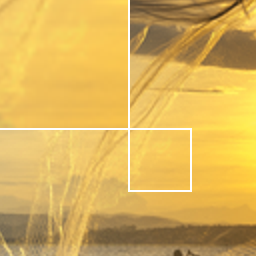} &
    \includegraphics[width=\imgw]{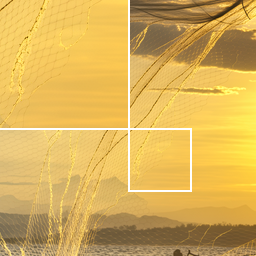} &
    \includegraphics[width=\imgw]{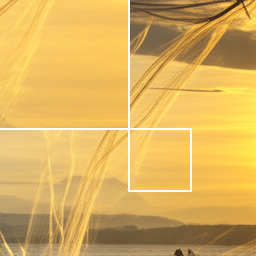} &
    \includegraphics[width=\imgw]{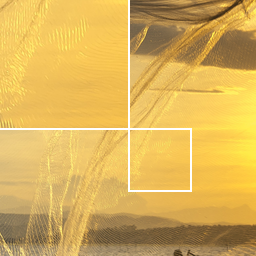} \vspace{-0.4ex}\\
    \includegraphics[width=\imgw]{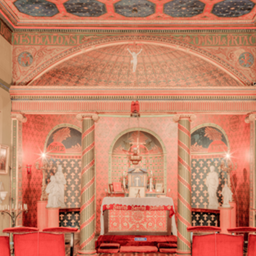} &
    \includegraphics[width=\imgw]{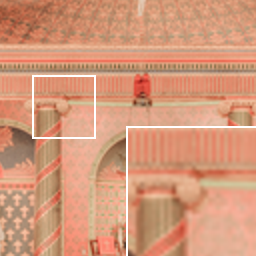} &
    \includegraphics[width=\imgw]{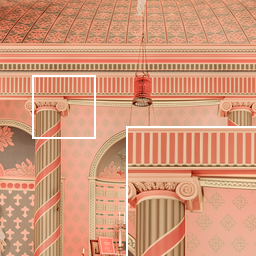} &
    \includegraphics[width=\imgw]{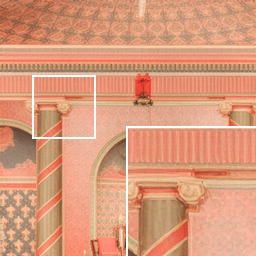} &
    \includegraphics[width=\imgw]{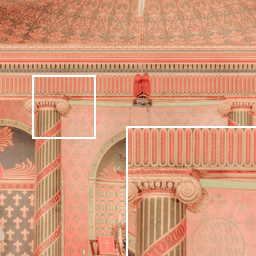} \vspace{-0.4ex}\\
    \includegraphics[width=\imgw]{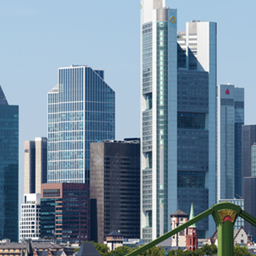} &
    \includegraphics[width=\imgw]{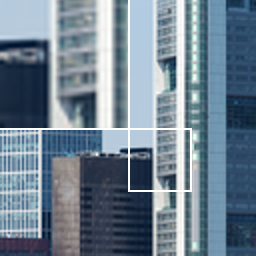} &
    \includegraphics[width=\imgw]{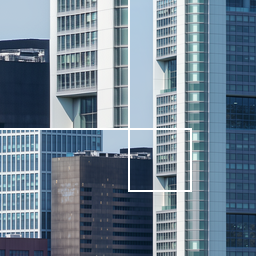} &
    \includegraphics[width=\imgw]{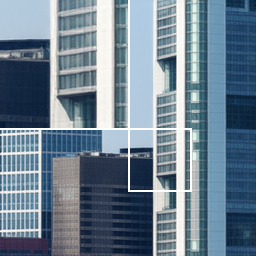} &
    \includegraphics[width=\imgw]{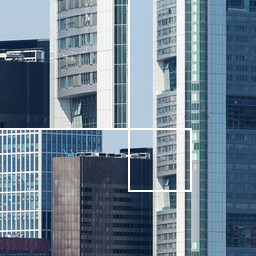} \vspace{-0.4ex}\\
    \small Context & \small LQ & \small LOB-SR & \small CoZ~\cite{kim2026chain} & \small GT
  \end{tabular}
  \caption{\textbf{Additional samples from DIV8K-Train.} 
  LQ is the center crop from the context and each inset features a zoomed-in patch to highlight details. 
  From top to bottom, observe texture in glass, fabric, wallpaper,  fishnet, paint and glass panels.}
  \label{fig:moresamplesdiveightk}
\end{figure*}
}

\newcommand{\figuremorerealcaptures}{
\begin{figure*}
  \centering
  \setlength{\tabcolsep}{1pt}      
  \newcommand{\mrcw}{0.24\linewidth}  

  \begin{tabular}{cccc}
    \includegraphics[width=\mrcw]{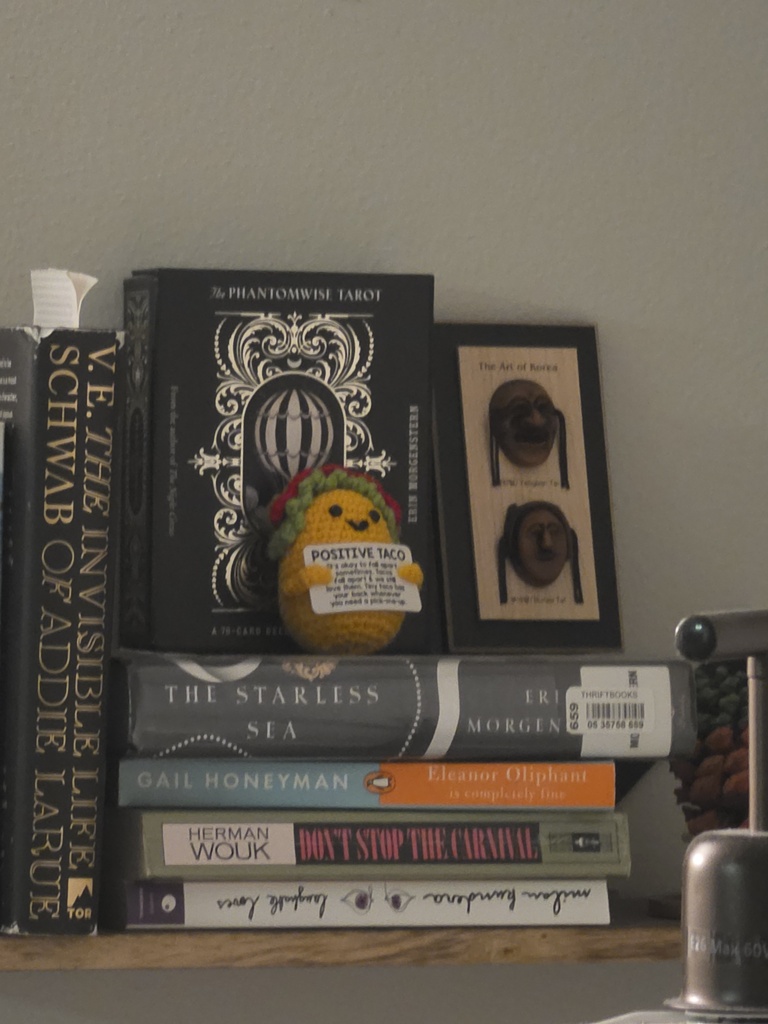} &
    \includegraphics[width=\mrcw]{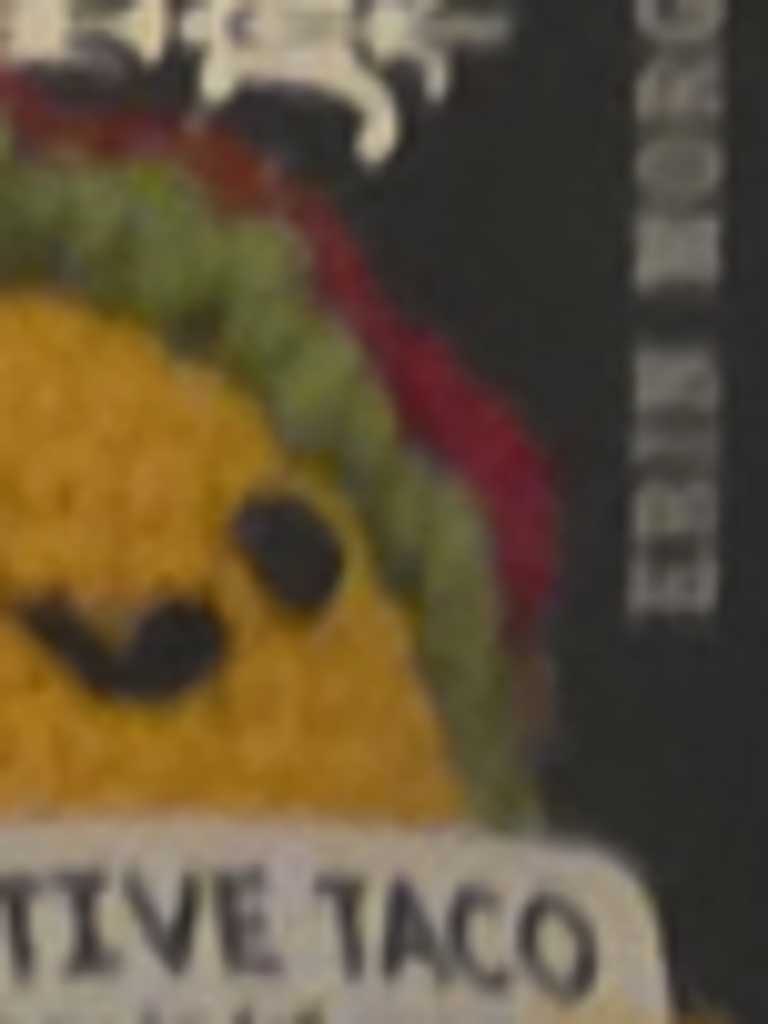} &
    \includegraphics[width=\mrcw]{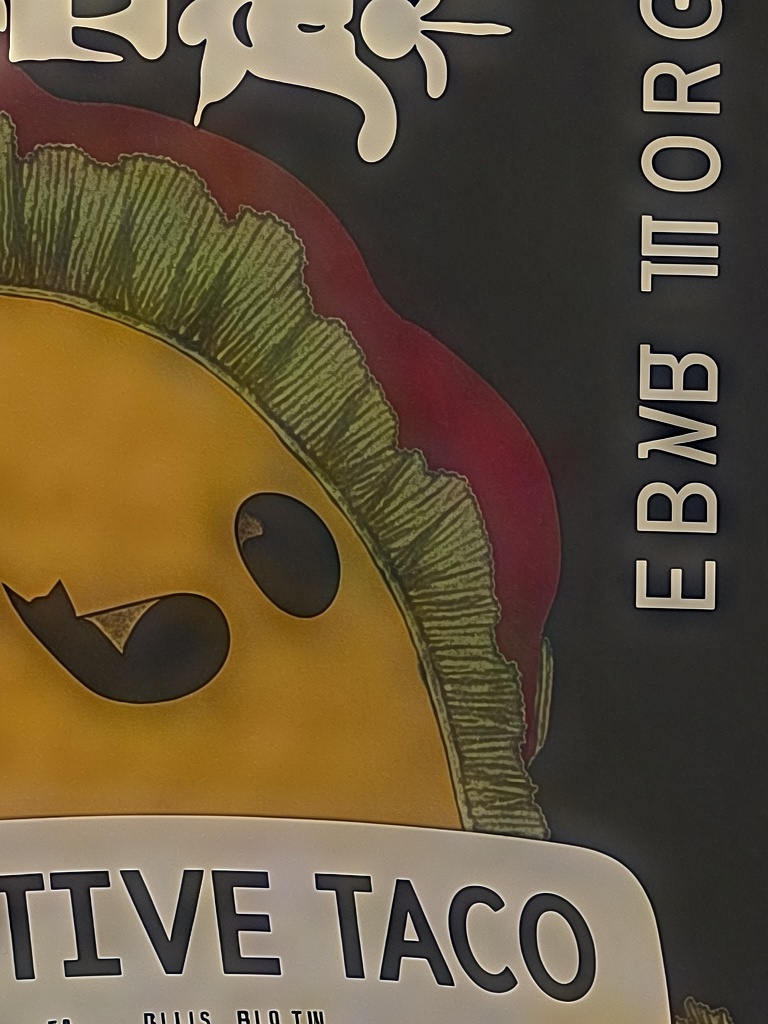} &
    \includegraphics[width=\mrcw]{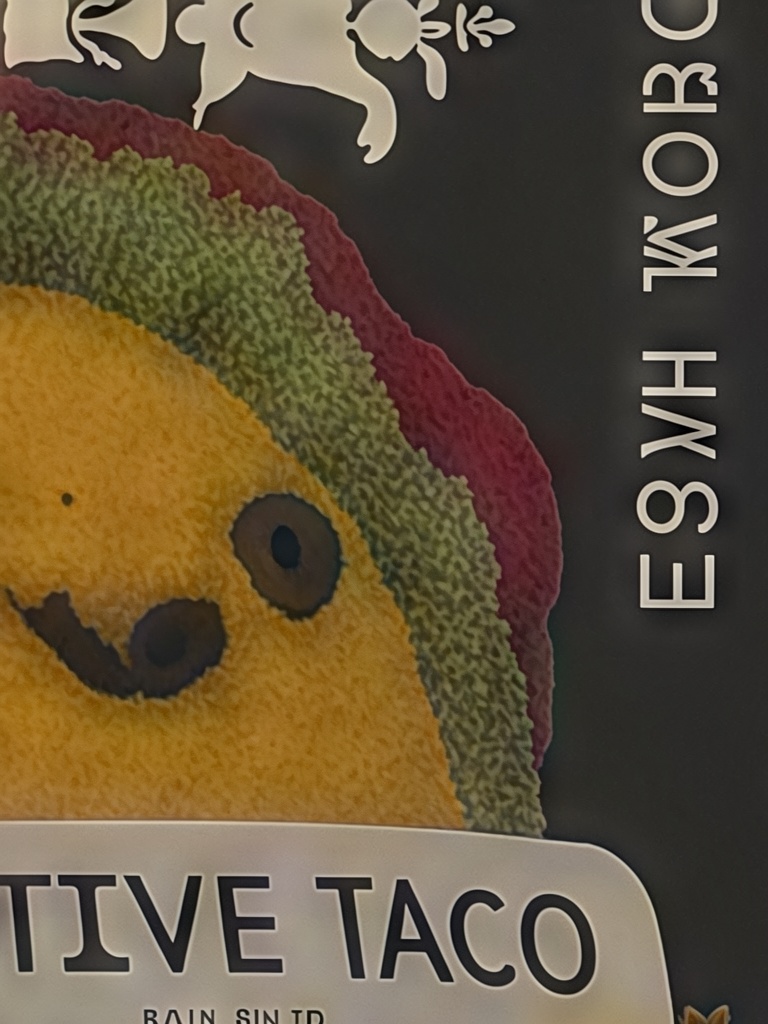} \vspace{-0.4ex}\\
    \includegraphics[width=\mrcw]{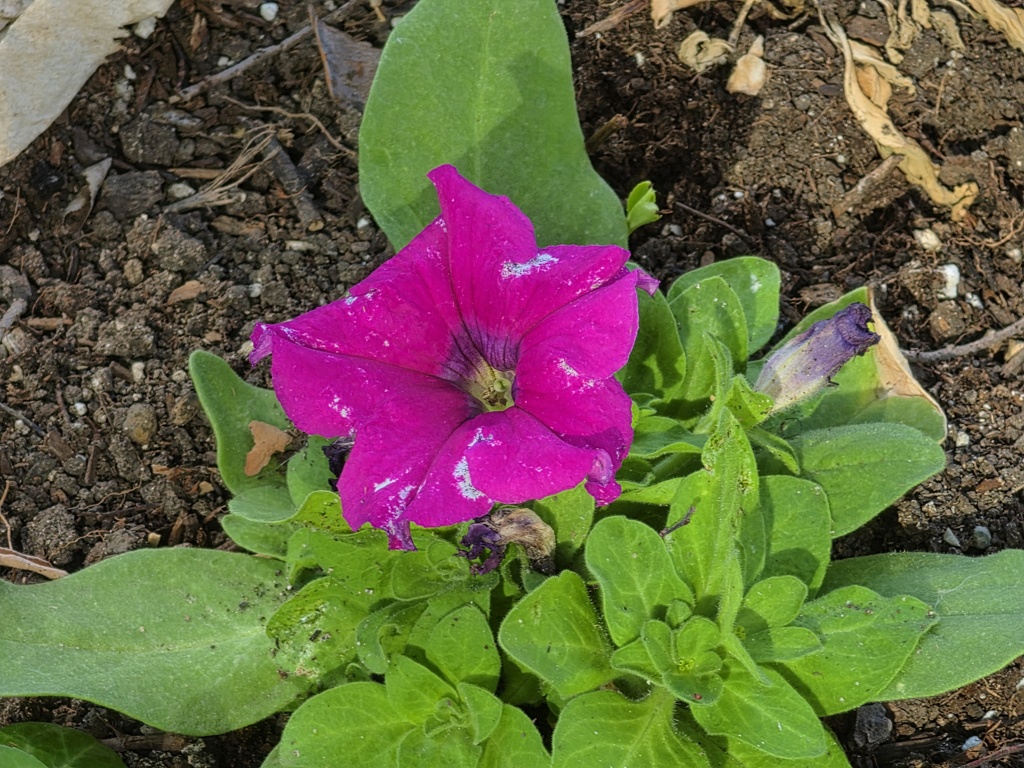} &
    \includegraphics[width=\mrcw]{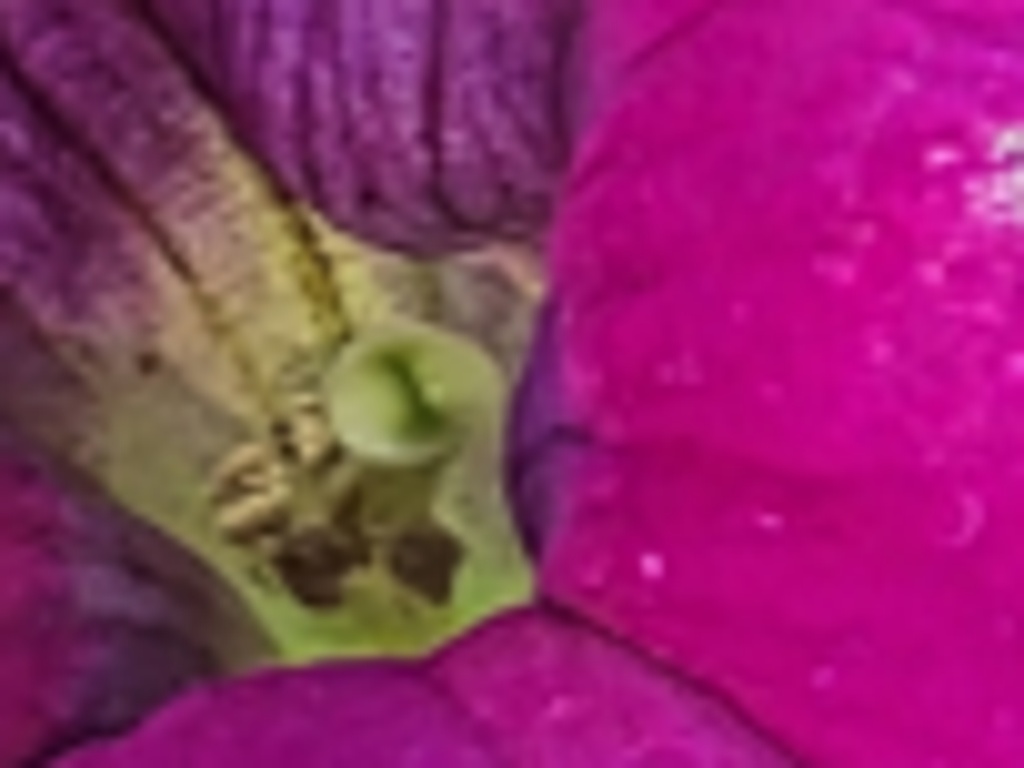} &
    \includegraphics[width=\mrcw]{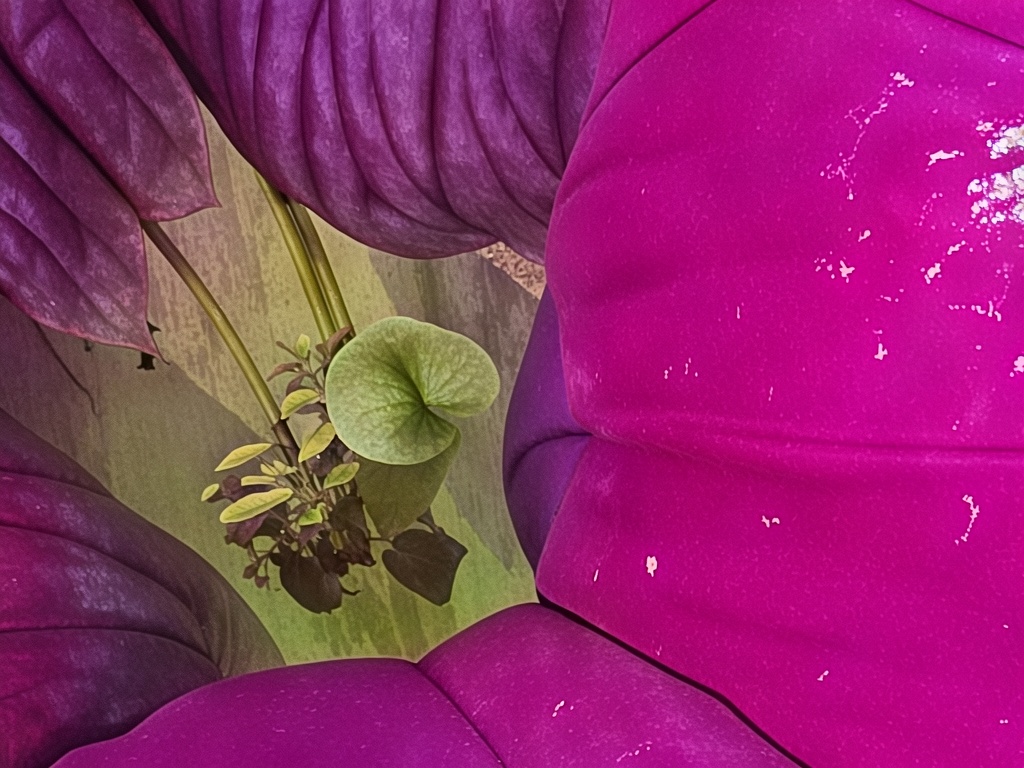} &
    \includegraphics[width=\mrcw]{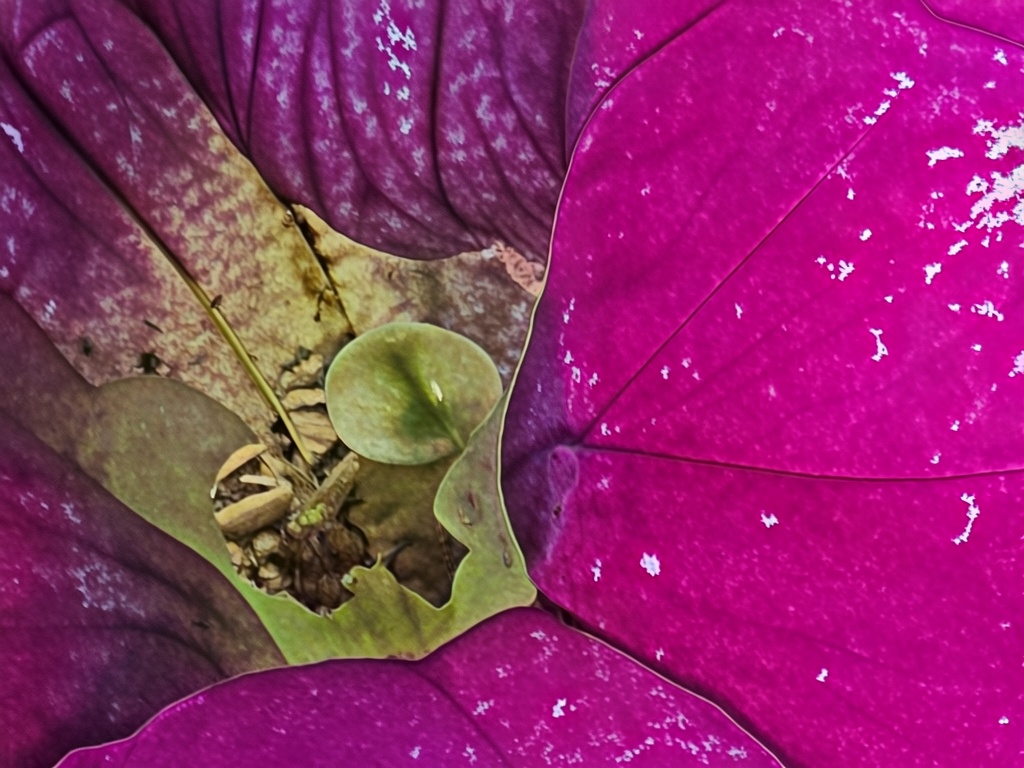} \vspace{-0.4ex}\\
    \includegraphics[width=\mrcw]{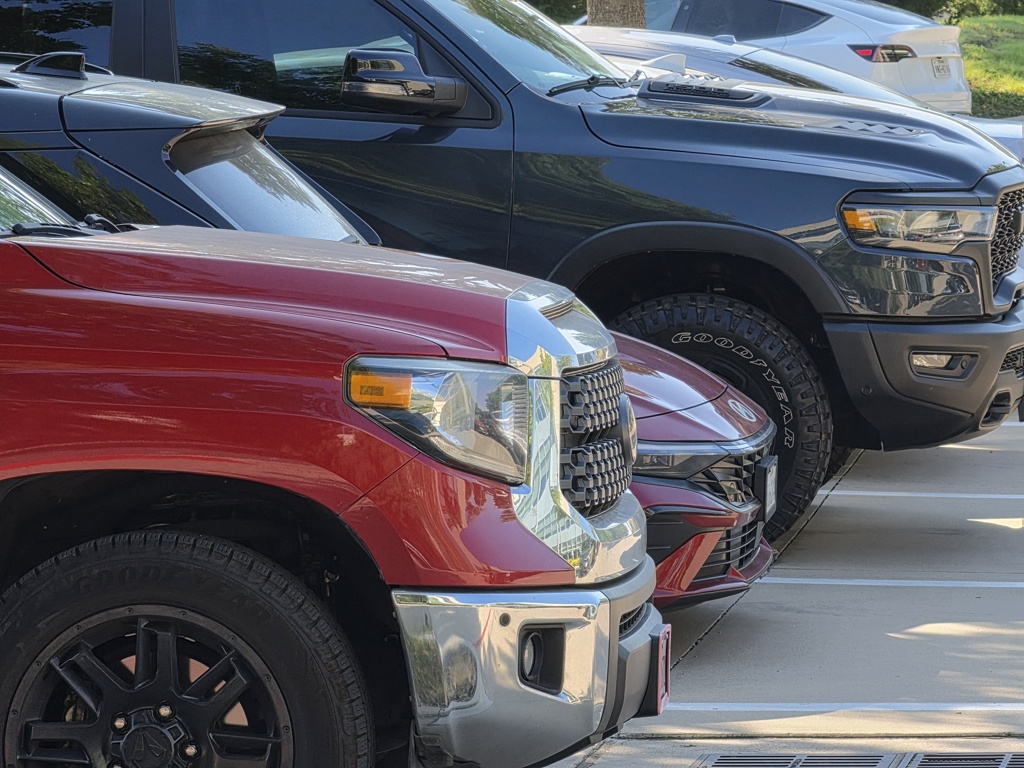} &
    \includegraphics[width=\mrcw]{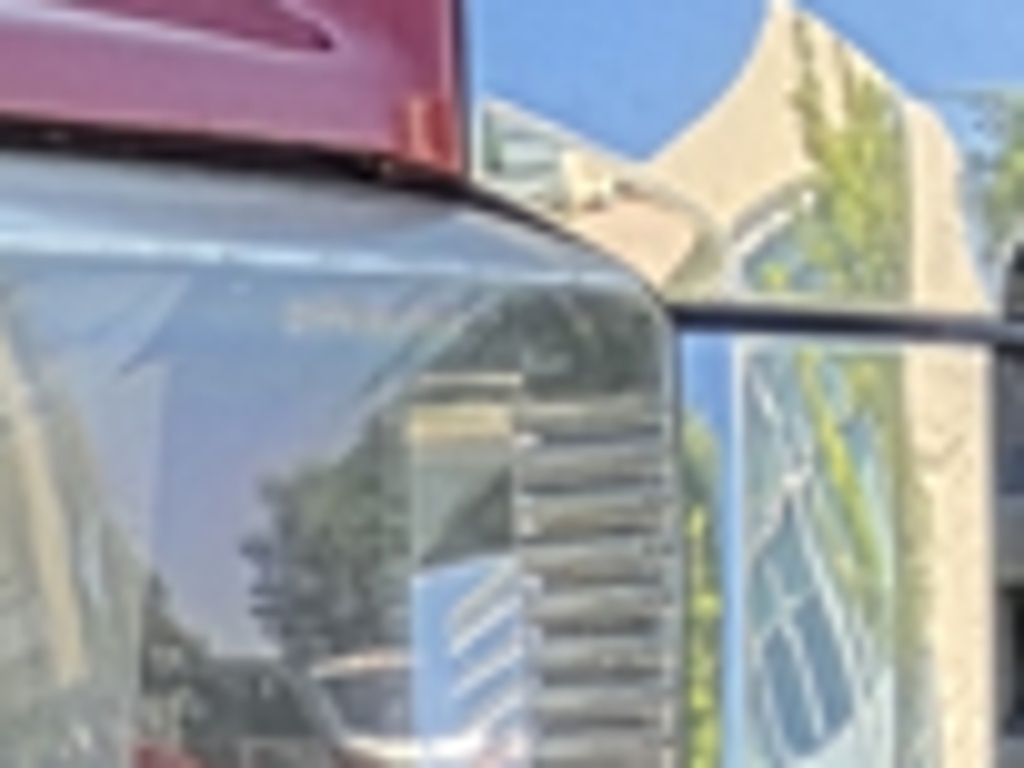} &
    \includegraphics[width=\mrcw]{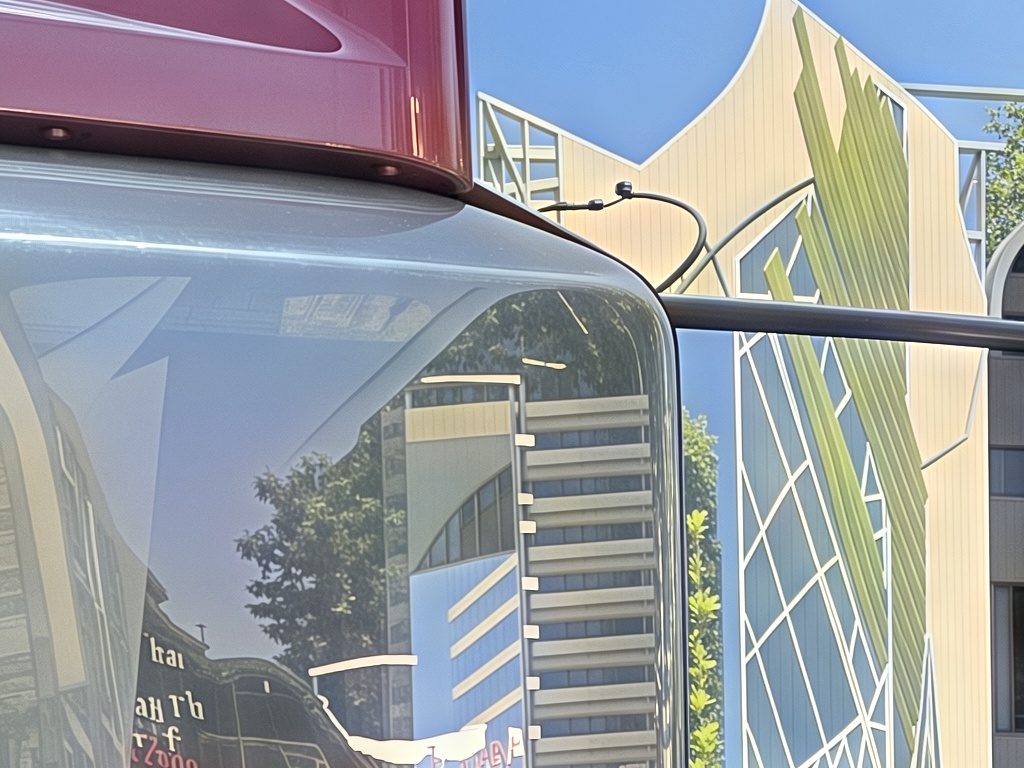} &
    \includegraphics[width=\mrcw]{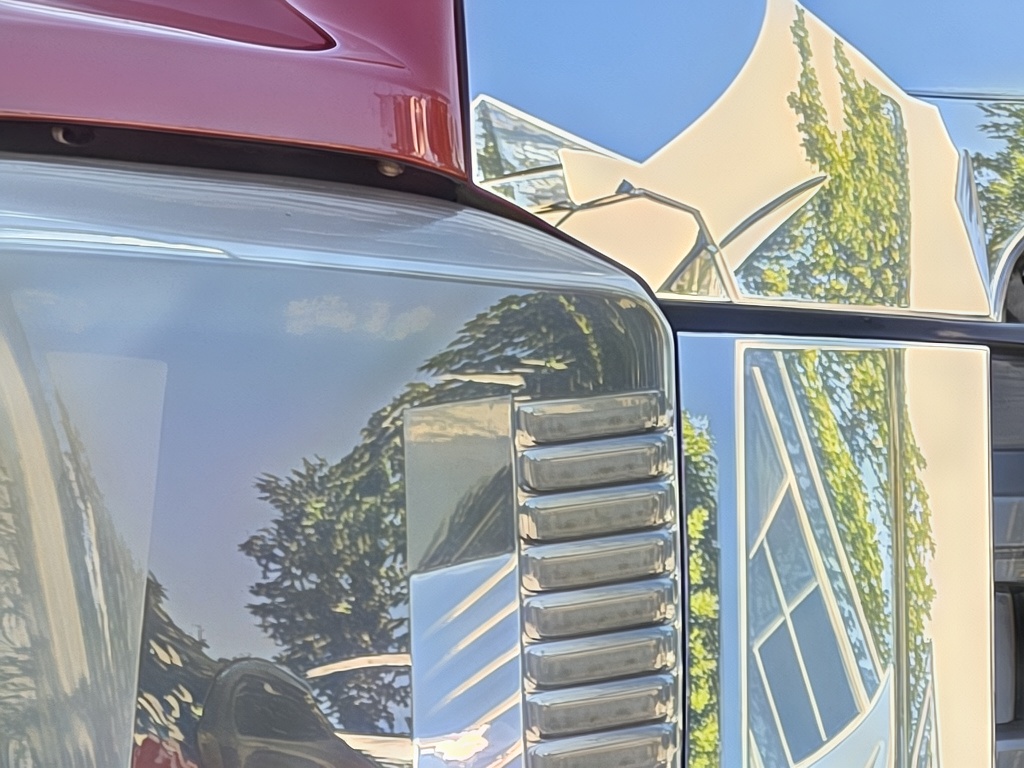} \vspace{-0.4ex}\\
    \includegraphics[width=\mrcw]{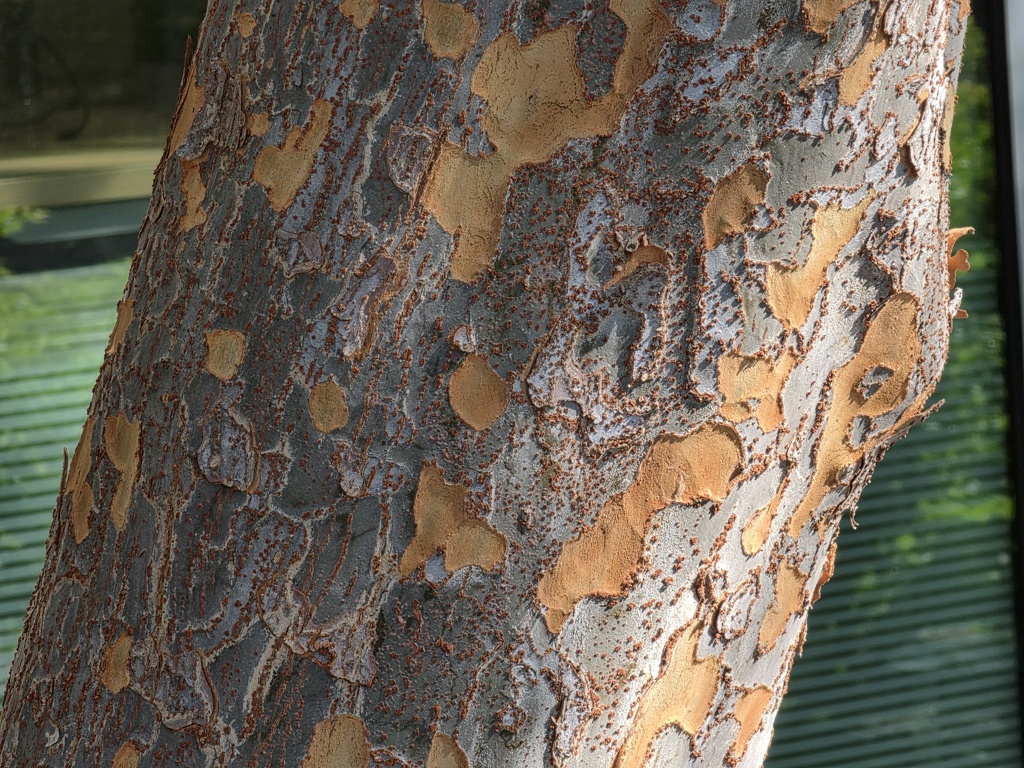} &
    \includegraphics[width=\mrcw]{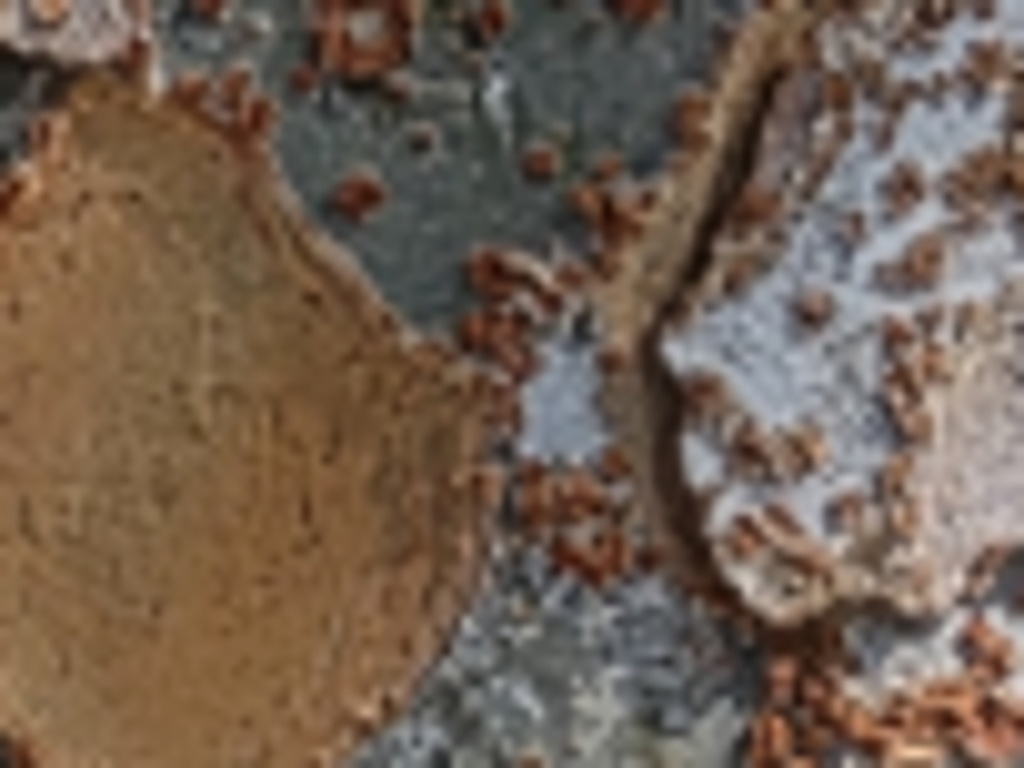} &
    \includegraphics[width=\mrcw]{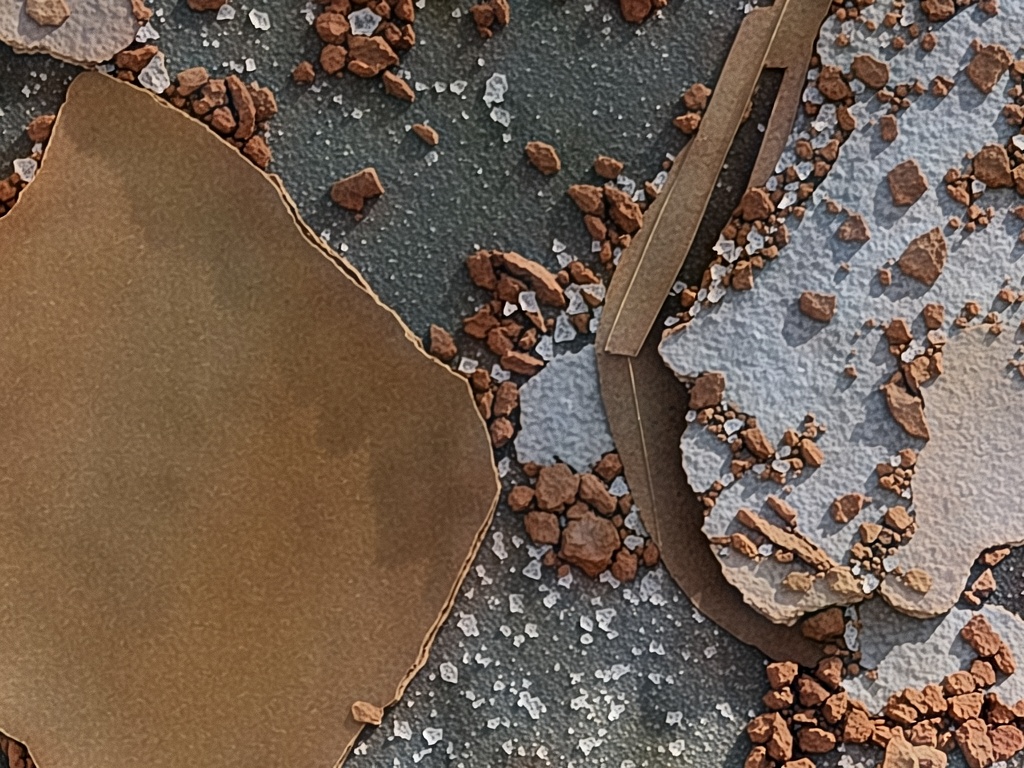} &
    \includegraphics[width=\mrcw]{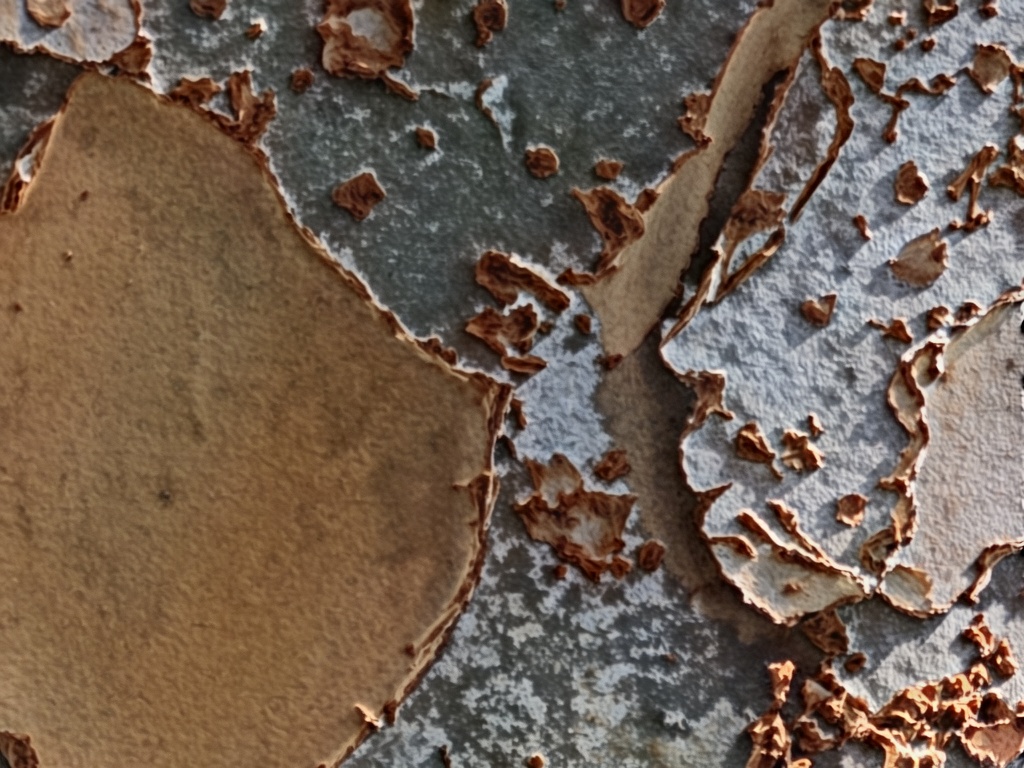} \vspace{-0.4ex}\\
    \includegraphics[width=\mrcw]{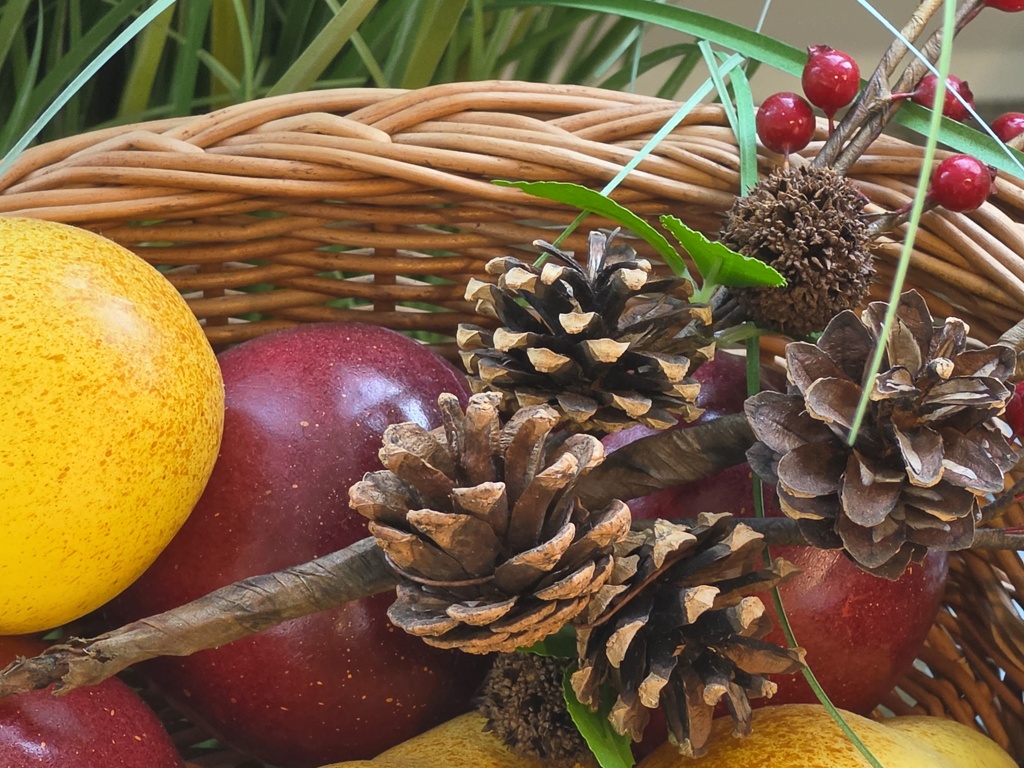} &
    \includegraphics[width=\mrcw]{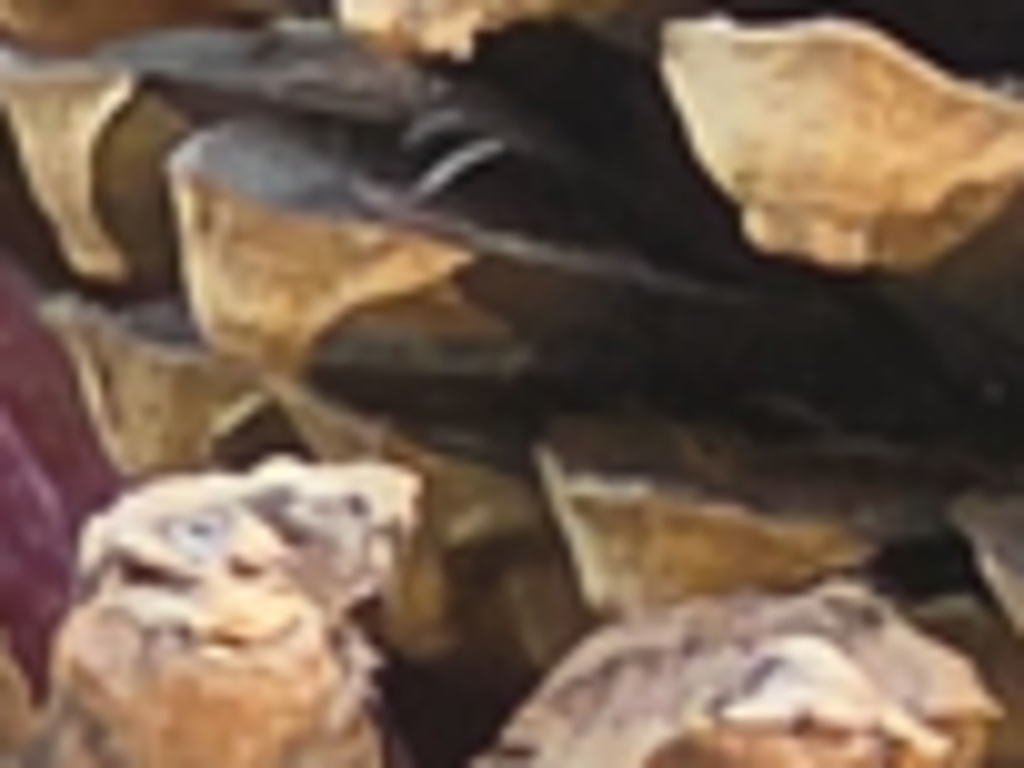} &
    \includegraphics[width=\mrcw]{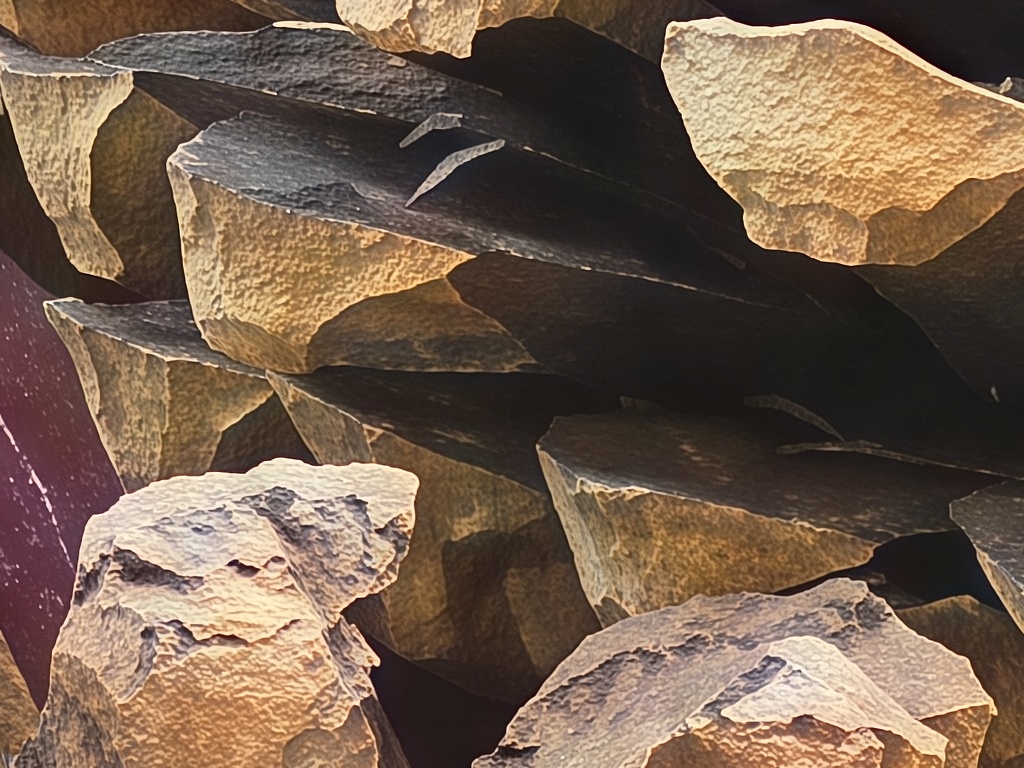} &
    \includegraphics[width=\mrcw]{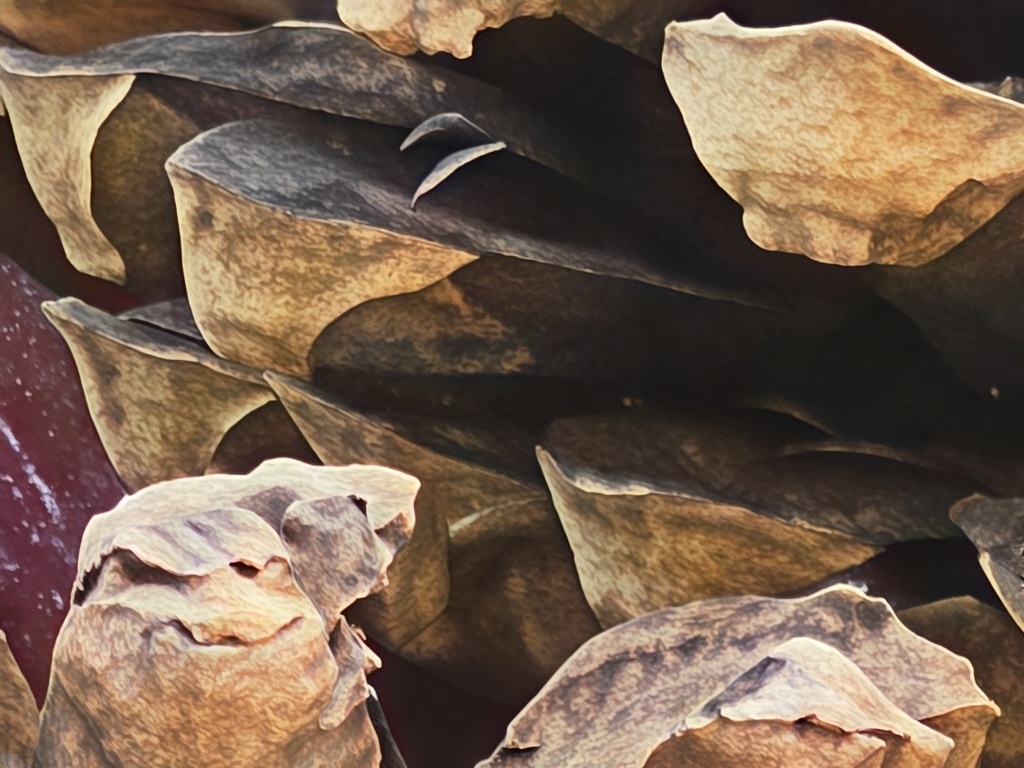} \vspace{-0.4ex}\\
    \small $10\times$ Capture & \small $100\times$ LQ & \small Standard SR & \small LOB-SR (Ours)
  \end{tabular}
  \caption{\textbf{$10\times$ SR on real-world captures.} 
  Context is a $768\times1024$ capture from a Samsung S26 Ultra smartphone and the LQ is $10\times$ smaller. The LQ super-resolved by a standard SR technique without context is compared against LOB-SR which uses a context factor of 4. 
  In the first sample, notice how the additional context makes the subject of the SR output look more toy-like rather than a caricature. 
In the second sample, details of the stamen and pistil of the flower are recovered better by LOB-SR. 
An interesting observation in sample 3 is the reflection on the truck. A fuzzy green patch in the LQ image is correctly interpreted as the reflection of a tree by LOB-SR owing to the semantic information from the context tokens. Meanwhile, it is incorrectly interpreted as vague green columns by the standard SR approach. 
Samples from rows 4 and 5 are both converted to rock like textures by standard SR approaches without essential context as seen earlier in \cref{fig:wowS26}.
  }
  \label{fig:morerealcaptures}
\end{figure*}
}

\newcommand{\figurerecursive}{
\begin{figure}
  \centering
  \begin{subfigure}[t]{\linewidth}
    \centering
    \includegraphics[width=\linewidth]{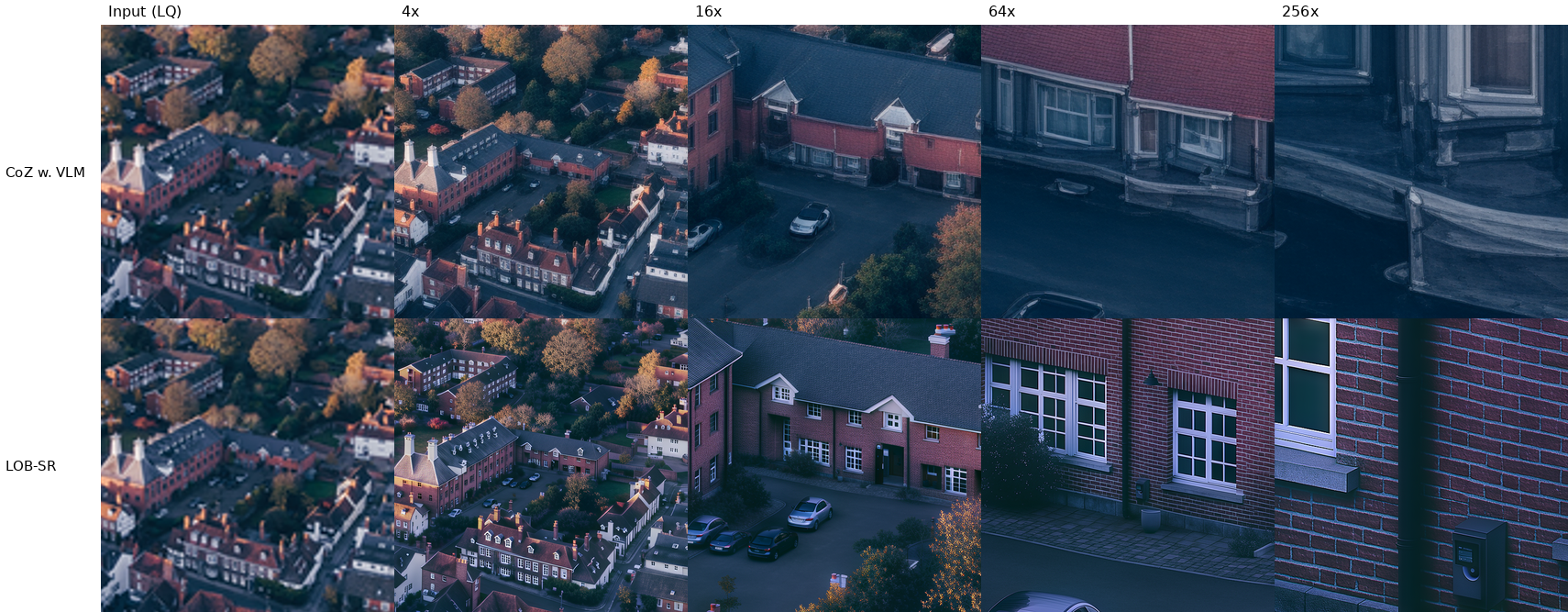}
    \caption{Sample image from DIV2K-Train dataset.}
    \label{fig:recursive-div2k}
  \end{subfigure}

  \vspace{6pt}

  \begin{subfigure}[t]{\linewidth}
    \centering
    \includegraphics[width=\linewidth]{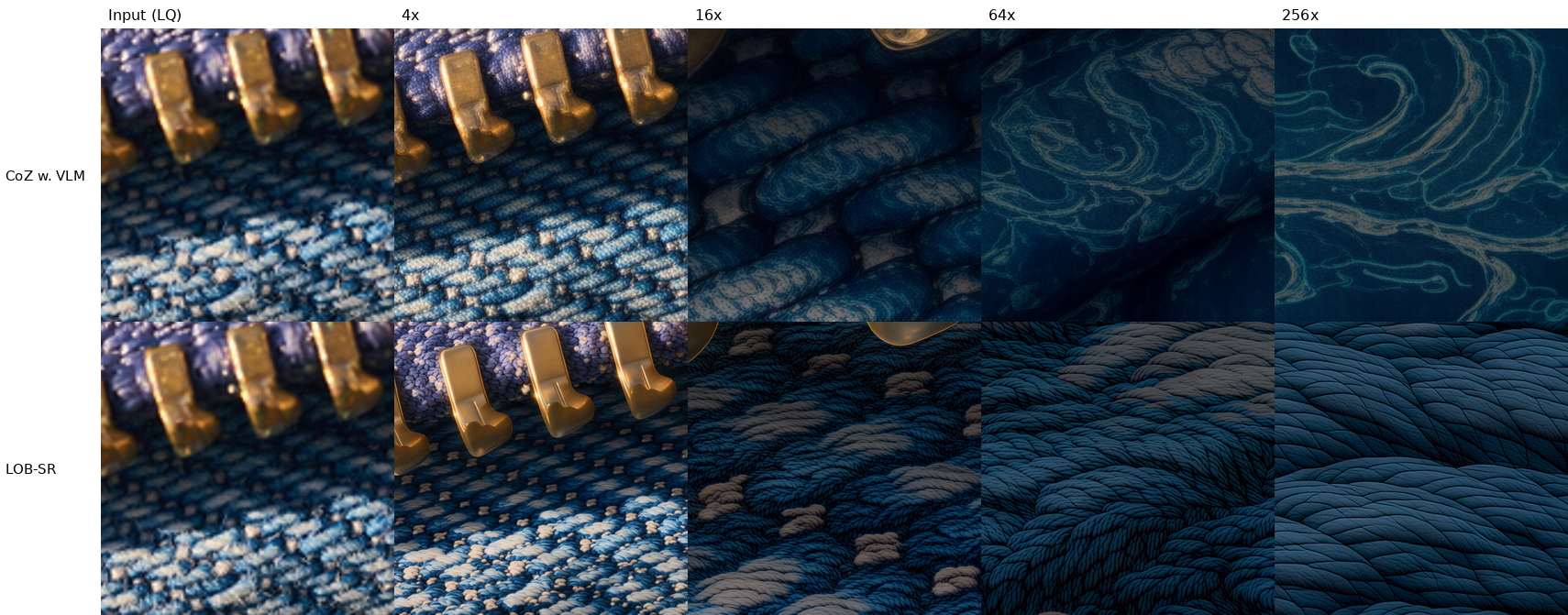}
    \caption{Sample image from DIV8K-Train dataset.}
    \label{fig:recursive-div8k}
  \end{subfigure}
  \caption{\textbf{Recursive super-resolution.} Sample images from DIV2K-Train and DIV8K-Train datasets being super-resolved by Chain-of-Zoom and LOB-SR recursively. In each sample, the top row contains the outputs from CoZ while the bottom row contains outputs from LOB-SR. The first column shows LQ image upsampled using bicubic upsampling. This LQ is restored using CoZ and LOB-Gen to produce the $4\times$ SR output. The center crop from this result becomes the input for the next stage. Each subsequent column shows the results from recursive super-resolution at scale factors $16\times$, $64\times$, and $256\times$ respectively.}
  \label{fig:recursive}
\end{figure}
}

\twocolumn[{
    \renewcommand\twocolumn[1][]{#1}
    \maketitle
    \begin{center}
        \centering
        \figureoverview
    \end{center}
}]

\renewcommand{\thefootnote}{\fnsymbol{footnote}}
\footnotetext[1]{Work completed during internship at Samsung Research America.}

\begin{abstract}

Modern smartphone cameras achieve wide zoom ranges by combining optical and digital zoom. In digital zoom, the region of interest (ROI) is cropped from the sensor-captured frame and processed through an image signal processing (ISP) pipeline to upsample it to the desired resolution. State-of-the-art super-resolution (SR) algorithms take the low-quality (LQ) output of this pipeline as input. 
However, the lack of access to the discarded pixels outside the ROI causes these algorithms to miss rich surrounding context that could guide reconstruction.
To address this limitation, we propose a novel image SR pipeline --- Looking Outside the Box (LOB-SR) --- that co-designs the capture-time ISP and the post-processing algorithm to leverage the surrounding context. 
At capture time, our system preserves surrounding context. 
To jointly process the cropped LQ image and its surrounding context, we introduce LOB-Gen, a generative super-resolution method built on a custom multi-stream Diffusion Transformer (DiT) backbone and smart fractional positional IDs (SmartRoPE). 
LOB-Gen effectively utilizes the surrounding semantic and structural signals from the context.
Through extensive synthetic experiments, we demonstrate the effectiveness of LOB-SR, showing marked improvements in no-reference metrics (MUSIQ, MANIQA, and CLIPIQA) alongside significant qualitative enhancements on real smartphone captures.

\end{abstract}    
\section{Introduction}
\label{sec:intro}

\figuretwo

The use of digital zoom in consumer cameras can be traced back to the late 1990s~\cite{benner2012influence} when it was introduced as a cost-effective alternative to bulky optical zoom hardware. Modern smartphone cameras achieve a wide range of zoom levels by combining multiple lenses with fixed optical zoom levels and applying digital zoom on top of physical sensors. Typically, digital zoom is achieved by cropping a user-selected ROI from the full frame and upscaling the cropped image to the desired resolution. In computational imaging literature, this reconstruction process is formulated as a single image super-resolution (SISR) problem.

Initial approaches to the SR task relied on basic spatial interpolation, such as nearest neighbor, bilinear, and bicubic algorithms~\cite{chaudhuri2006super}. However, SR is fundamentally an ill-posed inverse problem~\cite{baker2002limits}. To address this, early optimization-based frameworks imposed hand-designed or learned priors to constrain the solution space~\cite{dong2012nonlocally, yang2010image, arjomand2017deep, timofte2014a+}. With the advent of deep learning, non-generative neural networks~\cite{dong2015image, kim2016accurate, shi2016real, zhang2018learning} and, more recently, generative solutions~\cite{saharia2022image, wang2024exploiting, yang2024pixel, lin2024diffbir, sun2023improving, yu2024scaling} have significantly pushed the boundaries of achievable image quality. A parallel line of work leverages multi-frame burst photography to harvest sub-pixel information across multiple captured frames~\cite{wronski2019handheld}.

In this paper, we propose a fundamental shift in the image super-resolution pipeline --- Looking Outside the Box Super-Resolution (LOB-SR). Instead of capturing additional frames, LOB-SR preserves and utilizes the rich environmental context surrounding the cropped ROI. This is strongly motivated by classical findings in image statistics~\cite{glasner2009super, zontak2011internal}. Glasner \etal~\cite{glasner2009super} observed that patches in a natural image tend to recur frequently both within and across different scales of the same image. Zontak \etal~\cite{zontak2011internal} supported this finding by demonstrating that internal patch statistics hold significantly higher predictive power for reconstruction than external database priors. While modern self-similarity learning methods seek to exploit this phenomenon~\cite{fan2024toward, freedman2011image, wang2023image, aarizou2022self}, they run downstream of traditional camera ISPs that discard this context immediately during the cropping stage~\cite{delbracio2021mobile}. By keeping the full-frame context available alongside the cropped low-quality (LQ) input, LOB-SR enables the super-resolution network (LOB-Gen) to leverage explicit internal self-similarities from the surrounding scene, resulting in superior reconstruction fidelity.

The additional full-frame context allows LOB-Gen to produce an output image consistent with its surroundings, unlike contemporary approaches that perform super-resolution in isolation. LOB-Gen achieves this by leveraging generative priors to solve the inverse problem of detail restoration conditioned on the extra context. Context supplements the restoration process with redundant patches and semantic information essential in the disambiguation of incomplete or distorted scene elements crucial for context-consistent super-resolution outputs.

While generative super-resolution approaches that use multiple conditioning images already exist, the common use cases are to compose various subjects or to transfer style between images. Na\"{\i}vely combining a context and LQ image will lead to severe hallucination and scene-inconsistent object placement. This stems from the special set up that the LQ image is situated within the context image which is not a common use case for off-the-shelf models. The two images serve a different purpose and, thus, need to be processed differently. The LQ image serves as the restoration input while the context image serves as the local semantic and structural dictionary.

Our contributions can be summarized as follows.
\begin{itemize}
    \item  We propose a novel digital zoom pipeline (\textbf{LOB-SR}) for smartphone cameras that preserves and leverages the surrounding context of a cropped low-quality (LQ) image to improve super-resolution performance.
    \item We design a new generative framework (LOB-Gen) comprising of a \textbf{multi-stream diffusion transformer (LOB-DiT)} that processes the LQ and context images via separate streams. This allows the context stream to focus on extracting relevant information while the LQ stream specializes in combining this information for restoration.
     \item We use custom positional IDs (\textbf{SmartRoPE}) to smartly align the ROI with the context inside the LOB-DiT to direct attention to the relevant portions of the scene.
\end{itemize}

\figuredit

\section{Related Works}
\label{sec:relatedWorks}

\textbf{Real-ISR}
Performing SR on natural low-resolution images has historically been more challenging than on bicubic-downsampled images. 
Several early works \cite{cai2019toward, wei2020component, chen2019camera, mosleh2026raw} proposed benchmarks to address this gap. 
Blind-SR models \cite{zhang2018learning, bell2019blind, gu2019blind} pursued approaches that estimate degradation parameters to circumvent the need for paired training datasets. 
BSRGAN \cite{zhang2021designing} and Real-ESRGAN \cite{wang2021real} instead proposed training on synthetic degradation models composed of a suite of degradation operations like resizing, gaussian blur, noise and JPEG compression artifacts. The two-step degradation model from Real-ESRGAN has since been widely adopted in training pipelines for the Real-ISR task.

\noindent
\textbf{Generative SR}
More recently, diffusion priors have been leveraged for the SR task \cite{saharia2022image, wang2024exploiting, yang2024pixel, lin2024diffbir, sun2023improving, yu2024scaling}. StableSR~\cite{wang2024exploiting} adapts a fixed Stable Diffusion prior using a time-aware encoder while DiffBIR~\cite{lin2024diffbir} performs an initial degradation-removal pass with SwinIR~\cite{liang2021swinir} before refining with a ControlNet-based diffusion model. Subsequent works such as PASD~\cite{yang2024pixel}, SeeSR~\cite{wu2024seesr}, and SUPIR~\cite{yu2024scaling} further condition generation on semantic descriptors extracted from the LR image. Respectively, they employ ResNet/BLIP captions, degradation-aware prompts, and multimodal LLM captions. Like \cite{yang2024pixel, wu2024seesr}, S3Diff \cite{zhang2024degradation} employs degradation-aware modules to steer a pretrained diffusion model for super-resolution.

\noindent
\textbf{Contextual SR}
Additional context has been incorporated into the SR task in a few different ways. An active subfield of SR literature focuses on reference-based approaches \cite{zheng2018crossnet, zhang2019image, yang2020learning, lu2021masa, jiang2022reference, cao2022reference, jois2024reference, zhang2023lmr}. These methods often target texture transfer from high-quality high-resolution images. 
CLSR \cite{ji2024localsr} uses a learning-based approach to restore details in small ROIs from a larger image they treat as context. 
Along the generative SR direction, SeeSR \cite{wu2024seesr} introduces a degradation-aware prompt-encoder to extract semantic information for the SR process in the form of text prompts. 
Several following works \cite{kim2026chain, kim2026tiled, dong2026dreamsr, dipta2026oraclezoom} have leveraged vision language models (VLMs) for semantically accurate super-resolution.
Chain of Zoom (CoZ) \cite{kim2026chain} generates text prompts iteratively to perform SR at high magnification factors. Meanwhile, TiledPrompts \cite{kim2026tiled} combines per-tile semantic keywords with global scene descriptions for tiled SR processing. 
DreamSR \cite{dong2026dreamsr} tackles over-generation and semantic misalignment by restoring overlapping patches to align local patch information with surrounding context.

\noindent
\textbf{RoPE} 
Several adaptations to RoPE have been proposed for a variety of tasks - 
handling extra conditioning images \cite{labs2025flux, tan2025ominicontrol, wu2025less, zeng2026omnidit, wu2026omnigen2, wu2025qwen, mikaeili2026untwisting}, 
resolution extrapolation \cite{lu2024fit, issachar2026dype, ma2026resdit, du2024max, zhao2025ultraimage, rajabi2026sega}, 
to mixed-resolution DiT creation~\cite{wu2026phase}, dynamic scheduling \cite{zhao2026sharp}, 
spherical domain applications \cite{luo2026georope, hirschorn2026spherope}. 
and even video tasks \cite{du2025unimmvsr, li2026rerope, li2026cameras}.

\section{Looking Outside the Box}
\label{sec:method}

Looking Outside the Box (LOB-SR) is a novel image super-resolution pipeline consisting of a co-designed capture-time ISP and a post-processing algorithm (LOB-Gen) that leverage the entire scene captured by the sensor. The LOB-SR framework produces two images as the output of ISP. These images could be obtained from two different ISPs running in parallel, for example, by modifying what Cohen and Mendlovic~\cite{cohen2013digital} propose to apply a lightweight ISP on the full image, or the context image could just be retained in ISP instead of getting cropped out in the pipeline, for example by modifying Delbracio \etal~\cite{delbracio2021mobile}. Whichever pipeline one may choose to run, the ISP pipeline will now produce two images as output. Studying the pros and cons of each of these methods will be outside the scope of this paper. The two images are then jointly post-processed in LOB-Gen, a generative super-resolution model. LOB-Gen uses a custom Diffusion Transformer (DiT) backbone to extract details effectively from the surrounding visual context in addition to the LQ image. 

The LOB-DiT network takes inspiration from the FLUX.2 architecture and adapts it to our specific task formulation. The foundational DiT supports up to 10 conditioning images where all visual tokens pertaining to these images are concatenated as an input to the transformer. These image tokens are then combined with text conditioning tokens in a dual-stream architecture. Such an architecture faces the drawback that all conditioning image tokens are processed with the same query, key and value matrices by the transformer. Furthermore, the prior relationship between the LQ image and the context image is not explicitly incorporated into the system. To address these issues, we propose a new multi-stream architecture~(\cref{sec:MultiStream}) augmented with a new positional encoding scheme called SmartRoPE~(\cref{sec:SmartRoPE}).
The LOB-DiT backbone is trained using a combined flow-matching and pixel-space reconstruction loss to balance realism and fidelity.
\cref{sec:Training} covers details on the training procedure.

\subsection{Multi-Stream}
\label{sec:MultiStream}

As shown in \cref{fig:DiT}, our LOB-DiT backbone introduces a novel multi-stream architecture comprising of the restoration stream (noise + LQ), the context stream, and the text stream. 
While the information in the LQ image is highly correlated with the information in the context image, they serve different purposes. 
Both images share semantic information and redundant repeating patterns. 
However, the LQ tokens need to be restored while the context tokens do not. 
The context tokens merely serve as a localized visual dictionary that aids in restoring details and preserving semantic consistency. 
This motivates processing these inputs in separate streams where the transformer can learn to extract required information from these two sources independently. 

The image and context streams use a pre-trained Variational Auto-Encoder (VAE) to convert the input images to visual tokens in a latent space. 
The query, key, value matrices as well as the feedforward matrices for both these streams are fine-tuned using LoRA \cite{hu2021lora} matrices with a rank of 32. 
The text prompt for image restoration is a fixed command instructing the model to restore the input image and indicates that the LQ image is a crop from the context image. 
Finally, the restored image's colors are corrected by applying a wavelet-matching color fix following \cite{kim2026chain} using the input LQ image as a reference. 
This step addresses any color drift inadvertently introduced by the diffusion model.

\figuresmart
\figuretraining
\subsection{SmartRoPE}
\label{sec:SmartRoPE}

The FLUX.2 family of transformers uses a 4-element tuple as position IDs assigned to the tokens in the transformer. The first three integers are used by the image-related tokens and the final integer is reserved for text-related tokens. When positionally encoding the image tokens, the fourth element is set to 0 and, inversely, the first three elements are set to 0 when encoding text tokens. 

The baseline DiT uses two inputs, a Gaussian noise latent and the LQ conditioning latent, both encoded using a VAE. The first index of the ID tuple distinguishes the image-related inputs from one another. The IDs start from 0 and are scaled by a fixed scale factor (default: 10) for each input. The second and third elements of the position IDs are 0-based row and column indices influenced by the VAE's patch size and subsequent packing steps.

In LOB-Gen, however, the two conditioning images are not unrelated. The LQ is a crop from the context. We introduce SmartRoPE to ensure visual tokens attend to positionally relevant neighboring tokens and ~\cref{fig:SmartRoPE} shows how this is achieved using fractional position IDs. These IDs are calculated using the SR scale factor $(s_x, s_y)$ and offset $(o_x, o_y)$ of the LR sensor capture with respect to the larger context. 
\begin{equation}
    \mathrm{(x_t',y_t')} = \frac{\mathrm{(x_t,y_t)}}{(s_x, s_y)} + (o_x, o_y), t \in \{0, \dots, T\}
\end{equation}  

where $(x_t, y_t)$ correspond to the default LQ positional IDs at indices 1 and 2 for the $t$-th token, $T$ is the total number of tokens, and $(x_t', y_t')$ are the modified positional IDs.

\subsection{Training}
\label{sec:Training}
Training the LOB-DiT involves multiple components as shown in \cref{fig:Training}. 

\textbf{Dataset}
We adopt the training dataset combination from \cite{wu2024one}, comprising the LSDIR dataset \cite{li2023lsdir} and the first 10,000 images from the FFHQ dataset \cite{karras2019style}. Either 512$\times$512 or 1024$\times$1024 crops are sampled from the datasets and processed using the RealESRGAN \cite{wang2021real} degradation pipeline. This process yields context images. We then extract an LQ patch of size 256$\times$256 randomly cropped from the context image, leading to the context covering 2$\times$ or 4$\times$ more FOV than the LQ patch. 
Unless otherwise specified, the results in this paper are for 2$\times$ context. 
The corresponding GT image is preserved from the training set. 

\textbf{Backbone}
The LOB-DiT is initialized with weights from the FLUX.2-klein-base-4B model \cite{flux-2-2025}. 
The new context stream is initialized, in both cases, with weights corresponding to the image stream from the dual-stream block in FLUX since they operate on the same input modality. 

\textbf{Loss function}
The training objective $\mathcal{L}_{LOB}$ balances fidelity and realism by combining the conditional flow matching loss $\mathcal{L}_{flow}$ from \cite{lipman2022flow, liu2022flow, esser2024scaling} with a reconstruction term $\mathcal{L}_{recon}$ weighted by the hyperparameter $\lambda_{recon}$ which we set to 0.5.
In the following equations, we sample time steps from the uniform distribution, $t \sim \mathcal{U}[0,1]$, the initial noise from the normal distribution, $x_0 \sim \mathcal{N}(0,I)$, and target images from the real data distribution, $x_1 \sim p_{data}$. $x_0$, $x_1$, and $x_t$ denote latent space variables while $\mathcal{D}(.)$ denotes the VAE decoder network.
\begin{align}
x_t &= (1 - t)\, x_0 + t\, x_1, \\
\mathcal{L}_{\text{flow}}(\theta) &= \mathbb{E}_{t, x_0, x_1} \left[ \left\| v_{\theta}(x_t) - (x_1-x_0) \right\|^2 \right], \\
\hat{x}_1 &= x_t + (1-t)\, v_{\theta}(x_t), \\
\mathcal{L}_{\text{recon}}(\theta) &= \mathbb{E}_{t, x_0, x_1} \left[ \left\vert \mathcal{D}(\hat{x_1}) - \mathcal{D}(x_1) \right\vert \right], \\
\mathcal{L}_{\text{LOB}}(\theta) &= \mathcal{L}_{\text{flow}}(\theta) + {\lambda}_{recon}\, \mathcal{L}_{\text{recon}}(\theta),
\end{align}

The LOB-DiT network $v_{\theta}(.)$ parameterized by $\theta$ is trained to estimate the velocity term $x_1-x_0$ given the partially denoised latent $x_t$ as the input.

\textbf{Training details}
Training is performed using a batch size of 2 on an NVIDIA H200 GPU. We use the AdamW optimizer \cite{loshchilov2017decoupled} with a learning rate of $2e^{-5}$ and observed that training the LOB-DiT for 30,000 iterations yielded results of perceptually high quality.

\section{Experiments}
\label{sec:expt}

\tableone

\textbf{Compared Methods}
Although LOB-SR's formulation is novel, we consider Chain-of-Zoom \cite{kim2026chain} the closest baseline and adopt their experimental setup for consistency. Additionally, we report metrics on concurrent generative SR approaches like OSEDiff \cite{wu2024one}, SeeSR \cite{wu2024seesr}, and S3Diff \cite{zhang2024degradation} though they do not use additional context  as it helps understand the improvements gained from the extra information.

\textbf{Datasets}
We evaluate on DIV2K \cite{agustsson2017ntire} and DIV8K \cite{gu2019div8k}, consisting of 800 and 1500 images respectively. 
We adopt the dataset preparation strategy from \cite{kim2026chain} for the 4$\times$ SR task.
Since we train with a context factor of 2, and the LQ image has a 512$\times$512 resolution, we chose a 1024$\times$1024 center crop as the context image for evaluation.

\textbf{Evaluation Metrics}
Following prior works~\cite{wu2024one, kim2026chain}, we adopt no-reference (NR) metrics like NIQE \cite{mittal2012making}, MUSIQ \cite{ke2021musiq}, MANIQA \cite{yang2022maniqa}, CLIPIQA \cite{wang2023exploring} for evaluating generative SR approaches.

\textbf{Implementation Details}
Unless specified, LOB-Gen uses a classifier-free guidance (CFG) scale value of 7.5. CoZ uses a one-step version of Stable Diffusion 3.0 \cite{esser2024scaling} with a CFG scale value of 7 distilled into the model. Unlike CoZ, no CFG value is distilled into LOB-Gen allowing for flexible control over fidelity and realism depending on the application. 
We set the number of function evaluations (NFE) to 25 for LOB-Gen.

\figuresamples


\subsection{4$\times$ SR}
\label{sec:expt-4x}

\cref{tab:baseline} shows metrics comparing the performance of LOB-SR against CoZ \cite{kim2026chain} and other baselines~\cite{wu2024one, wu2024seesr, zhang2024degradation}.
LOB-SR outperforms prior methods on MUSIQ and MANIQA scores despite not using a VLM to extract semantic information from surrounding context. See \cref{fig:grid} for samples.


Metrics on the high scale-factor SR task, as formulated in \cite{kim2026chain}, are provided in the supplementary material. 

CLIPIQA and NIQE scores do not consistently correlate with MUSIQ and MANIQA scores. 
While CLIPIQA, based on CLIP \cite{radford2021learningtransferablevisualmodels}, captures excellent semantic understanding of images, we observe that it does not effectively capture fine perceptual differences between the outputs of the best performing models. 
NIQE, too, has been shown to generalize poorly to generative distortions \cite{ying2020patches}.


\subsection{Real-world Super-Resolution}
\label{sec:realworld}

Figure~\ref{fig:wowS26} shows sample images captured on a Samsung S26 Ultra smartphone and processed by different approaches. We finetune the FLUX.2 model without any context using the same training setup as our method and label this approach "Standard SR". 
This is compared against our method, LOB-SR.
Without context, the finetuned model hallucinates details that deviate significantly from semantic elements in the scene. The rug gets converted into rocks and metal rails are hallucinated onto the hot air balloon. 
See supplementary for more real-world examples. We note that context is crucial to achieving semantically-consistent super-resolution.

\subsection{Ablation Study} 
\label{ssec:ablation}

We study the importance of different components of LOB-SR in this section. Specifically, we look at the importance of the extra image context, and the importance of the two main contributions in LOB-DiT -- multi-stream blocks and SmartRoPE. 
We also analyze what the combined multi-stream block and SmartRoPE attend to.

\tabletextvsimage

\subsubsection{Image Context}
\label{sssec:imageablation}

The state of the art prior to LOB-SR, Chain-of-Zoom~\cite{kim2026chain}, injects context into the super-resolution model as text. A VLM looks at the wider context and writes a prompt for the next SR step. Instead, we incorporate context as image tokens. Although LOB-SR outperforms CoZ in Table~\ref{tab:baseline}, that comparison changes several things at once (backbone, positional encoding, context modality), so it cannot by itself establish that image context is better than text context. 
To isolate the performance improvement from context modality, we train a text-context variant of our own model that differs from LOB-SR only in how the context enters the network. Both variants share the same backbone, LoRA rank, and training setup. In the text variant, Gemma-4-E4B~\cite{gemmateam2026gemma4} receives the context image together with the LQ crop and generates a restoration prompt, which is encoded by the text encoder. The image variant is our proposed LOB-SR. 
Table~\ref{tab:textvsimage} demonstrates that image context outperforms text context across multiple metrics. Results on DIV8K-Train and details regarding the VLM prompt are in the supplementary.

\subsubsection{Multi-Stream}
\label{sssec:multistreamablation}

\tableconcatvsmultistream
The multi-stream architecture in LOB-DiT is designed to process the LQ and context images differently as explained in \cref{sec:MultiStream}. This lies in contrast to the FLUX.2-klein-4B backbone which concatenates the visual tokens from multiple conditioning images and processes them all uniformly. To understand the benefits of  making this distinction a part of the DiT architecture, we compare our LOB-SR model against the FLUX.2-klein-4B model where the context is concatenated as an additional conditioning input. In both cases, SmartRoPE has been applied. 
Results in Table~\ref{tab:concatvsmultistream} confirm that processing context and LQ images in separate streams is crucial for improved super-resolution quality.

\subsubsection{SmartRoPE}
\label{sssec:smartropeablation}

Rotary positional embedding is critical for effective attention between tokens in transformer architectures and in diffusion models in particular. While foundational models like FLUX.2 treat each conditioning image as an independent input, context and LQ images are not. 
The special formulation of an LQ image embedded within a broader context needs an updated RoPE computation as described in \cref{sec:SmartRoPE}.
To validate this intuition, we compare LOB-SR against a modified version of our model where the RoPE computation is borrowed from the original FLUX.2 backbone. Both models are trained to process context and LQ in separate streams under similar training settings. 
\cref{tab:smartropeablation} shows SmartRoPE's contributions to SR quality across multiple metrics and \cref{fig:attnmaps} supports these findings.
\tablesmartropeablation

\subsection{Attention Maps}
\label{ssec:attnmaps}

\cref{fig:attnmaps} demonstrates how LOB-DiT leverages information from surrounding context as compared to the FLUX.2 concatenation baseline. 
Attention outputs are from the final dual-stream/multi-stream blocks. 
In LOB-DiT, we see that the attention mechanism effectively leverages available context while maintaining local textural consistency.
However, uniformly processing all LQ and context tokens in the baseline FLUX.2 variant leads to a more even distribution of attention without specific focus on local features. 

We design a metric to analyze attention share of context tokens in LOB-DiT quantitatively as follows:

\begin{equation}
\text{S}_i = \frac{\bigl\lVert \sum_{j\in\mathcal{C}} w_{ij} V_j \bigr\rVert}{\bigl\lVert \sum_{j} w_{ij} V_j \bigr\rVert},
\label{eq:share}
\end{equation}

where $i$ indexes a query image token, $j$ indexes all tokens in the joint key set, and $\mathcal{C}$ is the subset of context keys. $w_{ij}$ are the softmax attention weights, $V_j$ the value vectors, and $\lVert\cdot\rVert$ the Euclidean norm. The numerator is the part of the attention output contributed by context tokens, and the denominator is the full output $\sum_j w_{ij}V_j$.

Context tokens' output share averaged over 100 randomly sampled DIV2K-Train crops are reported in \cref{tab:attnshare} for DiT blocks 1-5. We see that LOB-DiT blocks extract nearly as much, if not more, information as compared to their counterparts in the FLUX.2 baseline. This validates the hypothesis that a dedicated context processing stream is valuable to the contextual SR problem as formulated here.
\figureattention
\tableattnshare
\section{Conclusion}
We formulate a novel problem that involves leveraging additional context from the camera sensor for the task of generative super-resolution. We demonstrate the effectiveness of this additional context through a novel super-resolution technique called LOB-SR that consists of a capture-time pipeline that retains crucial context and a novel generative restoration algorithm called LOB-Gen. LOB-SR achieves semantically consistent outputs across real smartphone captures as well as standard benchmarks in the literature. Using a Diffusion Transformer architecture that processes inputs via multiple custom streams and smart RoPE computation that accurately situates an LQ within the larger context, LOB-SR is able to achieve state-of-the-art performance on popular benchmarks. These findings validate the hypothesis that additional context available via a smartphone camera sensor, when paired with a generative prior, can be of immense value in producing highly realistic super-resolved images. This opens up the field for further research on leveraging context in multiple modalities, context across multiple frames, and adaptive context processing systems.


\section{LLM Usage Statement}
\label{sec:llm_statement}

\noindent\textbf{Writing.}
Claude (Anthropic) and ChatGPT (OpenAI) were used to edit the grammar and phrasing in the draft. LLMs were also used to help research prior works and put them together. All technical content, experimental design, results, and conclusions are the authors' own. They were merely polished using LLMs and the final draft has been verified by the authors.

\noindent\textbf{Code.}
Claude (Anthropic) and ChatGPT (OpenAI) were used to write parts of the code used to run the experiments described in this paper. All experiments and algorithms were first designed by the authors. LLMs were used in a supportive manner to build on top of an existing design to make modifications as necessary given explicit instructions. All code changes were verified by the authors.

\noindent\textbf{Figures.}
LLMs were not used for creating any figures shown in this paper.


\newpage
{
    \small
    \bibliographystyle{ieeenat_fullname}
    \bibliography{main}

@String(PAMI = {IEEE Trans. Pattern Anal. Mach. Intell.})

@String(IJCV = {Int. J. Comput. Vis.})

@String(CVPR= {IEEE Conf. Comput. Vis. Pattern Recog.})

@String(ICCV= {Int. Conf. Comput. Vis.})

@String(ECCV= {Eur. Conf. Comput. Vis.})

@String(NIPS= {Adv. Neural Inform. Process. Syst.})

@String(TOG= {ACM Trans. Graph.})

@String(TIP  = {IEEE Trans. Image Process.})

@String(ACCV  = {ACCV})

@String(ICML = {Int. Conf. Mach. Learn.})

@String(AAAI = {AAAI})

@String(ICCVW= {Int. Conf. Comput. Vis. Worksh.})

@String(CVPRW= {IEEE Conf. Comput. Vis. Pattern Recog. Worksh.})

@String(PAMI  = {IEEE TPAMI})

@String(IJCV  = {IJCV})

@String(CVPR  = {CVPR})

@String(ICCV  = {ICCV})

@String(ECCV  = {ECCV})

@String(NIPS  = {NeurIPS})

@String(TOG   = {ACM TOG})

@String(TIP   = {IEEE TIP})

@String(CVPRW= {CVPRW})

@inproceedings{glasner2009super,
  title={Super-resolution from a single image},
  author={Glasner, Daniel and Bagon, Shai and Irani, Michal},
  booktitle=ICCV,
  pages={349--356},
  year={2009},
  organization={IEEE}
}

@inproceedings{zontak2011internal,
  title={Internal statistics of a single natural image},
  author={Zontak, Maria and Irani, Michal},
  booktitle=CVPR,
  pages={977--984},
  year={2011},
  organization={IEEE}
}

@article{freedman2011image,
  title={Image and video upscaling from local self-examples},
  author={Freedman, Gilad and Fattal, Raanan},
  journal=TOG,
  volume={30},
  number={2},
  pages={1--11},
  year={2011},
  publisher={ACM New York, NY, USA}
}

@inproceedings{zheng2018crossnet,
  title={Crossnet: An end-to-end reference-based super resolution network using cross-scale warping},
  author={Zheng, Haitian and Ji, Mengqi and Wang, Haoqian and Liu, Yebin and Fang, Lu},
  booktitle=ECCV,
  pages={87--104},
  year={2018},
  organization={Springer}
}

@inproceedings{zhang2019image,
  title={Image super-resolution by neural texture transfer},
  author={Zhang, Zhifei and Wang, Zhaowen and Lin, Zhe and Qi, Hairong},
  booktitle=CVPR,
  pages={7974--7983},
  year={2019},
  organization={IEEE}
}

@inproceedings{yang2020learning,
  title={Learning texture transformer network for image super-resolution},
  author={Yang, Fuzhi and Yang, Huan and Fu, Jianlong and Lu, Hongtao and Guo, Baining},
  booktitle=CVPR,
  pages={5790--5799},
  year={2020},
  organization={IEEE}
}

@inproceedings{lu2021masa,
  title={Masa-sr: Matching acceleration and spatial adaptation for reference-based image super-resolution},
  author={Lu, Liying and Li, Wenbo and Tao, Xin and Lu, Jiangbo and Jia, Jiaya},
  booktitle=CVPR,
  pages={6364--6373},
  year={2021},
  organization={IEEE}
}

@article{jiang2022reference,
  title={Reference-based image and video super-resolution via {C$^{2}$}-matching},
  author={Jiang, Yuming and Chan, Kelvin CK and Wang, Xintao and Loy, Chen Change and Liu, Ziwei},
  journal=PAMI,
  volume={45},
  number={7},
  pages={8874--8887},
  year={2022},
  publisher={IEEE}
}

@inproceedings{cao2022reference,
  title={Reference-based image super-resolution with deformable attention transformer},
  author={Cao, Jiezhang and Liang, Jingyun and Zhang, Kai and Li, Yawei and Zhang, Yulun and Wang, Wenguan and Gool, Luc Van},
  booktitle=ECCV,
  pages={325--342},
  year={2022},
  organization={Springer}
}

@inproceedings{jois2024reference,
  title={Reference-based face super-resolution using the spatial transformer},
  author={Jois, Varun Ramesh and DiLillo, Antonella and Storer, James},
  booktitle=ACCV,
  pages={409--425},
  year={2024},
  organization={Springer}
}

@inproceedings{zhang2023lmr,
  title={LMR: A large-scale multi-reference dataset for reference-based super-resolution},
  author={Zhang, Lin and Li, Xin and He, Dongliang and Li, Fu and Ding, Errui and Zhang, Zhaoxiang},
  booktitle=ICCV,
  pages={13072--13081},
  year={2023},
  organization={IEEE}
}

@inproceedings{cai2019toward,
  title={Toward real-world single image super-resolution: A new benchmark and a new model},
  author={Cai, Jianrui and Zeng, Hui and Yong, Hongwei and Cao, Zisheng and Zhang, Lei},
  booktitle=ICCV,
  pages={3086--3095},
  year={2019},
  organization={IEEE}
}

@inproceedings{wei2020component,
  title={Component divide-and-conquer for real-world image super-resolution},
  author={Wei, Pengxu and Xie, Ziwei and Lu, Hannan and Zhan, Zongyuan and Ye, Qixiang and Zuo, Wangmeng and Lin, Liang},
  booktitle=ECCV,
  pages={101--117},
  year={2020},
  organization={Springer}
}

@inproceedings{chen2019camera,
  title={Camera lens super-resolution},
  author={Chen, Chang and Xiong, Zhiwei and Tian, Xinmei and Zha, Zheng-Jun and Wu, Feng},
  booktitle=CVPR,
  pages={1652--1660},
  year={2019},
  organization={IEEE}
}

@inproceedings{mosleh2026raw,
  title={RAW-Domain Degradation Models for Realistic Smartphone Super-Resolution},
  author={Mosleh, Ali and Ali, Faraz and Zhang, Fengjia and Tsogkas, Stavros and Lee, Junyong and Brown, Michael S and Levinshtein, Alex},
  booktitle=CVPR,
  pages={23430--23439},
  year={2026}
}

@inproceedings{zhang2018learning,
  title={Learning a single convolutional super-resolution network for multiple degradations},
  author={Zhang, Kai and Zuo, Wangmeng and Zhang, Lei},
  booktitle=CVPR,
  pages={3262--3271},
  year={2018},
  organization={IEEE}
}

@article{bell2019blind,
  title={Blind super-resolution kernel estimation using an internal-gan},
  author={Bell-Kligler, Sefi and Shocher, Assaf and Irani, Michal},
  journal=NIPS,
  volume={32},
  year={2019}
}

@inproceedings{gu2019blind,
  title={Blind super-resolution with iterative kernel correction},
  author={Gu, Jinjin and Lu, Hannan and Zuo, Wangmeng and Dong, Chao},
  booktitle=CVPR,
  pages={1604--1613},
  year={2019},
  organization={IEEE}
}

@inproceedings{zhang2021designing,
  title={Designing a practical degradation model for deep blind image super-resolution},
  author={Zhang, Kai and Liang, Jingyun and Van Gool, Luc and Timofte, Radu},
  booktitle=ICCV,
  pages={4771--4780},
  year={2021},
  organization={IEEE}
}

@inproceedings{wang2021real,
  title={Real-esrgan: Training real-world blind super-resolution with pure synthetic data},
  author={Wang, Xintao and Xie, Liangbin and Dong, Chao and Shan, Ying},
  booktitle=ICCVW,
  pages={1905--1914},
  year={2021},
  organization={IEEE}
}

@inproceedings{liang2021swinir,
  title={Swinir: Image restoration using swin transformer},
  author={Liang, Jingyun and Cao, Jiezhang and Sun, Guolei and Zhang, Kai and Van Gool, Luc and Timofte, Radu},
  booktitle=ICCVW,
  pages={1833--1844},
  year={2021},
  organization={IEEE}
}

@inproceedings{wu2024seesr,
  title={Seesr: Towards semantics-aware real-world image super-resolution},
  author={Wu, Rongyuan and Yang, Tao and Sun, Lingchen and Zhang, Zhengqiang and Li, Shuai and Zhang, Lei},
  booktitle=CVPR,
  pages={25456--25467},
  year={2024},
  organization={IEEE}
}

@article{zhang2024degradation,
  title={Degradation-guided one-step image super-resolution with diffusion priors},
  author={Zhang, Aiping and Yue, Zongsheng and Pei, Renjing and Ren, Wenqi and Cao, Xiaochun},
  journal={arXiv preprint arXiv:2409.17058},
  year={2024}
}

@article{wang2024exploiting,
  title={Exploiting diffusion prior for real-world image super-resolution},
  author={Wang, Jianyi and Yue, Zongsheng and Zhou, Shangchen and Chan, Kelvin CK and Loy, Chen Change},
  journal=IJCV,
  volume={132},
  number={12},
  pages={5929--5949},
  year={2024},
  publisher={Springer}
}

@inproceedings{yang2024pixel,
  title={Pixel-aware stable diffusion for realistic image super-resolution and personalized stylization},
  author={Yang, Tao and Wu, Rongyuan and Ren, Peiran and Xie, Xuansong and Zhang, Lei},
  booktitle=ECCV,
  pages={74--91},
  year={2024},
  organization={Springer}
}

@inproceedings{yu2024scaling,
  title={Scaling up to excellence: Practicing model scaling for photo-realistic image restoration in the wild},
  author={Yu, Fanghua and Gu, Jinjin and Li, Zheyuan and Hu, Jinfan and Kong, Xiangtao and Wang, Xintao and He, Jingwen and Qiao, Yu and Dong, Chao},
  booktitle=CVPR,
  pages={25669--25680},
  year={2024},
  organization={IEEE}
}

@inproceedings{lin2024diffbir,
  title={Diffbir: Toward blind image restoration with generative diffusion prior},
  author={Lin, Xinqi and He, Jingwen and Chen, Ziyan and Lyu, Zhaoyang and Dai, Bo and Yu, Fanghua and Qiao, Yu and Ouyang, Wanli and Dong, Chao},
  booktitle=ECCV,
  pages={430--448},
  year={2024},
  organization={Springer}
}

@article{sun2023improving,
  title={Improving the stability and efficiency of diffusion models for content consistent super-resolution},
  author={Sun, Lingchen and Wu, Rongyuan and Liang, Jie and Zhang, Zhengqiang and Yong, Hongwei and Zhang, Lei},
  journal={arXiv preprint arXiv:2401.00877},
  year={2023}
}

@article{saharia2022image,
  title={Image super-resolution via iterative refinement},
  author={Saharia, Chitwan and Ho, Jonathan and Chan, William and Salimans, Tim and Fleet, David J and Norouzi, Mohammad},
  journal=PAMI,
  volume={45},
  number={4},
  pages={4713--4726},
  year={2022},
  publisher={IEEE}
}

@article{wu2024one,
  title={One-step effective diffusion network for real-world image super-resolution},
  author={Wu, Rongyuan and Sun, Lingchen and Ma, Zhiyuan and Zhang, Lei},
  journal=NIPS,
  volume={37},
  pages={92529--92553},
  year={2024}
}

@article{kim2026chain,
  title={Chain-of-zoom: Extreme super-resolution via scale autoregression and preference alignment},
  author={Kim, Bryan Sangwoo and Kim, Jeongsol and Ye, Jong Chul},
  journal=NIPS,
  volume={38},
  pages={125428--125460},
  year={2026}
}

@inproceedings{kim2026tiled,
  title={Tiled Prompts: Overcoming Prompt Misguidance in Image and Video Super-Resolution},
  author={Kim, Bryan Sangwoo and Park, Jonghyun and Ye, Jong Chul},
  booktitle=ECCV,
  pages={21--40},
  year={2026},
  organization={Springer}
}

@article{ji2024localsr,
  title={LocalSR: Image Super-Resolution in Local Region},
  author={Ji, Bo and Yao, Angela},
  journal={arXiv preprint arXiv:2412.04314},
  year={2024}
}

@article{dipta2026oraclezoom,
  title={OracleZoom: On-Policy Self-Distillation Inspired Reference-Constrained Recursive Image Super Resolution},
  author={Dipta, Shubhashis Roy and Saha, Sourajit and Saha, Shaswati and Sarwar, Nobin},
  journal={arXiv preprint arXiv:2609.06490},
  year={2026}
}

@article{dong2026dreamsr,
  title={DreamSR: Towards Ultra-High-Resolution Image Super-Resolution via a Receptive-Field Enhanced Diffusion Transformer},
  author={Dong, Qingji and Dong, Hang and Chen, Mingqin and Zhang, Rui and Wang, Yitong},
  journal={arXiv preprint arXiv:2605.15682},
  year={2026}
}

@article{du2025unimmvsr,
  title={UniMMVSR: A Unified Multi-Modal Framework for Cascaded Video Super-Resolution},
  author={Du, Shian and Xia, Menghan and Liu, Chang and Liu, Quande and Wang, Xintao and Wan, Pengfei and Ji, Xiangyang},
  journal={arXiv preprint arXiv:2510.08143},
  year={2025}
}

@article{li2026rerope,
  title={ReRoPE: Repurposing RoPE for relative camera control},
  author={Li, Chunyang and Yang, Yuanbo and Shao, Jiahao and Zhou, Hongyu and Schwarz, Katja and Liao, Yiyi},
  journal={arXiv preprint arXiv:2602.08068},
  year={2026}
}

@article{li2026cameras,
  title={Cameras as relative positional encoding},
  author={Li, Ruilong and Yi, Brent and Liu, Junchen and Gao, Hang and Ma, Yi and Kanazawa, Angjoo},
  journal=NIPS,
  volume={38},
  pages={15984--16009},
  year={2026}
}

@inproceedings{wu2026phase,
  title={Phase-Aligned RoPE for Mixed-Resolution Diffusion Transformer},
  author={Wu, Haoyu and Xu, Jingyi and Miao, Qiaomu and Samaras, Dimitris and Le, Hieu},
  booktitle=ECCV,
  pages={272--293},
  year={2026},
  organization={Springer}
}

@article{zhao2026sharp,
  title={SHARP: Spectrum-aware Highly-dynamic Adaptation for Resolution Promotion in Remote Sensing Synthesis},
  author={Zhao, Bingxuan and Zhou, Qing and Yang, Chuang and Gao, Junyu and Wang, Qi},
  journal={arXiv preprint arXiv:2603.21783},
  year={2026}
}

@article{luo2026georope,
  title={GeoRoPE: Ground-Aware Rotary Adaptation for Remote Sensing Foundation Models},
  author={Luo, Yu and Hu, Kun and He, Mengwei and Zhu, Xiaogang and Zeng, Shan and Benter, Allen and Xiang, Wei and Filippi, Patrick and Bishop, Thomas Francis and Wang, Zhiyong},
  journal={arXiv preprint arXiv:2606.14760},
  year={2026}
}

@article{hirschorn2026spherope,
  title={SpheRoPE: Zero-Shot Optimization-Free 360 Panorama Generation with Spherical RoPE},
  author={Hirschorn, Or and Olender, Aaron and Alshan, Eli and Ideses, Ianir and Fritz, Lior and Benaim, Sagie},
  journal={arXiv preprint arXiv:2606.32033},
  year={2026}
}

@article{labs2025flux,
  title={Flux. 1 kontext: Flow matching for in-context image generation and editing in latent space},
  author={Labs, Black Forest and Batifol, Stephen and Blattmann, Andreas and Boesel, Frederic and Consul, Saksham and Diagne, Cyril and Dockhorn, Tim and English, Jack and English, Zion and Esser, Patrick and others},
  journal={arXiv preprint arXiv:2506.15742},
  year={2025}
}

@inproceedings{tan2025ominicontrol,
  title={Ominicontrol: Minimal and universal control for diffusion transformer},
  author={Tan, Zhenxiong and Liu, Songhua and Yang, Xingyi and Xue, Qiaochu and Wang, Xinchao},
  booktitle=ICCV,
  pages={14940--14950},
  year={2025},
  organization={IEEE}
}

@inproceedings{wu2025less,
  title={Less-to-more generalization: Unlocking more controllability by in-context generation},
  author={Wu, Shaojin and Huang, Mengqi and Wu, Wenxu and Cheng, Yufeng and Ding, Fei and He, Qian},
  booktitle=ICCV,
  pages={18682--18692},
  year={2025},
  organization={IEEE}
}

@article{zeng2026omnidit,
  title={OmniDiT: Extending Diffusion Transformer to Omni-VTON Framework},
  author={Zeng, Weixuan and Wei, Pengcheng and Wang, Huaiqing and Zhang, Boheng and Sun, Jia and Fan, Dewen and HE, Lin and Chen, Long and Gan, Qianqian and Yang, Fan and others},
  journal={arXiv preprint arXiv:2603.19643},
  year={2026}
}

@inproceedings{wu2026omnigen2,
  title={Omnigen2: Towards instruction-aligned multimodal generation},
  author={Wu, Chenyuan and Wang, Jiahao and Zheng, Pengfei and Yan, Ruiran and Xiao, Shitao and Luo, Xin and Wang, Yueze and Li, Wanli and Jiang, Xiyan and Liu, Yexin and others},
  booktitle=CVPR,
  pages={21964--21975},
  year={2026}
}

@article{wu2025qwen,
  title={Qwen-image technical report},
  author={Wu, Chenfei and Li, Jiahao and Zhou, Jingren and Lin, Junyang and Gao, Kaiyuan and Yan, Kun and Yin, Sheng-ming and Bai, Shuai and Xu, Xiao and Chen, Yilei and others},
  journal={arXiv preprint arXiv:2508.02324},
  year={2025}
}

@article{lu2024fit,
  title={Fit: Flexible vision transformer for diffusion model},
  author={Lu, Zeyu and Wang, Zidong and Huang, Di and Wu, Chengyue and Liu, Xihui and Ouyang, Wanli and Bai, Lei},
  journal={arXiv preprint arXiv:2402.12376},
  year={2024}
}

@inproceedings{issachar2026dype,
  title={Dype: Dynamic position extrapolation for ultra high resolution diffusion},
  author={Issachar, Noam and Yariv, Guy and Benaim, Sagie and Adi, Yossi and Lischinski, Dani and Fattal, Raanan},
  booktitle=ICML,
  year={2026}
}

@inproceedings{ma2026resdit,
  title={ResDiT: Evoking the intrinsic resolution scalability in diffusion transformers},
  author={Ma, Yiyang and Zhou, Feng and Yin, Xuedan and Cao, Pu and Dang, Yonghao and Yin, Jianqin},
  booktitle=CVPR,
  pages={40612--40621},
  year={2026}
}

@article{du2024max,
  title={I-max: Maximize the resolution potential of pre-trained rectified flow transformers with projected flow},
  author={Du, Ruoyi and Liu, Dongyang and Zhuo, Le and Qi, Qin and Li, Hongsheng and Ma, Zhanyu and Gao, Peng},
  journal={arXiv preprint arXiv:2410.07536},
  year={2024}
}

@article{zhao2025ultraimage,
  title={Ultraimage: Rethinking resolution extrapolation in image diffusion transformers},
  author={Zhao, Min and Yan, Bokai and Yang, Xue and Zhu, Hongzhou and Zhang, Jintao and Liu, Shilong and Li, Chongxuan and Zhu, Jun},
  journal={arXiv preprint arXiv:2512.04504},
  year={2025}
}

@article{rajabi2026sega,
  title={SEGA: Spectral-Energy Guided Attention for Resolution Extrapolation in Diffusion Transformers},
  author={Rajabi, Javad and Shaban, Kimia and Roohi, Koorosh and Lindell, David B and Taati, Babak},
  journal={arXiv preprint arXiv:2605.22668},
  year={2026}
}

@article{mikaeili2026untwisting,
  title={Untwisting RoPE: Frequency Control for Shared Attention in DiTs},
  author={Mikaeili, Aryan and Patashnik, Or and Tagliasacchi, Andrea and Cohen-Or, Daniel and Mahdavi-Amiri, Ali},
  journal={arXiv preprint arXiv:2602.05013},
  year={2026}
}

@article{benner2012influence,
  title={The influence of prior industry affiliation on framing in nascent industries: The evolution of digital cameras},
  author={Benner, Mary J and Tripsas, Mary},
  journal={Strategic Management Journal},
  volume={33},
  number={3},
  pages={277--302},
  year={2012},
  publisher={Wiley Online Library}
}

@article{baker2002limits,
  title={Limits on super-resolution and how to break them},
  author={Baker, Simon and Kanade, Takeo},
  journal=PAMI,
  volume={24},
  number={9},
  pages={1167--1183},
  year={2002},
  publisher={IEEE}
}

@book{chaudhuri2006super,
  title={Super-resolution imaging},
  author={Chaudhuri, Subhasis},
  volume={632},
  year={2006},
  publisher={Springer Science \& Business Media}
}

@article{dong2012nonlocally,
  title={Nonlocally centralized sparse representation for image restoration},
  author={Dong, Weisheng and Zhang, Lei and Shi, Guangming and Li, Xin},
  journal=TIP,
  volume={22},
  number={4},
  pages={1620--1630},
  year={2012},
  publisher={IEEE}
}

@article{yang2010image,
  title={Image super-resolution via sparse representation},
  author={Yang, Jianchao and Wright, John and Huang, Thomas S and Ma, Yi},
  journal=TIP,
  volume={19},
  number={11},
  pages={2861--2873},
  year={2010},
  publisher={IEEE}
}

@article{arjomand2017deep,
  title={Deep mean-shift priors for image restoration},
  author={Arjomand Bigdeli, Siavash and Zwicker, Matthias and Favaro, Paolo and Jin, Meiguang},
  journal=NIPS,
  volume={30},
  year={2017}
}

@inproceedings{timofte2014a+,
  title={A+: Adjusted anchored neighborhood regression for fast super-resolution},
  author={Timofte, Radu and De Smet, Vincent and Van Gool, Luc},
  booktitle=ACCV,
  pages={111--126},
  year={2014},
  organization={Springer}
}

@article{dong2015image,
  title={Image super-resolution using deep convolutional networks},
  author={Dong, Chao and Loy, Chen Change and He, Kaiming and Tang, Xiaoou},
  journal=PAMI,
  volume={38},
  number={2},
  pages={295--307},
  year={2015},
  publisher={IEEE}
}

@inproceedings{kim2016accurate,
  title={Accurate image super-resolution using very deep convolutional networks},
  author={Kim, Jiwon and Lee, Jung Kwon and Lee, Kyoung Mu},
  booktitle=CVPR,
  pages={1646--1654},
  year={2016}
}

@inproceedings{shi2016real,
  title={Real-time single image and video super-resolution using an efficient sub-pixel convolutional neural network},
  author={Shi, Wenzhe and Caballero, Jose and Husz{\'a}r, Ferenc and Totz, Johannes and Aitken, Andrew P and Bishop, Rob and Rueckert, Daniel and Wang, Zehan},
  booktitle=CVPR,
  pages={1874--1883},
  year={2016}
}

@article{fan2024toward,
  title={Toward real-world super resolution with adaptive self-similarity mining},
  author={Fan, Zejia and Yang, Wenhan and Guo, Zongming and Liu, Jiaying},
  journal=TIP,
  volume={33},
  pages={5959--5974},
  year={2024},
  publisher={IEEE}
}

@article{wang2023image,
  title={Image super-resolution based on self-similarity generative adversarial networks},
  author={Wang, Shuang and Sun, Zhengxing and Li, Qian},
  journal={IET Image Processing},
  volume={17},
  number={1},
  pages={157--165},
  year={2023},
  publisher={Wiley Online Library}
}

@article{aarizou2022self,
  title={Self-similarity single image super-resolution based on blur kernel estimation for texture reconstruction},
  author={Aarizou, Kawther and Loukil, Abdelhamid},
  journal={International Journal of Computational Science and Engineering},
  volume={25},
  number={1},
  pages={64--73},
  year={2022},
  publisher={Inderscience Publishers (IEL)}
}

@article{delbracio2021mobile,
  title={Mobile computational photography: A tour},
  author={Delbracio, Mauricio and Kelly, Damien and Brown, Michael S and Milanfar, Peyman},
  journal={Annual review of vision science},
  volume={7},
  number={1},
  pages={571--604},
  year={2021},
  publisher={Annual Reviews}
}

@article{wronski2019handheld,
  title={Handheld multi-frame super-resolution},
  author={Wronski, Bartlomiej and Garcia-Dorado, Ignacio and Ernst, Manfred and Kelly, Damien and Krainin, Michael and Liang, Chia-Kai and Levoy, Marc and Milanfar, Peyman},
  journal=TOG,
  volume={38},
  number={4},
  pages={1--18},
  year={2019},
  publisher={ACM New York, NY, USA}
}

@misc{cohen2013digital,
  title={Digital zoom on bayer},
  author={Cohen, Noy and Mendlovic, Eliezer Uri},
  year={2013},
  month=jul # "~9",
  publisher={Google Patents},
  note={US Patent 8,482,636}
}

@misc{flux-2-2025,
    author={Black Forest Labs},
    title={{FLUX.2: Frontier Visual Intelligence}},
    year={2025},
    howpublished={\url{https://bfl.ai/blog/flux-2}},
}

@misc{gemmateam2026gemma4,
      title={Gemma 4 Technical Report}, 
      author={Gemma Team},
      year={2026},
      eprint={2607.02770},
      archivePrefix={arXiv},
      primaryClass={cs.CL},
      url={https://arxiv.org/abs/2607.02770}, 
}

@inproceedings{esser2024scaling,
  title={Scaling rectified flow transformers for high-resolution image synthesis},
  author={Esser, Patrick and Kulal, Sumith and Blattmann, Andreas and Entezari, Rahim and M{\"u}ller, Jonas and Saini, Harry and Levi, Yam and Lorenz, Dominik and Sauer, Axel and Boesel, Frederic and others},
  booktitle=ICML,
  year={2024}
}

@article{hu2021lora,
  title={Lora: Low-rank adaptation of large language models},
  author={Hu, Edward J and Shen, Yelong and Wallis, Phillip and Allen-Zhu, Zeyuan and Li, Yuanzhi and Wang, Shean and Wang, Lu and Chen, Weizhu},
  journal={arXiv preprint arXiv:2106.09685},
  year={2021}
}

@article{liu2022flow,
  title={Flow straight and fast: Learning to generate and transfer data with rectified flow},
  author={Liu, Xingchao and Gong, Chengyue and Liu, Qiang},
  journal={arXiv preprint arXiv:2209.03003},
  year={2022}
}

@article{lipman2022flow,
  title={Flow matching for generative modeling},
  author={Lipman, Yaron and Chen, Ricky TQ and Ben-Hamu, Heli and Nickel, Maximilian and Le, Matt},
  journal={arXiv preprint arXiv:2210.02747},
  year={2022}
}

@article{loshchilov2017decoupled,
  title={Decoupled weight decay regularization},
  author={Loshchilov, Ilya and Hutter, Frank},
  journal={arXiv preprint arXiv:1711.05101},
  year={2017}
}

@inproceedings{li2023lsdir,
  title={Lsdir: A large scale dataset for image restoration},
  author={Li, Yawei and Zhang, Kai and Liang, Jingyun and Cao, Jiezhang and Liu, Ce and Gong, Rui and Zhang, Yulun and Tang, Hao and Liu, Yun and Demandolx, Denis and others},
  booktitle=CVPRW,
  pages={1775--1787},
  year={2023},
  organization={IEEE}
}

@inproceedings{karras2019style,
  title={A style-based generator architecture for generative adversarial networks},
  author={Karras, Tero and Laine, Samuli and Aila, Timo},
  booktitle=CVPR,
  pages={4396--4405},
  year={2019},
  organization={IEEE}
}

@inproceedings{agustsson2017ntire,
  title={Ntire 2017 challenge on single image super-resolution: Dataset and study},
  author={Agustsson, Eirikur and Timofte, Radu},
  booktitle=CVPRW,
  pages={1122--1131},
  year={2017},
  organization={IEEE}
}

@inproceedings{gu2019div8k,
  title={Div8k: Diverse 8k resolution image dataset},
  author={Gu, Shuhang and Lugmayr, Andreas and Danelljan, Martin and Fritsche, Manuel and Lamour, Julien and Timofte, Radu},
  booktitle=ICCVW,
  pages={3512--3516},
  year={2019},
  organization={IEEE}
}

@article{mittal2012making,
  title={Making a “completely blind” image quality analyzer},
  author={Mittal, Anish and Soundararajan, Rajiv and Bovik, Alan C},
  journal={IEEE Signal processing letters},
  volume={20},
  number={3},
  pages={209--212},
  year={2012},
  publisher={IEEE}
}

@inproceedings{wang2023exploring,
  title={Exploring clip for assessing the look and feel of images},
  author={Wang, Jianyi and Chan, Kelvin CK and Loy, Chen Change},
  booktitle={Proceedings of the AAAI conference on artificial intelligence},
  volume={37},
  number={2},
  pages={2555--2563},
  year={2023}
}

@inproceedings{ke2021musiq,
  title={Musiq: Multi-scale image quality transformer},
  author={Ke, Junjie and Wang, Qifei and Wang, Yilin and Milanfar, Peyman and Yang, Feng},
  booktitle=ICCV,
  pages={5128--5137},
  year={2021},
  organization={IEEE}
}

@inproceedings{yang2022maniqa,
  title={Maniqa: Multi-dimension attention network for no-reference image quality assessment},
  author={Yang, Sidi and Wu, Tianhe and Shi, Shuwei and Lao, Shanshan and Gong, Yuan and Cao, Mingdeng and Wang, Jiahao and Yang, Yujiu},
  booktitle=CVPRW,
  pages={1190--1199},
  year={2022},
  organization={IEEE}
}

@misc{radford2021learningtransferablevisualmodels,
      title={Learning Transferable Visual Models From Natural Language Supervision}, 
      author={Alec Radford and Jong Wook Kim and Chris Hallacy and Aditya Ramesh and Gabriel Goh and Sandhini Agarwal and Girish Sastry and Amanda Askell and Pamela Mishkin and Jack Clark and Gretchen Krueger and Ilya Sutskever},
      year={2021},
      eprint={2103.00020},
      archivePrefix={arXiv},
      primaryClass={cs.CV},
      url={https://arxiv.org/abs/2103.00020}, 
}

@inproceedings{ying2020patches,
  title={From patches to pictures (PaQ-2-PiQ): Mapping the perceptual space of picture quality},
  author={Ying, Zhenqiang and Niu, Haoran and Gupta, Praful and Mahajan, Dhruv and Ghadiyaram, Deepti and Bovik, Alan},
  booktitle=CVPR,
  pages={3572--3582},
  year={2020},
  organization={IEEE}
}
}

\clearpage

\setcounter{page}{1}
\setcounter{section}{0}

\onecolumn
\begin{center}
    \Large
    \textbf{\thetitle}\\
    \vspace{0.5em}Supplementary Material \\
    \vspace{1.0em}
\end{center}


\section{Qualitative Samples}
\label{sec:moresamples}

\subsection{Samples from real-world captures for $10\times$ SR}
\label{ssec:morerealsamples}

\cref{fig:wowS26} from \cref{sec:realworld} highlights the performance gap between standard SR approaches and our method, LOB-SR, on real images captured by the Samsung S26 Ultra smartphone. To test LOB-SR's limits, we evaluate its performance on the $10\times$ SR task using real world captures and additional context. The FLUX.2-based standard generative SR baseline and our method, LOB-SR, were retrained for this task and a context factor of 4 was chosen. Sample images are shown in \cref{fig:morerealcaptures}.

\figuremorerealcaptures

\subsection{Samples from test datasets for $4\times$ SR}
\label{ssec:moredatasetsamples}

\cref{fig:grid} shows a few samples for the contextual \fourx SR task from DIV2K \cite{agustsson2017ntire} and DIV8K \cite{gu2019div8k} datasets. We share more sample images from these datasets in \cref{fig:moresamplesdivtwok} and \cref{fig:moresamplesdiveightk} respectively. In each case, notice LOB-SR's ability to recover rich detail as compared to the leading baseline, Chain-of-Zoom.

\figuremoresamplesdivtwok
\figuremoresamplesdiveightk


\section{Recursive SR}
\label{sec:recursive}

\figurerecursive

\cref{sec:expt-4x} compares LOB-SR against Chain-of-Zoom~\cite{kim2026chain} on the \fourx super-resolution task as it is the closest baseline. However, CoZ's primary objective is to achieve high scale-factor super-resolution. Although LOB-SR is not explicitly designed for this task, we evaluate its performance on a similar setup to understand its transferability. 

An LQ image is cropped from the center of a context image at each stage of the SR process. The super-resolved LQ acts as the new context for the next stage of super-resolution. This process is repeated 4 times with a \fourx zoom each time leading to a cumulative super-resolution factor of $256\times$. 
See \cref{tab:recursive} for quantitative evaluation of recursive performance on the DIV2K and DIV8K datasets and \cref{fig:recursive} for qualitative samples. Observe the level of detail restored by LOB-SR as compared against those restored by CoZ in each case.

\tablerecursive


\section{Prompt Details}

\subsection{LOB-DiT text instruction}
\begin{tcolorbox}[title={Fixed text instruction (all images, training and inference)},breakable,fonttitle=\bfseries\small]
\begin{Verbatim}[breaklines,breakanywhere,fontsize=\footnotesize]
Restore this image, make it high resolution and rich in detail. Remove all the JPEG artefacts and digital compression noise. Make it a professional-quality photo with sharp focus
\end{Verbatim}
\end{tcolorbox}

\subsection{Text-context ablation: Gemma prompt generation}

\begin{tcolorbox}[title={Gemma: context-image instruction (prepended with the full context image)},breakable,fonttitle=\bfseries\small]
\begin{Verbatim}[breaklines,breakanywhere,fontsize=\footnotesize]
The first image provides full context about a scene. The following image will be cropped from this scene. It has undergone some degradation and will need to be restored. Extract information from the full context image to aid in restoration of the following cropped image.
\end{Verbatim}
\end{tcolorbox}

\subsection{Example Prompts}

\newcommand{\imgcell}[2]{%
  \begin{minipage}[t]{0.485\linewidth}%
    \centering
    \includegraphics[width=\linewidth]{#1}\\[3pt]
    {\scriptsize\textbf{#2}}%
  \end{minipage}}

\Needspace{22\baselineskip}
\par\medskip\noindent
\begin{minipage}[c]{0.40\linewidth}
  \imgcell{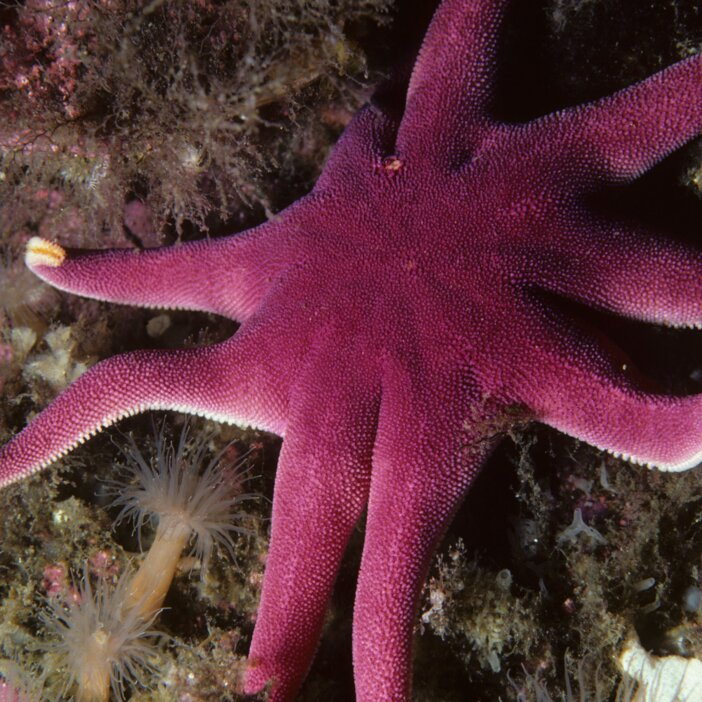}{(a) Context image}\hfill
  \imgcell{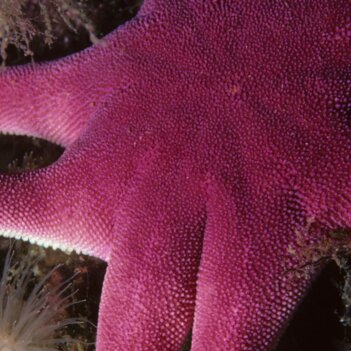}{(b) LQ image}
\end{minipage}\hfill
\begin{minipage}[c]{0.57\linewidth}
\begin{tcolorbox}[title={Example generated prompt: DIV2K 0001},breakable,fonttitle=\bfseries\small]
\begin{Verbatim}[breaklines,breakanywhere,fontsize=\footnotesize]
Restore this cropped image of a vibrant magenta sea anemone. The image quality is degraded, exhibiting noise, loss of fine detail, and some color shifting, particularly in the texture of the tentacles. Enhance the overall sharpness and clarity, bringing out the distinct, granular texture of the anemone's surface while maintaining the rich, deep magenta color saturation. Smooth out any graininess or digital artifacts, making the fine points/papillae on the tentacles crisper and more defined. Ensure the edges are smooth and natural, matching the appearance of the living organism visible in the original, full-context image.
\end{Verbatim}
\end{tcolorbox}
\end{minipage}\par\medskip

\Needspace{22\baselineskip}%
\par\medskip\noindent
\begin{minipage}[c]{0.40\linewidth}%
  \imgcell{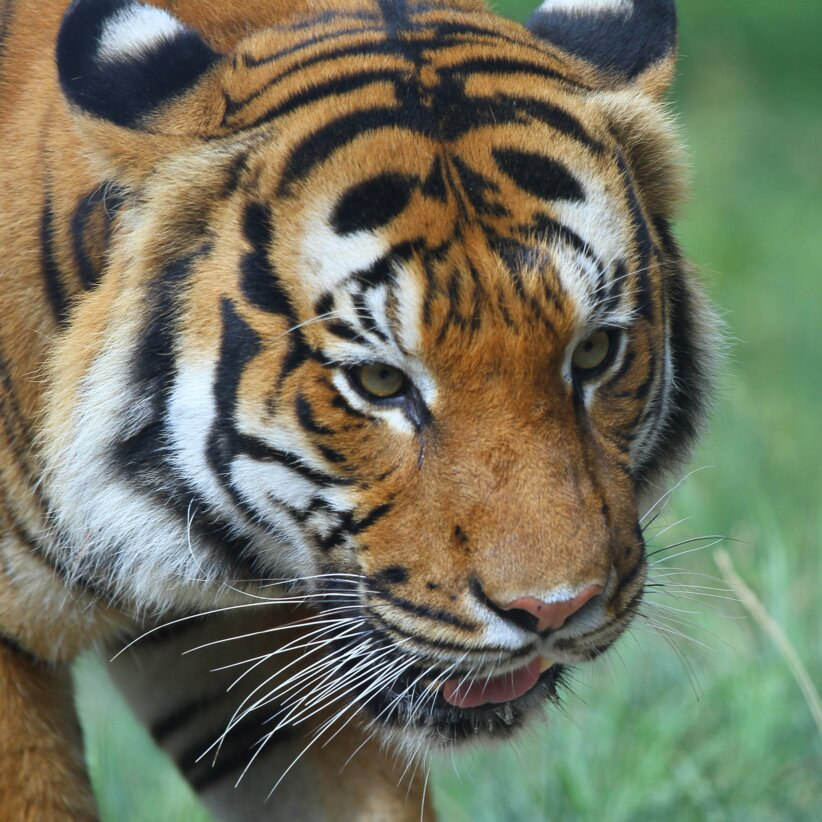}{(a) Context image}\hfill%
  \imgcell{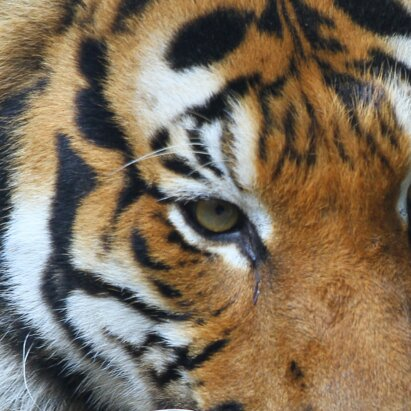}{(b) LQ image}%
\end{minipage}\hfill
\begin{minipage}[c]{0.57\linewidth}%
\begin{tcolorbox}[title={Example generated prompt: DIV2K 0010},fonttitle=\bfseries\small]
\begin{Verbatim}[breaklines,breakanywhere,fontsize=\footnotesize]
A high-resolution, photorealistic restoration of this cropped image of a tiger's face. The image suffers from general degradation, including low sharpness, slight noise, and muted color saturation, particularly in the fur textures and facial features. Enhance the sharpness significantly, especially around the tiger's eye and the intricate black and white stripes on the fur. Restore the rich, deep orange and tawny tones of the coat, bringing back vibrant saturation while maintaining natural skin tones on the muzzle. Sharpen the iris of the visible eye, making the green/yellow hue clear and detailed. Smooth out minor grain and noise across the entire surface, while preserving the fine texture of the tiger's fur. The goal is to achieve a professional, close-up, ultra-detailed wildlife photograph quality.
\end{Verbatim}
\end{tcolorbox}
\end{minipage}\par\medskip

\Needspace{22\baselineskip}
\par\medskip\noindent
\begin{minipage}[c]{0.40\linewidth}
  \imgcell{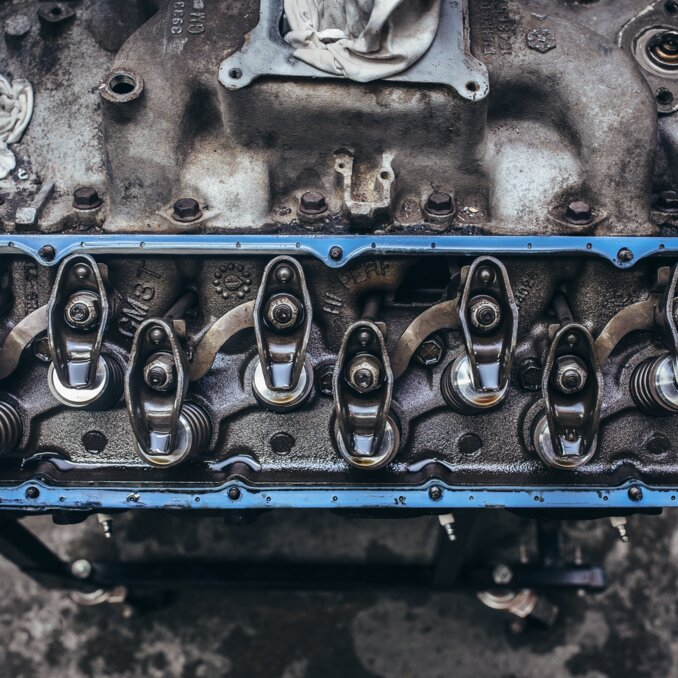}{(a) Context image}\hfill
  \imgcell{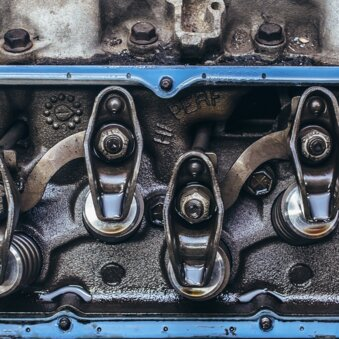}{(b) LQ image}
\end{minipage}\hfill
\begin{minipage}[c]{0.57\linewidth}
\begin{tcolorbox}[title={Example generated prompt: DIV2K 0042},breakable,fonttitle=\bfseries\small]
\begin{Verbatim}[breaklines,breakanywhere,fontsize=\footnotesize]
High-resolution, photo-realistic restoration of a close-up image of an old, cast metal engine component. The image is heavily degraded, suffering from low detail, graininess, and muted, muddy colors. Enhance the texture of the oxidized, rough cast iron surface to reveal fine pitting, wear, and patina. Sharpen the edges and details of the three prominent, hinged metal levers/clamps in the foreground, making the bolts, screws, and metallic surfaces appear clean, robust, and well-defined. Restore the reflectivity and metallic sheen on the levers. Improve the lighting to create realistic highlights and deep shadows that define the three-dimensional form of the levers. The blue metallic band running across the top should be sharpened and its texture refined. In the background, slightly visible stamped or cast text, specifically 'PERF' and some tooling marks, must be made crisp and legible. Correct the overall contrast and color grading to bring out the rich, deep tones of aged metal while maintaining a gritty, industrial aesthetic.
\end{Verbatim}
\end{tcolorbox}
\end{minipage}\par\medskip


\section{Ablation Study}

\cref{ssec:ablation} performs ablation on the context modality (\cref{sssec:imageablation}), using a separate stream for processing context in LOB-DiT (\cref{sssec:multistreamablation}), and SmartRoPE (\cref{sssec:smartropeablation}) with results shown in \cref{tab:textvsimage}, \cref{tab:concatvsmultistream}, and \cref{tab:smartropeablation} respectively. We show metrics for the DIV8K-Train dataset here and repeat the metrics for DIV2K-Train for easy comparison. See \cref{tab:supptextvsimage}, \cref{tab:suppsmartropeablation}, and \cref{tab:suppconcatvsmultistream}. 

Metrics on the DIV8K-Train dataset align with the trends seen on the DIV2K-Train dataset. LOB-SR's contributions -- visual context, SmartRoPE, and multi-stream processing -- each improve the perceptual quality of the super-resolved outputs as measured by no-reference metrics MUSIQ, MANIQA and CLIPIQA.

\tablesupptextvsimage
\tablesuppsmartropeablation
\tablesuppconcatvsmultistream


\section{Attention Maps}
\cref{ssec:attnmaps} explores the effects of each contribution proposed in this work using attention maps as shown in \cref{fig:attnmaps}. 
More examples analyzing our contributions qualitatively are shown in \cref{fig:suppattnmaps}.

\figuresuppattnmaps


\end{document}